\documentclass[11pt]{article}
\usepackage[margin=1in]{geometry}
\usepackage[numbers,sort&compress]{natbib}
\usepackage[colorlinks,citecolor=blue,urlcolor=blue]{hyperref}
\usepackage[utf8]{inputenc}
\usepackage[T1]{fontenc}
\usepackage{url}
\usepackage{booktabs}
\usepackage{amsfonts}
\usepackage{nicefrac}
\usepackage{microtype}
\usepackage{xcolor}

\usepackage{graphicx}
\usepackage{subcaption}

\usepackage{float}

\usepackage{amsmath}
\usepackage{amssymb}
\usepackage{mathtools}
\usepackage{amsthm}
\usepackage{multirow}
\usepackage{enumitem}
\usepackage{subcaption}
\usepackage{makecell}
\usepackage[capitalize,noabbrev]{cleveref}

\theoremstyle{plain}
\newtheorem{theorem}{Theorem}[section]
\newtheorem{proposition}[theorem]{Proposition}
\newtheorem{lemma}[theorem]{Lemma}
\newtheorem{corollary}[theorem]{Corollary}
\theoremstyle{definition}

\newtheorem{assumption}[theorem]{Assumption}
\theoremstyle{remark}

\DeclareMathOperator*{\argmax}{arg\,max}
\DeclareMathOperator*{\argmin}{arg\,min}

\newcommand{\One}[1]{\mathbf{1}\!\left\{{#1}\right\}}
\newcommand{\inner}[2]{\langle{#1},{#2}\rangle}
\newcommand{\norm}[1]{\lVert{#1}\rVert}

\newcommand{\Ep}[2]{\mathbb{E}_{#1}\left[{#2}\right]}

\def\R{\mathbb{R}}

\newcommand{\ident}{\mathbb{I}}
\newcommand{\ones}{\mathbf{1}}

\newcommand{\ignore}[1]{}

\newcommand{\Pcal}{\mathcal{P}}
\newcommand{\Xcal}{\mathcal{X}}
\newcommand{\Ycal}{\mathcal{Y}}
\newcommand{\Zcal}{\mathcal{Z}}

\newcommand{\Wcal}{\mathcal{W}}

\newcommand{\psrc}{p^{(0)}}
\newcommand{\ptar}{p^{(1)}}
\newcommand{\qsrc}{q^{(0)}}
\newcommand{\qtar}{q^{(1)}}

\newcommand{\phsrc}{\widehat{p}^{(0)}}

\newcommand{\qhsrc}{\widehat{q}^{(0)}}

\newcommand{\xsrc}{x^{(0)}}

\newcommand{\ysrc}{y^{(0)}}
\newcommand{\Asrc}{A^{(0)}}
\newcommand{\xtar}{x^{(1)}}
\newcommand{\atar}{a^{(1)}}
\newcommand{\asrc}{a^{(0)}}
\newcommand{\ztar}{z^{(1)}}
\newcommand{\ytar}{y^{(1)}}
\newcommand{\Atar}{A^{(1)}}

\newcommand{\nsrc}{n^{(0)}}
\newcommand{\ntar}{n^{(1)}}

\newcommand{\wf}{w_{{f}}}

\newcommand{\abs}[1]{\left| {#1} \right|}

\newcommand{\kl}[2]{D_{\mathrm{KL}}\left(#1 \,\|\, #2\right)}
\newcommand{\wh}{\widehat{w}}

\newcommand{\ws}{w^\star}

\newcommand{\Wt}{\widetilde{W}}

\newcommand{\Wtcal}{\widetilde{\Wcal}}
\newcommand{\Wf}{W_{{f}}}

\newcommand{\fs}{f^\star}
\newcommand{\Sf}{S_{{f}}}

\newcommand{\Sfs}{S_{{f}^\star}}

\newcommand{\Wh}{\widehat{W}}
\newcommand{\Ws}{W^{\star}}

\newcommand{\loss}{\ell}
\newcommand{\lossh}{\widehat{\ell}}

\newcommand{\losshf}{\widehat{\ell}_{{f}}}
\newcommand{\lossf}{\ell_{{f}}}

\newcommand{\vect}{\textnormal{vec}}
\newcommand{\vech}{\textnormal{vech}}

\newcommand{\Qsrc}{Q^{(0)}}

\newcommand{\defn}{\coloneqq}

\newcommand{\taumin}{\tau_{\textnormal{min}}}
\newcommand{\pmin}{p_{\textnormal{min}}}
\newcommand{\lammin}{\lambda_{\textnormal{min}}}
\newcommand{\lamminf}{\lambda_{\textnormal{min},{f}}}

\newcommand{\tabref}[1]{Table~\ref{tab:#1}}
\newcommand{\eqnref}[1]{(\ref{eqn:#1})}
\newcommand{\lemref}[1]{Lemma~\ref{lem:#1}}

\newcommand{\propref}[1]{Proposition~\ref{prop:#1}}
\newcommand{\assumpref}[1]{Assumption~\ref{assump:#1}}

\newcommand{\thmref}[1]{Theorem~\ref{thm:#1}}
\newcommand{\corref}[1]{Corollary~\ref{cor:#1}}
\newcommand{\sectionref}[1]{Section~\ref{sec:#1}}
\newcommand{\appref}[1]{Appendix~\ref{app:#1}}
\newcommand{\figureref}[1]{Figure~\ref{fig:#1}}

\newcommand{\rcss}{r_{\textnormal{CSS}}}

\newcommand{\MC}{\textnormal{MC}}

\newcommand{\sigminpa}{\sigma_{\min}^{\rm PA}}

\usepackage[textsize=tiny]{todonotes}

\begin{document}

\title{A unified pairwise distribution matching framework for graph domain adaptation under structure shift}

\author{Huiyun Noh\thanks{Department of Mathematical Sciences, KAIST}, Wooseok Ha\footnotemark[1]}
\date{}

\maketitle
\begin{abstract}
\noindent Graph domain adaptation (GDA) has emerged as an important problem in graph
	machine learning when the distribution of the source graph used for training
	differs from that of the target graph used for testing.
	While much of the prior work on GDA has focused on aligning node representations
	across source and target domains, recent studies show that such approaches can
	be suboptimal in the presence of graph structure shift, where the underlying
	connection patterns between nodes change across domains.
	In this work, we develop a unified pairwise distribution matching framework for
mitigating conditional structure shift, a specific form of graph structure
shift in which the conditional edge distribution given node labels varies across domains.
The framework recovers existing GDA methods as instances of moment matching and
motivates a new likelihood-based method that uses calibrated probabilistic
predictors on connected target node pairs.
Theoretically, we establish finite-sample guarantees for both the
likelihood-based and moment-matching estimators under the contextual stochastic
block model.
Our analysis uses Bernstein-type concentration bounds for edge-weighted
U-statistics, leading to error bounds that reflect both the effective number of
observed edges and the conditioning of the corresponding likelihood or
moment-matching problem.
We complement our theoretical results with empirical studies that demonstrate
the effectiveness of the proposed framework.
\end{abstract}

\section{Introduction}

With the growing prevalence of graph-structured data across domains, graph neural networks (GNNs) have emerged as powerful tools, achieving remarkable performance on a wide range of graph machine learning tasks~\citep{kipfsemi2016semi,zhang2018link,chami2022machine}. Despite these empirical successes, a key challenge arises when the distribution of data available for training (source) is different from that encountered at test time (target)~\citep{wu2023graphmetro,you2023graph}. Such distributional shifts may occur due to changes in node attributes, class proportions, or the graph structure that encodes dependencies between nodes.
These discrepancies can result in significant degradation in model performance, limiting the reliability of GNNs in real-world deployments~\citep{liu2024revisiting,liu2024pairwise,zhu2021shift}.
Graph domain adaptation (GDA) seeks to address this challenge by transferring knowledge from a source domain with sufficient supervision to a target domain with no labels~\citep{cai2024graph,liu2024beyond,ma2024survey}.

While classical domain adaptation (DA) primarily tackles (marginal or conditional) feature shift or label shift, GDA faces an additional challenge of graph structure shift, where the mechanism generating edges changes across source and target domains. Nevertheless, many existing GDA methods are motivated by the principle of domain-invariant representation learning~\citep{ganin2016domain,hoffman2018cycada}, aiming to align the source and target distributions of node representations learned by GNNs~\citep{zhu2021shift,xiao2022domain,you2023graph,liu2024revisiting}. However, aligning node representations alone does not generally correct graph structure shift. In particular, conditional structure shift (CSS) may persist even after the class-conditional feature distribution is made invariant, because the conditional connection probabilities between classes can still differ across domains. If left uncorrected, this graph-level mismatch can make marginal node-representation alignment ineffective and lead to suboptimal target prediction performance~\citep{zhu2023explaining,liu2023structural}.

Motivated by this observation, recent methods have sought to address CSS by
reweighting source edges or by matching pairwise prediction
statistics~\citep{liu2023structural,liu2024pairwise}. These approaches highlight
that graph structure shift should be treated at the level of node pairs, rather
than only through node-level representation alignment. However, although some
connections between these methods are known, a general statistical principle for
CSS correction remains less developed than in classical DA settings, partly because
graph-structured data introduce additional dependencies through edges and node
pairs. This raises two natural questions: is there a unified framework
underlying pairwise structure correction methods, and under what conditions can
such estimators reliably recover the target graph structure from finite samples?

In this work, we answer these questions by developing a unified pairwise
distribution matching framework for estimating CSS. Our framework shows that
existing methods can be viewed as moment-matching instances that use coarse
pairwise prediction statistics. Building on the same distribution matching
principle, we also propose Pairwise-Likelihood maximization for graph Structure
Alignment (PLSA), a likelihood-based estimator that uses calibrated soft
predictions on connected target node pairs.
Theoretically, we analyze both the likelihood-based and moment-matching
estimators under the contextual stochastic block model (CSBM). A key technical
challenge is that node-pair features and edges are dependent through the latent
node labels, so standard concentration tools do not apply directly. We address
this challenge by developing Bernstein-type concentration bounds for
edge-weighted U-statistics. These bounds yield finite-sample guarantees for CSS
estimators and show how estimation error depends on the number of nodes, the
effective number of observed edges, the calibration error of the predictor, and
the conditioning of the corresponding likelihood or moment-matching problem.

Our main contributions are summarized as follows:
\begin{itemize}[leftmargin=*, noitemsep, topsep=0pt]
\item We propose a unified pairwise distribution matching framework for CSS in GDA, which connects existing structure-shift correction methods through a common statistical formulation.
\item We show that existing pairwise moment-matching methods arise as instances of this framework, and develop PLSA, a likelihood-based estimator that uses calibrated probabilistic predictions on connected target node pairs.
\item We establish finite-sample error bounds for both likelihood-based and moment-matching estimators under the CSBM, and validate the proposed framework through empirical studies.
\end{itemize}

\section{Related work}

\paragraph{Graph domain adaptation}
Graph domain adaptation (GDA) extends classical DA to graph-structured data. A common approach is to learn invariant representations across domains~\citep{ben2010theory,ganin2016domain}, which has inspired many GDA methods for aligning node representations. For instance, \citet{zhu2021shift} use central moment discrepancy, while \citet{you2023graph} enforce spectral invariance through smoothness and frequency regularization. More recent methods align class-level spectral features via spectral augmentation~\citep{pang2023sa}, attribute-level shifts~\citep{fang2025benefits}, or disentangle domain-invariant and domain-specific spectral components~\citep{yangdisentangled}. Despite these advances, \citet{liu2024revisiting} show through GDABench that simple GNN baselines combined with vanilla DA often outperform more sophisticated GDA techniques. For broader reviews, see~\citet{liu2024beyond,ma2024survey}. Beyond invariance-based methods, other directions include causal approaches~\citep{wu2022handling,luo2025sparse}, generative modeling~\citep{cai2024graph}, and homophily-based alignment~\citep{fang2025homophily}.

\paragraph{Graph structure shift}
Graph structure shift arises when the edge-generation mechanism changes across domains, posing a challenge specific to graph-structured data. A prominent instance is conditional structure shift (CSS), where the conditional edge distribution given node labels differs between source and target domains~\citep{zhu2023explaining,liu2023structural}. Recent studies show that ignoring CSS can make marginal node-representation alignment ineffective and lead to suboptimal target-domain generalization~\citep{liu2023structural,liu2024pairwise}. To address this issue, \citet{liu2023structural} propose Structural Re-weighting (StruRW), which modifies the source graph to match target neighborhood statistics, and \citet{liu2024pairwise} introduce Pairwise Alignment (Pair-Align), which estimates edge and label shifts through a moment-matching linear system. Building on this line of work, we develop a unified pairwise distribution matching framework for CSS with finite-sample guarantees.

\paragraph{Label shift}
Label shift has been extensively studied in the anticausal setting, where the label distribution changes while the class-conditional distribution $x\mid y$ remains invariant~\citep{scholkopf2012causal,lipton2018detecting,azizzadenesheli2019regularized}. It can also arise in GDA, where existing correction methods have been used to handle it~\citep{liu2024pairwise}. Two dominant approaches are Black Box Shift Estimation (BBSE)~\citep{lipton2018detecting,azizzadenesheli2019regularized} and Maximum Likelihood Label Shift (MLLS)~\citep{saerens2002adjusting,garg2020unified}. BBSE estimates importance weights through a confusion-matrix-based moment equation, whereas MLLS directly maximizes the likelihood of target predictions. \citet{garg2020unified} show that BBSE can be viewed as a coarse-calibration version of MLLS, explaining the empirical and statistical advantages of MLLS. Our likelihood-based estimator is inspired by this perspective, but is developed for CSS in GDA.

\section{Preliminaries and problem setup}

\subsection{Contextual stochastic block model (CSBM)}

In this work, we consider the Contextual Stochastic Block Model (CSBM) introduced
by~\citet{deshpande2018contextual}.
The CSBM extends the classical stochastic block model (SBM) by augmenting each node
with a feature vector, and has been widely used to study the generalization performance
of GNNs~\citep{barab2021graph,wang2024optimal} as well as different types of distributional
shifts in GDA~\citep{zhu2023explaining,liu2023structural,liu2024pairwise}.
Concretely, in a CSBM with $L$ classes, each node $u \in [n]$ is assigned a label
$y_u \in \mathcal{Y}=\{1,\ldots,L\}$ drawn i.i.d. from a categorical distribution $p(y)$.
Conditioned on the node labels, the edge indicator $a_{uv}$ between nodes $u$ and $v$
($u<v$) is generated independently across node pairs according to
$a_{uv} \mid (y_u,y_v) \sim \mathrm{Ber}(q(y_u,y_v))$, where
$q:\mathcal{Y}\times \mathcal{Y}\to [0,1]$ is a symmetric connection probability function.
The adjacency matrix $A=(a_{uv})\in\mathbb{R}^{n\times n}$ is then defined by setting
$a_{vu}=a_{uv}$ for $u<v$ and $a_{uu}=0$ for all $u$, so that $a_{uv}$ and $a_{vu}$ represent the same undirected edge and $A$ is symmetric by construction, with zero
diagonal.
In addition to the graph structure, each node $u\in[n]$ is associated with a feature vector
$x_u\in\Xcal$ drawn independently from a class-conditional distribution
$p(x\mid y_u)$. Thus, CSBM is fully specified by the class prior $p(y)$, the conditional
connection probability function $q(y,y')$, and the class-conditional feature distribution
$p(x\mid y)$.

\subsection{Graph domain adaptation setup}
\label{sec:setup}

Next we describe the GDA setting that we consider in this work.
In the source domain, we observe a labeled graph with $\nsrc$ nodes,
$
\{(x^{(0)}_u,y^{(0)}_u)\}_{u=1}^{\nsrc},
\Asrc=(a^{(0)}_{uv})_{u<v},
$
generated from a CSBM specified by $\psrc(y)$, $\psrc(x\mid y)$, and $\qsrc(y,y')$.
Independently of the source data, in the target domain, we observe an unlabeled graph with $\ntar$ nodes,
$
\{x^{(1)}_u\}_{u=1}^{\ntar},
\Atar=(a^{(1)}_{uv})_{u<v},
$
generated from a CSBM specified by $\ptar(y)$, $\ptar(x\mid y)$, and $\qtar(y,y')$.
The target node labels are unobserved.

In general, assumptions relating the source and target distributions are needed
for DA to be identifiable~\citep{chen2021domain,kaur2022modeling}.
Following prior work on graph structure shift~\citep{liu2023structural,liu2024pairwise},
we allow the joint distribution of labels and edges to change across domains while
assuming that the class-conditional feature distribution is invariant.

\begin{assumption}[Graph structure shift]
    \label{assump:gss}
    Graph structure shift refers to a change in the joint distribution of labels and edges
    across domains, $\psrc(a_{uv},y_u,y_v)\neq \ptar(a_{uv},y_u,y_v)$.
    We decompose this shift into conditional structure shift (CSS), where the conditional
    connection probabilities change, $\qsrc(y_u,y_v)\neq \qtar(y_u,y_v)$,
    and label shift (LS), where the class priors change, $\psrc(y_u)\neq\ptar(y_u)$.
    Throughout, we assume no conditional feature shift, i.e.,
    $\psrc(x\mid y)=\ptar(x\mid y)$ for all $y\in\Ycal$.
\end{assumption}

If the observed raw features already satisfy the conditional invariance,
Assumption~\ref{assump:gss} applies directly.
Otherwise, one may first apply a feature alignment map $\phi$ to obtain an aligned
representation $\psrc(\phi(x)\mid y)\approx \ptar(\phi(x)\mid y)$,
and then use this representation as $x$ in the subsequent analysis.
Such conditional feature alignment can be performed using existing DA methods
for nongraph data~\citep{gong2016domain,heinze2021conditional,tachet2020domain,
wu2025prominent}. Similar two-stage preprocessing and correction strategies have
also been used in prior GDA methods, for example through adversarial or MMD-based
feature alignment combined with structure or topology correction~\citep{
liu2023structural,yangdisentangled}.

CSS arises in several practical settings. For example, in pileup mitigation in high energy physics,
nodes are particles from the leading collision or other collisions, and nearby particles are
connected. As the pileup level changes, the composition of the neighbors of particles with the
same label also changes, leading to CSS~\citep{liu2023structural,liu2024pairwise}. CSS has also
been observed in citation networks such as ACM/DBLP, CORA, Arxiv, and
MAG~\citep{liu2023structural,liu2024pairwise}. More broadly, GDABench~\citep{liu2024revisiting}
shows that many widely used GDA datasets exhibit CSS. These examples motivate modeling CSS separately from feature and
label shift.

While label shift (LS) has been extensively studied in the DA literature and can be
addressed using established methods~\citep{saerens2002adjusting,lipton2018detecting,
garg2020unified,azizzadenesheli2019regularized}, CSS
has received relatively less attention, with only a few recent works addressing this
setting~\citep{liu2023structural,liu2024pairwise}. To bridge this gap, in this work,
we focus on developing a principled framework for estimating and correcting CSS.
To quantify the structural mismatch, we define the CSS importance weight
\[
r_{\mathrm{CSS}}(y,y') := \frac{\qtar(y,y')}{\qsrc(y,y')},
\]
which is the ratio of target
to source connection probabilities for a label pair $(y,y')$. In~\sectionref{adjust_graph},
we demonstrate how this quantity can be used for correcting structural mismatches and
aligning the source and target graphs.

\subsection{Revisiting moment-based CSS correction}

Existing methods for CSS, such as Structural Re-weighting
(StruRW)~\citep{liu2023structural} and Pairwise Alignment
(Pair-Align)~\citep{liu2024pairwise}, estimate structure shift through
discretized pairwise predictions.
Specifically, given a black-box classifier $h:\Xcal\to\Ycal$, Pair-Align constructs a pairwise
confusion matrix $\Sigma\in\R^{L^2\times L^2}$ and a target prediction vector
$\nu\in\R^{L^2}$, where
\begin{align*}
\Sigma_{(\hat y,\hat y'),(y,y')}
&=
\psrc\!\left(
    h(x_u)=\hat y,
    h(x_v)=\hat y',
    y_u=y,
    y_v=y'
    \mid a_{uv}=1
\right),\\
\nu_{(\hat y,\hat y')}
&=
\ptar\!\left(
    h(x_u)=\hat y,
    h(x_v)=\hat y'
    \mid a_{uv}=1
\right),
\end{align*}
and $\hat y,\hat y'$ are predicted labels and $y,y'$ are true labels.
It then solves the linear system
\begin{equation}
    \label{eqn:pairalign}
    \Sigma w = \nu
    \quad\text{subject to}\quad
    \sum_{y,y'} w_{(y,y')}
    \psrc(y_u=y,y_v=y'\mid a_{uv}=1)=1,
\end{equation}
where $w_{(yy')}$ denotes the entry of $w\in\R^{L^2}$ corresponding to the label pair $(y,y')$.
The solution to~\eqnref{pairalign} estimates the edge-conditioned label pair ratio
$
\ptar(y_u=y,y_v=y'\mid a_{uv}=1)/
\psrc(y_u=y,y_v=y'\mid a_{uv}=1)$.
Later, we will show that this moment-matching estimator arises as a special case of
our pairwise distribution matching framework.

\section{Pairwise distribution matching for CSS}
\label{sec:dist_matching_css}

In this section, we develop a unified pairwise distribution matching framework
for estimating conditional structure shift (CSS).
Throughout we write $f:\Xcal\to\Delta^{L-1}$ for a source-trained probabilistic
predictor. A predictor $f$ is said to be canonically calibrated~\citep{
vaicenavicius2019evaluating} if
\begin{align*}
    \mathbb{P}(y=j\mid f(x))=f_j(x), \qquad j\in\Ycal .
\end{align*}
In other words, the predicted probabilities must match the true conditional probabilities given the prediction score~\citep{guo2017calibration,kumar2019verified}.
Our likelihood-based method uses the calibrated soft predictions $f(x)$, while
the moment-matching estimator arises by replacing them with the hard assignment
$\hat y_f(x):=\argmax_{j\in\Ycal} f_j(x)$.

\subsection{Pairwise distribution matching framework}
\label{sec:dist_matching_structure_estimation}

We first formulate CSS estimation as a distribution matching problem.
Let $f:\Xcal\to\Zcal$ be a feature map with the latent representation $z=f(x)\in\Zcal$.
We define the feasible parameter space as
\begin{align}\label{eqn:Wcalcon}
	\Wcal := \Big\{ W\in\mathbb{S}^L \;:\; \sum_{y_u,y_v=1}^L \psrc(y_u,y_v\mid a_{uv}=1)W_{y_u y_v} = 1,\; W\geq 0 \Big\},
\end{align}
where $\mathbb{S}^L$ denotes the set of $L\times L$ symmetric matrices, and
the corresponding family of edge-conditioned distributions on $\Zcal\times \Zcal$ as
\begin{align*}
	\Pcal := \Big\{ p_W(z_u,z_v\mid a_{uv}=1) := \sum_{y_u,y_v=1}^L W_{y_u y_v}\psrc(z_u,z_v,y_u,y_v\mid a_{uv}=1) : W\in\Wcal\Big\}.
\end{align*}
Under graph structure shift, each $p_W(\cdot\mid a_{uv}=1)\in\Pcal$ is a valid density on $\Zcal\times\Zcal$ (see~\appref{details_pcon}).
The population edge-conditioned weight matrix is defined as
\[
\Ws_{yy'}
=
\frac{\ptar(y_u=y,y_v=y'\mid a_{uv}=1)}{\psrc(y_u=y,y_v=y'\mid a_{uv}=1)}.
\]
	 Under~\assumpref{gss}, the class-conditional feature distribution is invariant,
	 so $p_{\Ws}(z_u,z_v\mid a_{uv}=1)=\ptar(z_u,z_v\mid a_{uv}=1)$.
	 Thus $\Ws$ satisfies the edge-conditioned distribution matching equation
	 \begin{align}\label{eqn:matching_eqn_conditioned}
		\ptar(z_u,z_v\mid a_{uv}=1) = p_W(z_u,z_v\mid a_{uv}=1)\quad\text{for all }(z_u,z_v)\in\Zcal\times\Zcal.
		\end{align}
The following proposition shows that under a linear independence condition on the class-conditional distributions, $\Ws$ is the unique solution.

\begin{proposition}
	\label{prop:uniqueness_edge}
	Under~\assumpref{gss}, assume
	$\psrc(y_u=y,y_v=y'\mid a_{uv}=1)>0$
	for all $y,y'\in\Ycal$.
	If the family $\{\psrc(z\mid y):y\in\Ycal\}$ is linearly independent, then
	$W\in\Wcal$ satisfies~\eqnref{matching_eqn_conditioned} if and only if
	$W=\Ws$.
	Conversely, if the family is linearly dependent and $\Ws_{yy'}>0$
	for all $y,y'\in\Ycal$, then~\eqnref{matching_eqn_conditioned} has more than one
	solution in $\Wcal$.
\end{proposition}

The condition $\psrc(y_u=y,y_v=y'\mid a_{uv}=1)>0$
in~\propref{uniqueness_edge} is essential, as in the label shift setting~\citep{lipton2018detecting,garg2020unified}, because if
this probability is zero for some $(y,y')$, then $W_{yy'}$ does not appear in $p_W$ and thus
cannot be determined from~\eqnref{matching_eqn_conditioned}.

\subsubsection{Moment matching as a special case: Pair-Align}
\label{sec:pair_align_method}

When the latent representation is the hard assignment
$z=\hat y_f(x):=\argmax_{j\in\Ycal} f_j(x)$, the matching
equation~\eqnref{matching_eqn_conditioned} reduces to a finite-dimensional
moment equation. This is precisely the Pair-Align formulation
in~\eqnref{pairalign}, with $w=\vect(W)$~\citep{liu2024pairwise}.

Indeed, the matrix $\Sigma$ and the vector $\nu$ in~\eqnref{pairalign} are the first moments of indicator functions of
$(\hat y_f(x_u),\hat y_f(x_v))$ under the source and target edge-conditioned
distributions. Thus, the linear system~\eqnref{pairalign} is the population
moment-matching analogue of~\eqnref{matching_eqn_conditioned} on the discrete
representation induced by $\hat y_f$.
In particular, Pair-Align estimates the population target $\Ws$ while using only hard class assignments.
This is analogous to BBSE in label shift estimation,
which also uses a confusion-matrix-based moment equation~\citep{lipton2018detecting}.
As noted by~\citet{liu2024pairwise}, StruRW~\citep{liu2023structural} is a special case of Pair-Align under no label
shift and perfect target prediction, and therefore also fits into our framework.

\subsection{Calibrated pairwise likelihood maximization on observed edges}
\label{sec:plsa}

We next instantiate the framework with a probabilistic predictor $f:\Xcal\to\Delta^{L-1}$
trained on the source data, and take the latent representation to be
$z=f(x)\in\Delta^{L-1}$.
By~\propref{uniqueness_edge}, $\Ws$ is the unique minimizer of the conditional
KL divergence
$\kl{\ptar(\cdot\mid a_{uv}=1)}{p_W(\cdot\mid a_{uv}=1)}$
over $W\in\Wcal$.
Under the CSBM, we have the equivalent expression
\[
p_W(z_u,z_v\mid a_{uv}=1)
=
\frac{\psrc(z_u)\psrc(z_v)}{\pi^{(0)}}
\sum_{y,y'=1}^L
\psrc(y\mid z_u)\psrc(y'\mid z_v)\qsrc(y,y')W_{yy'},
\]
where $\pi^{(0)}=\psrc(a_{uv}=1)$.
Thus, after dropping terms independent of $W$,
minimizing the conditional KL is equivalent to maximizing
\begin{align}\label{eqn:plsa_kl_objective}
\mathbb{E}\!\left[
\log
\sum_{y,y'=1}^L
\psrc(y\mid \ztar_u)\psrc(y'\mid \ztar_v)\qsrc(y,y')W_{yy'}
\,\middle|\,
\atar_{uv}=1
\right].
\end{align}
However, the conditional probabilities $\psrc(y\mid z)$ are unknown in practice and
need to be estimated. To obtain a tractable objective, define the edge likelihood score
\[
\Sf(W;x_u,x_v)
:=
\sum_{y,y'=1}^L
f_y(x_u)f_{y'}(x_v)\qsrc(y,y')W_{yy'}.
\]

Now, if $f$ is canonically calibrated on the source domain, then by setting $z=f(x)$ (so $\Zcal=\Delta^{L-1}$),
$\psrc(y\mid z)=\psrc(y\mid f(x))=f_y(x)$~\citep{garg2020unified}.
Plugging this into the previous objective gives the surrogate population objective
\begin{align}
	\label{eqn:plsa_pop}
	\Wf
	:=
	\argmax_{W\in\Wcal}
	\mathbb{E}\!\left[
	\log \Sf(W;\xtar_u,\xtar_v)
	\,\middle|\,
	\atar_{uv}=1
	\right].
\end{align}
Note that the objective in~\eqnref{plsa_pop} is well-defined for any predictor $f$,
and when $f$ is canonically calibrated, it coincides with the negative conditional KL objective
up to terms independent of $W$. Therefore, its maximizer recovers the population
target $\Ws$. This result is formalized below.
\begin{proposition}
	\label{prop:equivalence_edge}
	Suppose $f:\Xcal\to\Delta^{L-1}$ is canonically calibrated on the source
	distribution. Under the assumptions of~\propref{uniqueness_edge}, the unique
	maximizer of~\eqnref{plsa_pop} satisfies $\Wf=\Ws$.
\end{proposition}

\paragraph{Finite-sample formulation.}
Given the unlabeled target graph $\{(\xtar_u)_{u=1}^{\ntar},\Atar\}$,
we define {Pairwise likelihood maximization for graph structure alignment}
(PLSA) as the empirical edge-conditioned likelihood maximizer
\begin{align}
	\label{eqn:plsa_emp}
	\Wh
	:=
	\argmax_{W\in\Wcal}
	\sum_{u<v:\atar_{uv}=1}
	\log \Sf(W;\xtar_u,\xtar_v).
\end{align}
The objective in~\eqnref{plsa_emp} is concave on the convex set $\Wcal$ and so it can
be solved with standard convex optimization algorithms.
In our experiments, we use the exponentiated gradient (EG) algorithm~\citep{
kivinen1997exponentiated} under a simplex reparameterization of $W$; see
Section~\ref{subsec:optimization_eg} for details.
Because the sum is restricted to observed target edges, each iteration costs
$O(|E|)$, where $|E|=\sum_{u<v}\atar_{uv}$ is the number of observed target edges.
In sparse graphs, where $|E|\ll(\ntar)^2$, this is a substantial reduction
relative to the entire target graph size, $O((\ntar)^2)$.

\subsection{Source graph adjustment and estimation of CSS weights}
\label{sec:adjust_graph}

Recall from Section~\ref{sec:setup} that the CSS importance weight is
$\rcss(y,y')=\qtar(y,y')/\qsrc(y,y')$, the ratio of target to source
connection probabilities for a label pair $(y,y')$.
We first describe how $\rcss$ can be used to adjust the source graph.
Given a source node pair $(u,v)$ with labels $(y_u,y_v)=(y,y')$, the goal is
to construct a new edge variable $\widetilde a_{uv}$ such that
$\mathbb{P}(\widetilde a_{uv}=1\mid y_u=y,y_v=y')=\qtar(y,y')$, i.e., it mimics the
structural properties of the target graph.
Specifically, we sample
$\widetilde a_{uv}$ from the original edge $\asrc_{uv}$ as follows:
\begin{itemize}[leftmargin=*, noitemsep, topsep=0pt]
    \item {Case $\rcss(y,y')<1$:} Draw $b_{uv}\sim\mathrm{Ber}(\rcss(y,y'))$
    and set $\widetilde a_{uv}=\asrc_{uv}b_{uv}$.
    Then
    $\mathbb{P}(\widetilde a_{uv}=1\mid y,y')
    =\mathbb{P}(\asrc_{uv}=1 \mid y, y')\;\mathbb{P}(b_{uv}=1)=\qsrc(y,y')\rcss(y,y')=\qtar(y,y')$.

    \item {Case $\rcss(y,y')>1$:} Draw $b_{uv}\sim\mathrm{Ber}(\alpha_{yy'})$
    with
    $\alpha_{yy'}:=(\qtar(y,y')-\qsrc(y,y'))/(1-\qsrc(y,y'))$,
    and set $\widetilde a_{uv}=\max\{\asrc_{uv},b_{uv}\}$.
    Then
    $\mathbb{P}(\widetilde a_{uv}=1\mid y,y')
    =\qsrc(y,y')+(1-\qsrc(y,y'))\alpha_{yy'}=\qtar(y,y')$.

    \item {Case $\rcss(y,y')=1$:} Set $\widetilde a_{uv}=\asrc_{uv}$.
\end{itemize}
Under the above procedure, $\widetilde a_{uv}$ has the same conditional edge probabilities as $\atar_{uv}$, i.e.,
for all $(y,y')$, we have $\widetilde a_{uv}\mid(y_u=y,y_v=y')\sim\mathrm{Ber}(q^{(1)}(y,y'))$.
Consequently, replacing $\Asrc$ with $\widetilde A$ removes CSS and aligns the source graph structure with the target graph structure. In particular, this allows us to train downstream GNNs for the target domain on the adjusted graph $\widetilde A$.

Now it remains to estimate $\rcss$. Our distribution matching framework estimates the
edge-conditioned label-pair ratio $\Ws$, not $\rcss$ directly. By Bayes' rule,
\[
\Ws_{yy'}
=
\beta_y\beta_{y'}\frac{\pi^{(0)}}{\pi^{(1)}}\rcss(y,y'),
\]
where $\beta_y=\ptar(y)/\psrc(y)$ is the label-shift importance weight and
$\pi^{(e)}=p^{(e)}(a_{uv}=1)$ for $e\in\{0,1\}$.
Therefore, $\rcss(y,y')=\Ws_{yy'}\pi^{(1)}/(\beta_y\beta_{y'}\pi^{(0)})$.
The label-shift importance weights $\beta_y$ can be estimated using standard label-shift
methods, while $\pi^{(0)}$ and $\pi^{(1)}$ can be estimated
by empirical edge densities. Given the PLSA estimate $\Wh$, a label-shift
estimate $\widehat\beta$, and empirical edge densities $\widehat\pi^{(0)},\widehat\pi^{(1)}$,
we then use
\[
\widehat r_{yy'}:=\frac{\Wh_{yy'}\widehat\pi^{(1)}}{\widehat\beta_y\widehat\beta_{y'}\widehat\pi^{(0)}}.
\]
Finally, we plug $\widehat r_{yy'}$ into the resampling rule above, with
$\widehat q^{(1)}(y,y')=\widehat r_{yy'}\widehat q^{(0)}(y,y')$, where $\widehat q^{(0)}(y,y')$ is the empirical edge density among source node pairs with labels $(y,y')$, to construct
the adjusted source adjacency matrix $\widetilde A$.

\section{Theoretical results}\label{sec:theory}

In this section, we provide finite-sample guarantees for the two estimators arising from our
pairwise distribution matching framework: PLSA, which uses calibrated soft predictions, and the
moment-matching estimator, Pair-Align, which uses hard assignments.
In~\sectionref{plsa_bound}, we show that the total error of PLSA decomposes into a
finite-sample term and a calibration bias term. In~\sectionref{pair_bound}, we show that the error
of Pair-Align is controlled by the concentration of the empirical moment equation and the
conditioning of the linear system, and we compare the two bounds. Additional theoretical results are given in~\appref{theory_extensions}, including error bounds when the
source quantities are estimated and when the assumption of conditional feature invariance (\assumpref{gss}) holds only approximately.

Throughout our analysis, the source predictor $f$ is treated as fixed.
If a feature alignment map $\phi$ is learned to satisfy~\assumpref{gss} (see the
discussion following the assumption), one can use sample
splitting and then apply the finite-sample results below conditionally on the learned $\phi$.

\subsection{Error bound for PLSA}\label{sec:plsa_bound}
For the likelihood analysis of PLSA, we impose the following regularity
condition on the edge-conditioned score $\Sf$. This condition ensures that the
edge-conditioned log-likelihood is well behaved on the support of observed
target edges.
\begin{assumption}\label{assump:plsa_lower_bound}
There exists $\taumin>0$ such that, for all
$(x_u,x_v)\in \operatorname{supp}\{\ptar(x_u,x_v\mid \atar_{uv}=1)\}$,
\[
\Sf(\Wf;x_u,x_v),
\Sf(\Ws;x_u,x_v)
\ge \taumin\pi^{(0)}.
\]
\end{assumption}

\assumpref{plsa_lower_bound} requires the pairwise likelihoods evaluated at $\Wf$
and $\Ws$ to be bounded away from zero, which we use to control the gradient and Hessian of the
log-likelihood. See \citet[Condition~1]{garg2020unified} for an analogous condition in the
label shift setting. Unlike that setting, our lower bound is scaled by $\pi^{(0)}$. This is
because the score depends on the connection probabilities $\qsrc(y,y')$, so its typical magnitude is of the same order as
$\pi^{(0)}$, which is small for sparse graphs.
In the ideal case where $f$ is perfectly calibrated,
\propref{equivalence_edge} implies $\Wf=\Ws$, and whenever the population objective
in~\eqnref{plsa_pop} is finite, $\Sf(\Wf;x_u,x_v)/\pi^{(0)}$ must be bounded away from zero
with high probability, since it is always upper bounded. \assumpref{plsa_lower_bound}
strengthens this to a uniform bound. When $f$ is miscalibrated, the assumption is still
reasonable because in practice post-hoc recalibration~\citep{guo2017calibration} is performed
on the source data to ensure that $f$ is approximately calibrated. See~\appref{score_lower_bound} for concrete examples in which the assumption holds.

For a symmetric matrix $W\in\mathbb S^L$, let
$\vech(W)\in\R^{L(L+1)/2}$ denote its half-vectorization~\citep[Chapter~3.8]{magnus2019matrix}.
Let $\lamminf$ denote the minimum eigenvalue of the negative Hessian of the
population objective in~\eqnref{plsa_pop} at $\Wf$, with respect to $\vech(W)$.
A sufficient condition for $\lamminf>0$ is given in~\appref{hessian_positivity}.

Now the following theorem controls the estimation error of $\Wh$ relative to the population
maximizer $\Wf$ in~\eqnref{plsa_pop}, in terms of the numbers of target nodes and edges.
\begin{theorem}\label{thm:plsa_finite_sample}
	Suppose the source and target graphs follow the CSBM and
	\assumpref{plsa_lower_bound} holds, and assume
	$\lamminf>0$. Fix $\delta\in(0,1/2)$, and let $N^{(1)}=\binom{\ntar}{2}$,
	$\pi^{(1)}=\mathbb P(\atar_{uv}=1)$, and
	$r_\delta=\log(16L^2/\delta)$. Assume that $\ntar$ satisfies the
	sample-size conditions specified in~\appref{proof_thm_main}. Then, with probability at least $1-2\delta$,
	\[
	\norm{\vech(\Wh)-\vech(\Wf)}_2
	\le
	C_{\rm PLSA}
	\left\{
	\sqrt{\frac{r_\delta}{\ntar}}
	+
	\frac{\log(3L^2)r_\delta}{\ntar}
	+
	\sqrt{\frac{r_\delta}{N^{(1)}\pi^{(1)}}}
	+
	\frac{r_\delta}{N^{(1)}\pi^{(1)}}
	\right\},
	\]
	where $C_{\rm PLSA}$ depends on $\lamminf,\taumin$,
	$\pmin:=\min_y\psrc(y)$, and fixed problem parameters specified
	in~\appref{proof_thm_main}.
\end{theorem}

In~\thmref{plsa_finite_sample}, the first two terms reflect fluctuations over
node pairs, while the last two terms reflect Bernoulli edge noise and depend on
the effective number of observed target edges, $N^{(1)}\pi^{(1)}$. Thus the
leading convergence rate is
$\widetilde O((\ntar)^{-1/2}+(N^{(1)}\pi^{(1)})^{-1/2})$. In particular, even
in a sparse graph regime with $\pi^{(1)}\asymp 1/\ntar$, we have
$N^{(1)}\pi^{(1)}\asymp \ntar$, so the bound remains
$\widetilde O((\ntar)^{-1/2})$ as long as $C_{\rm PLSA}$ is bounded
(see~\appref{proof_thm_main} for when this holds).

Next, to relate $\Wf$ to the target $\Ws$, define the calibrated
version of $f$ as $\fs(x):=\psrc(y\mid f(x))$~\citep[Equation (4)]{vaicenavicius2019evaluating}.
When $f$ is canonically calibrated, \propref{equivalence_edge} gives
$\Wf=\Ws$; otherwise, the following bound controls the resulting bias.

\begin{theorem}\label{thm:plsa_calibration_bias}
	Suppose the source and target graphs follow the CSBM and \assumpref{gss},
	\assumpref{plsa_lower_bound} hold, and assume
	$\lamminf>0$. Then
	\begin{align*}
	\norm{\vech(\Wf)-\vech(\Ws)}_2
	\le
	C_{\rm cal}\MC(f),
	\end{align*}
	where $\MC(f):=\Ep{x\sim\psrc}{\norm{f(x)-\fs(x)}_1}$ quantifies the
	miscalibration error of $f$, and
	$C_{\rm cal}$ depends on $\lamminf,\taumin,\pmin:=\min_y\psrc(y)$ and
	fixed problem parameters specified in~\appref{proof_thm_main_two}.
\end{theorem}

Combining \thmref{plsa_finite_sample} and
\thmref{plsa_calibration_bias}, the leading-order total error is given by
\[
	\norm{\vech(\Wh)-\vech(\Ws)}_2
	=
	\widetilde O\!\left(
		1/{\sqrt{\ntar}}
		+
		1/{\sqrt{N^{(1)}\pi^{(1)}}}
	\right)
	+ O(\MC(f)).
\]
Consequently, PLSA achieves parametric convergence as the target graph size and
the effective number of observed target edges grow, provided that the predictor
is well calibrated.

\subsection{Error bound for moment-matching estimator}\label{sec:pair_bound}
We next state the corresponding finite-sample guarantee for Pair-Align.
Let
$\ws:=\vect(\Ws)$ be the population solution of~\eqnref{pairalign}, and let
$\wh$ denote the corresponding finite-sample estimator (see~\eqnref{pair_finite_sample}).
Let $\sigminpa:=\sigma_{\min}(\Sigma)>0$ denote the smallest singular value of the confusion matrix
$\Sigma$ in~\eqnref{pairalign}.

\begin{theorem}\label{thm:pairalign_finite_sample}
	Suppose the source and target graphs follow the CSBM and~\assumpref{gss} holds,
	and assume $\sigminpa>0$. Fix $\delta\in(0,1/2)$. For
	$e\in\{0,1\}$, let $N^{(e)}=\binom{n^{(e)}}{2}$,
	$\pi^{(e)}=\mathbb P(a^{(e)}_{uv}=1)$, and set
	$r_\delta=\log(16L^2/\delta)$. Assume that $n^{(0)}$ and $n^{(1)}$
	satisfy the sample-size conditions specified
	in~\appref{proof_pairalign_finite_sample}. Then, with probability at least $1-2\delta$,
	\begin{align*}
	\norm{\wh-\ws}_2
	\le
	C_{\rm PA}
	\sum_{e\in \{0,1\}}
	\alpha_e
	\left\{
	\sqrt{\frac{r_\delta}{n^{(e)}}}
	+
	\frac{\log(3L^2)r_\delta}{n^{(e)}}
	+
	\sqrt{\frac{r_\delta}{N^{(e)}\pi^{(e)}}}
	+
	\frac{r_\delta}{N^{(e)}\pi^{(e)}}
	\right\},
	\end{align*}
	where $\alpha_1=1$, $\alpha_0=\norm{\ws}_2$, and
	$C_{\rm PA}$ depends on $(\sigminpa)^{-1}$ and fixed problem parameters specified in~\appref{proof_pairalign_finite_sample}.
\end{theorem}

Comparing~\thmref{plsa_finite_sample} and~\thmref{pairalign_finite_sample},
we see that the two bounds have similar dependence on the number of nodes and observed
edges, but differ in their constants. The PLSA constant depends on the curvature
$\lamminf$ of the edge-conditioned likelihood, whereas the Pair-Align constant
depends on the smallest singular value $\sigminpa$ of the moment system.
This indicates that calibrated soft predictions can improve estimation when they yield a
larger curvature at the cost of an additional calibration bias (\thmref{plsa_calibration_bias}). The bound in
\thmref{pairalign_finite_sample} also includes an error from estimating $\Sigma$ on the source
domain, and an error of the same form also appears in \thmref{plsa_finite_sample} when the source
quantities in PLSA are estimated (see
\appref{fully_empirical_plsa} for additional details).

\section{Numerical experiments}\label{sec:numerical_experiments}

\begin{figure*}[!t]
	\centering

	\includegraphics[width=0.8\textwidth]{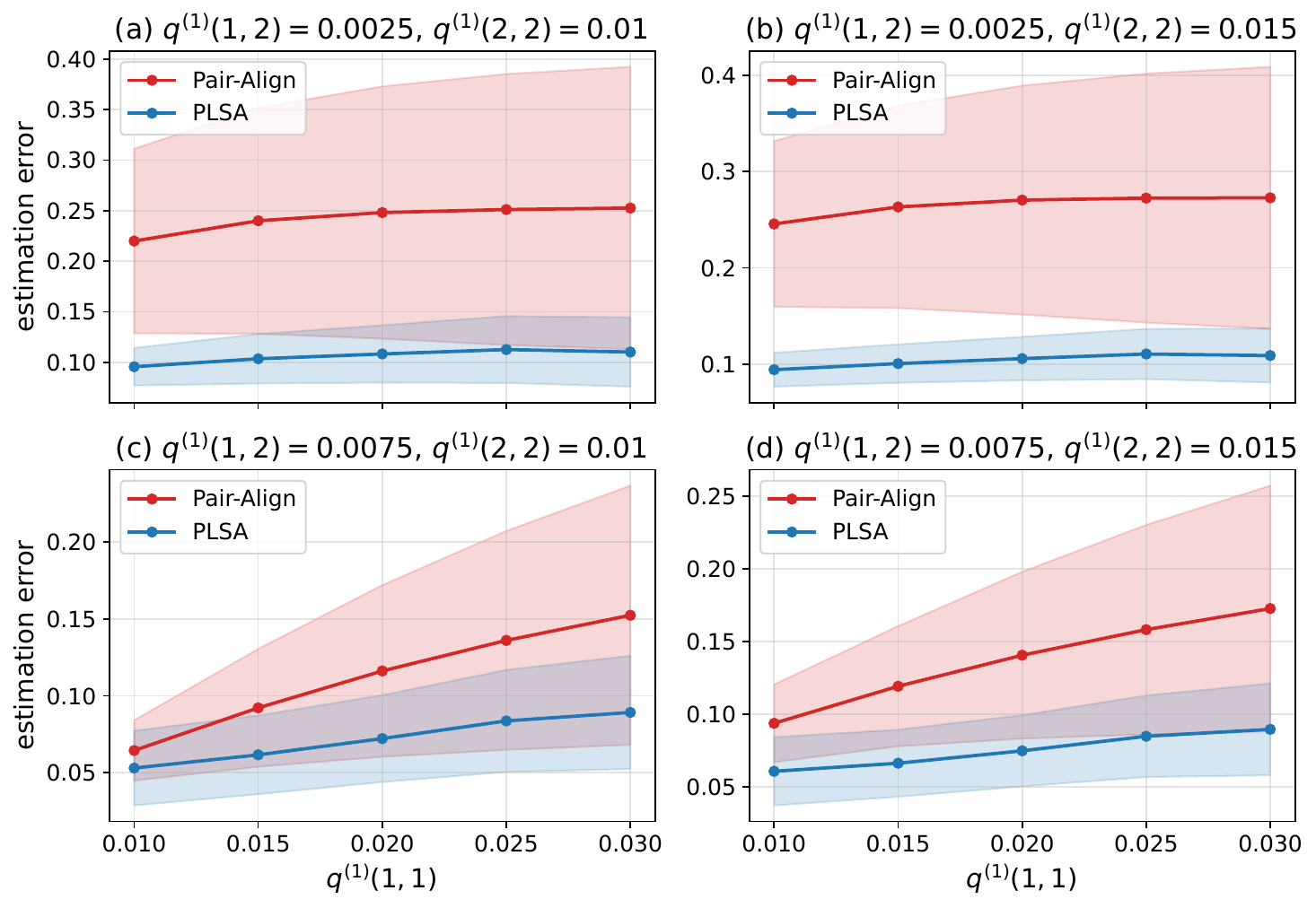}

\caption{Estimation error of the importance weights as the target within-class connection probability varies under binary-class CSBM with a uniform class prior. Results are averaged over 5 trials.}
	\label{fig:fig1}
\end{figure*}

In this section, we evaluate the proposed framework on CSBM simulations and the ACM/DBLP
citation networks. We solve~\eqnref{plsa_emp} using the exponentiated gradient algorithm and
apply post-hoc recalibration with BCTS~\citep{alexandari2020maximum} on a held-out source
calibration set. Additional experimental details, real data results, and ablation studies are
provided in~\appref{exp_details} and~\appref{exp_additional}.\footnote{Code is available at \url{https://github.com/Huiyun-Noh/PLSA-gda}.}

\paragraph{CSBM experiments}

We first study the behavior of the likelihood-based estimator PLSA on simulated CSBM data, with Pair-Align as the moment-matching baseline. Both source (training and calibration) and target data are generated from CSBM with $5000$ nodes each.
The node labels are sampled uniformly, and for each node, we generate $20$-dimensional Gaussian features from $\mathcal{N}(\mu_y,\sigma^2\ident)$, where $\sigma=1$ and $\mu_y$ is drawn from $\mathcal{N}(0,\ident/20)$ for each label $y\in\Ycal$. We consider binary classes ($L=2$) and introduce CSS by fixing the source within-class and between-class connection probabilities to $0.02$ and $0.005$, respectively, while varying the target probabilities as $\qtar(1,1)\in\{0.01,0.015,\ldots,0.03\}$, $\qtar(1,2)\in\{0.0025,0.0075\}$, and $\qtar(2,2)\in\{0.01,0.015\}$.

The results are shown in~\figureref{fig1}, where we report the estimation error
of the CSS importance weights $\rcss(y,y')=\qtar(y,y')/\qsrc(y,y')$. PLSA
achieves lower error than Pair-Align across all settings. The gap is largest when the
between-class connection probability for the target domain $\qtar(1,2)$ is small (panels (a) and (b)),
where the error of Pair-Align also varies considerably across trials, whereas PLSA
remains relatively stable. When $\qtar(1,2)$ is larger (panels (c) and (d)), both
estimators achieve smaller error and the gap also grows as $\qtar(1,1)$ increases. Additional
simulation results are provided
in~\appref{exp_additional}.

\paragraph{ACM and DBLP experiments}

\begin{table*}[t]
    \centering
    \small
    \setlength{\tabcolsep}{4pt}
    \begin{tabular}{llcccc}
        \toprule
        Setting & Backbone & Plain & PLSA & Pair-Align & StruRW \\
        \midrule
        \multirow{4}{*}{ACM $\to$ DBLP}
            & A2GNN   & $43.92 \pm 2.4$ & $\mathbf{47.32 \pm 2.2}$ & $45.92 \pm 2.2$ & $45.22 \pm 1.8$ \\
            & SpecReg & $43.90 \pm 2.3$ & $\mathbf{47.20 \pm 2.2}$ & $45.81 \pm 2.2$ & $45.15 \pm 1.8$ \\
            & DGSDA   & $38.62 \pm 5.9$ & $\mathbf{44.07 \pm 2.1}$ & $43.91 \pm 2.0$ & $43.61 \pm 1.7$ \\
            & SAGDA   & $46.15 \pm 2.9$ & $\mathbf{53.55 \pm 2.0}$ & $51.89 \pm 3.6$ & $50.28 \pm 3.3$ \\
        \midrule
        \multirow{4}{*}{DBLP $\to$ ACM}
            & A2GNN   & $65.08 \pm 3.1$ & $\mathbf{67.65 \pm 1.9}$ & $67.47 \pm 2.3$ & $66.69 \pm 2.4$ \\
            & SpecReg & $64.77 \pm 3.3$ & $\mathbf{67.50 \pm 1.9}$ & $67.47 \pm 2.5$ & $66.55 \pm 2.4$ \\
            & DGSDA   & $63.37 \pm 2.4$ & $\mathbf{68.08 \pm 1.5}$ & $66.61 \pm 0.5$ & $65.64 \pm 0.7$ \\
            & SAGDA   & $67.35 \pm 2.5$ & $\mathbf{69.75 \pm 2.3}$ & $68.77 \pm 3.1$ & $66.05 \pm 3.3$ \\
        \bottomrule
    \end{tabular}
    \caption{Target test accuracy (\%) on ACM/DBLP across four GDA backbones. The results are averaged over 5 trials. Best per row is in bold.}
    \label{tab:real_benchmark}
\end{table*}

We evaluate the proposed framework on the ACM and DBLP citation networks~\citep{tang2008arnetminer},
using the processed datasets from~\citet{wu2020unsupervised}.
Here nodes represent academic papers, edges represent citation links, and the task is
to predict one of six research topics.
We consider both adaptation directions, ACM $\to$ DBLP and DBLP $\to$ ACM.
To mitigate feature shift before correcting graph structure, we first align
source and target node features using an MMD penalty. Using the aligned features,
we then estimate CSS weights with PLSA, Pair-Align, or StruRW~\citep{liu2023structural}.
The estimated weights are used to adjust the source graph as described
in~\sectionref{adjust_graph}, after which we train a GNN-based GDA backbone on the
adjusted source graph and measure target domain node classification accuracy.
Because our framework estimates CSS weights and adjusts the source graph before
training, it can be combined with existing GDA backbones without changing
their architectures or objectives.
This allows us to evaluate whether structure correction provides additional
benefit on top of standard representation-alignment methods.
We compare four structure correction choices: Plain, which uses no structural
adjustment; PLSA; Pair-Align~\citep{liu2024pairwise}; and StruRW.
For each choice, we evaluate four GNN-based GDA backbones:
A2GNN~\citep{liu2024rethinking}, SpecReg~\citep{you2023graph},
DGSDA~\citep{yangdisentangled}, and SAGDA~\citep{pang2023sa}.
See~\appref{exp_details} for further details.

The results are shown in~\tabref{real_benchmark}. PLSA achieves the best target
accuracy in all eight comparisons, and Pair-Align performs close to PLSA for several GDA backbones,
i.e., DGSDA in ACM $\to$ DBLP and A2GNN and SpecReg in DBLP $\to$ ACM. Both estimators also improve over the corresponding Plain baselines and StruRW
in all eight comparisons. These results indicate that the likelihood-based estimator is
competitive across different downstream GNN-based GDA backbones, while the moment-matching
estimator is also a strong baseline in some settings.
Additional real data results on Twitch, CORA, and Airport datasets are provided
in~\appref{exp_additional}.
In~\appref{ls_css}, we further provide results on ACM/DBLP where we correct both label shift and CSS simultaneously.

\section{Discussion}
\label{sec:discussion}

In this paper, we develop a unified pairwise distribution matching framework
for CSS in GDA. The framework connects pairwise moment-matching methods with a
likelihood-based estimator, PLSA, and our theory gives rigorous finite-sample
guarantees for both approaches under the CSBM. Our theoretical results show how estimation
error depends on graph sparsity, predictor calibration, and the conditioning of
the corresponding estimation problem. Empirically, both PLSA and Pair-Align
perform well across simulated and real data benchmarks.

Our work has several limitations. We assume that conditional feature shift is absent or has been mitigated before structure correction, for example through feature alignment. However, our theory does not yet provide guarantees for the combined pipeline of feature alignment followed by structure correction. In addition, our results focus on estimating the structure-shift parameters---turning these estimates into sharp downstream guarantees for GNN prediction remains a separate and challenging problem. Finally, the analysis is limited to the CSBM, which is a stylized graph model. Extending the theory to more realistic graph data-generating models that capture degree heterogeneity and richer dependency structures is an important future direction.

\section*{Acknowledgments}
This work was supported by National Research Foundation of Korea (NRF) grants funded by the
Korean government (MSIT) (Nos. RS-2025-24523569, RS-2026-25597762, RS-2022-NR068758, and
RS-2026-25607210), by an NRF grant funded by the Korean government (MSIT) in 2026 (No.
RS-2026-25613293, Project Title: Physics- and Mathematics-Informed Causal AI Models for Robust
Analysis and Prediction under Geometry, Boundary-Condition, Parameter, and Multi-Environment
Shifts), and by the Basic Science Research Program through the NRF funded by the Ministry of
Education (No. RS-2025-25397599).

\begin{appendix}

\section{Technical details and derivations}\label{app:dist_matching_label_shift}

In this section, we provide technical details supporting the framework
in~\sectionref{dist_matching_css} and the theoretical results in~\sectionref{theory}.
We verify that the edge-conditioned family $\Pcal$ is a valid family of
conditional densities, derive the matching equation
$p_{\Ws}(z_u,z_v\mid a_{uv}=1)=\ptar(z_u,z_v\mid a_{uv}=1)$,
provide a sufficient condition under which the curvature constant $\lamminf$
used in~\thmref{plsa_finite_sample} is strictly positive, and give concrete settings
in which the lower bounds in~\assumpref{plsa_lower_bound} hold.

\subsection{{Validity of the edge-conditioned family $\Pcal$ and the matching equation}}\label{app:details_pcon}

Recall from~\sectionref{dist_matching_structure_estimation} that, for
$W\in\Wcal$, the edge-conditioned family is
\begin{align*}
\Pcal := \Big\{
p_W(z_u,z_v\mid a_{uv}=1) = \sum_{y_u,y_v=1}^{L} W_{y_u y_v}\psrc(z_u,z_v,y_u,y_v\mid a_{uv}=1)
: W\in\Wcal\Big\},
\end{align*}
with feasible parameter space
\begin{align*}
\Wcal = \Big\{
W\in\mathbb{S}^L : W\geq 0,\;
\sum_{y_u,y_v=1}^L \psrc(y_u,y_v\mid a_{uv}=1)W_{y_u y_v}=1
\Big\}.
\end{align*}
We verify two properties:
(i) each $p_W\in\Pcal$ is a valid density on $\Zcal\times\Zcal$, and
(ii) the population edge-conditioned weight matrix
$\Ws_{yy'}=\ptar(y,y'\mid a_{uv}=1)/\psrc(y,y'\mid a_{uv}=1)$
satisfies the matching equation
$p_{\Ws}(z_u,z_v\mid a_{uv}=1)=\ptar(z_u,z_v\mid a_{uv}=1)$.

\paragraph{(i) Validity of $p_W$ as a conditional density.}
Integrating $p_W(z_u,z_v\mid a_{uv}=1)$ over $\Zcal\times\Zcal$,
\begin{align*}
\iint p_W(z_u,z_v\mid a_{uv}=1)\,dz_u\,dz_v
&= \sum_{y_u,y_v} W_{y_u y_v}\iint \psrc(z_u,z_v,y_u,y_v\mid a_{uv}=1)\,dz_u\,dz_v\\
&= \sum_{y_u,y_v} W_{y_u y_v}\psrc(y_u,y_v\mid a_{uv}=1)
= 1,
\end{align*}
by the simplex constraint $W\in\Wcal$.
Nonnegativity of $p_W$ follows from $W\geq 0$.

\paragraph{{(ii) The matching equation $p_{\Ws}(\cdot\mid a_{uv}=1)=\ptar(\cdot\mid a_{uv}=1)$.}}
{Substituting $\Ws_{yy'}=\ptar(y,y'\mid a_{uv}=1)/\psrc(y,y'\mid a_{uv}=1)$
into the definition of $p_W$,
\begin{align*}
p_{\Ws}(z_u,z_v\mid a_{uv}=1)
= \sum_{y_u,y_v} \psrc(z_u,z_v,y_u,y_v\mid a_{uv}=1)
\frac{\ptar(y_u,y_v\mid a_{uv}=1)}{\psrc(y_u,y_v\mid a_{uv}=1)}.
\end{align*}
By the chain rule,
\[
\psrc(z_u,z_v,y_u,y_v\mid a_{uv}=1)
= \psrc(z_u,z_v\mid y_u,y_v,a_{uv}=1)\psrc(y_u,y_v\mid a_{uv}=1).
\]
Under the CSBM, the node features $(z_u,z_v)$ are conditionally independent of
the edge $a_{uv}$ given the labels $(y_u,y_v)$,
and conditional on the labels, $z_u$ and $z_v$ are independent.
Hence
$\psrc(z_u,z_v\mid y_u,y_v,a_{uv}=1)=\psrc(z_u\mid y_u)\psrc(z_v\mid y_v)$.
Under \assumpref{gss}, this also equals
$\ptar(z_u\mid y_u)\ptar(z_v\mid y_v)=\ptar(z_u,z_v\mid y_u,y_v,a_{uv}=1)$.
Combining,
\begin{align*}
p_{\Ws}(z_u,z_v\mid a_{uv}=1)
&= \sum_{y_u,y_v} \ptar(z_u,z_v\mid y_u,y_v,a_{uv}=1)\ptar(y_u,y_v\mid a_{uv}=1)\\
&= \sum_{y_u,y_v} \ptar(z_u,z_v,y_u,y_v\mid a_{uv}=1)
= \ptar(z_u,z_v\mid a_{uv}=1),
\end{align*}
which is the desired matching equation.}

\subsection{Sufficient condition for strictly positive Hessian curvature}\label{app:hessian_positivity}

\thmref{plsa_finite_sample} and~\thmref{plsa_calibration_bias} directly assume that
the minimum eigenvalue of the negative Hessian of the population
edge-conditioned objective
\[
\lossf(W)\defn\mathbb{E}\!\left[\log\Sf(W;\xtar_u,\xtar_v)\mid\atar_{uv}=1\right],
\]
is strictly positive,
i.e., $\lamminf\defn\lambda_{\min}\bigl(-\nabla^2_{\vech(W)}\lossf(W_f)\bigr)>0$.
Here we give one sufficient condition for this assumption. Specifically, the
following proposition shows that $\lamminf>0$ if the edge-conditioned feature representations
are sufficiently diverse within each class.

\begin{proposition}\label{prop:hessian_lower_bound}
	Suppose there exists $\nu>0$ such that, for every $y\in\Ycal$,
	\[
		\mathbb{E}\!\left[
			f(\xtar)f(\xtar)^\top
			\mid \ytar=y
		\right]
		\succeq \nu\cdot\ident_L .
	\]
	Assume also that $\qsrc(y,y')\ge q_{\min}^{(0)}>0$ for all
	$y,y'\in\Ycal$. Then
	\begin{align}\label{eqn:lamminf_bound}
		-\nabla^2_{\vech(W)}\lossf(\Wf)
		\succeq
		c_f\ident_{L(L+1)/2},
	\end{align}
	where $
		c_f
		=
		c\nu^2
		(\frac{q_{\min}^{(0)}}{\pi^{(0)}})^2
		\pmin^4$, and $c>0$ is a universal constant. In particular, $\lamminf\ge c_f>0$.
	\end{proposition}

	The lower bound in~\propref{hessian_lower_bound} depends on
$(q_{\min}^{(0)}/\pi^{(0)})^2$, so it does not degenerate with graph sparsity when
$q_{\min}^{(0)}\asymp\pi^{(0)}$. For example, in sparse graphs with
$\qsrc(y,y')\asymp 1/\nsrc$ uniformly over class pairs, both $q_{\min}^{(0)}$ and $\pi^{(0)}$
are of order $1/\nsrc$, so their ratio remains of constant order.

Although \propref{hessian_lower_bound} gives a convenient sufficient condition, it can be
conservative when $f$ is highly accurate. For example, consider a perfect one-hot predictor, i.e.,
$f(x)=e_y$ almost surely on class $y$, where $e_y$ is the $y$th standard basis vector. Then
$\mathbb{E}[f(\xtar)f(\xtar)^\top\mid\ytar=y]=e_ye_y^\top$ has rank one, so the condition
in~\propref{hessian_lower_bound} fails for every $\nu>0$. Nevertheless, the curvature can still
be positive. Indeed, in this case $\Sf(W;x_u,x_v)=\qsrc(y_u,y_v)W_{y_uy_v}$, and hence
\[
\lossf(W)
=
\sum_{y,y'=1}^L\ptar(y_u=y,y_v=y'\mid a_{uv}=1)\log\bigl(\qsrc(y,y')W_{yy'}\bigr).
\]
The negative Hessian of the objective with respect to $\vech(W)$ at $\Wf$ is diagonal, with
entries
\[
\frac{2\ptar(y_u=y,y_v=y'\mid a_{uv}=1)}{(\Wf)_{yy'}^2}
\quad\text{for }y<y',
\;\;
\frac{\ptar(y_u=y,y_v=y\mid a_{uv}=1)}{(\Wf)_{yy}^2}
\quad\text{for }y=y'.
\]
Therefore, even when the condition in~\propref{hessian_lower_bound} fails, $\lamminf>0$ as
long as every class pair has positive probability under the target edge-conditioned
distribution.

\subsection{Sufficient conditions for the likelihood lower bound}\label{app:score_lower_bound}

This section gives two concrete settings in which the lower bounds in~\assumpref{plsa_lower_bound}
hold.

\paragraph{(i) Lower bound at $\Ws$ and sparse CSBMs.}
Let $\beta_y=\ptar(y)/\psrc(y)$, $\beta_{\min}:=\min_y\beta_y$, and
$q_{\min}^{(1)}:=\min_{y,y'}\qtar(y,y')$, and suppose that $\beta_{\min},q_{\min}^{(1)}>0$.
Recall that
$p^{(e)}(y_u=y,y_v=y'\mid a_{uv}=1)=p^{(e)}(y)p^{(e)}(y')q^{(e)}(y,y')/\pi^{(e)}$ for
$e\in\{0,1\}$. Thus, by the definition of $\Ws$, for all $y,y'$,
\begin{align*}
\qsrc(y,y')\Ws_{yy'}
&=
\qsrc(y,y')
\frac{\ptar(y_u=y,y_v=y'\mid a_{uv}=1)}{\psrc(y_u=y,y_v=y'\mid a_{uv}=1)}\\
&=
\qsrc(y,y')
\frac{\ptar(y)\ptar(y')\qtar(y,y')/\pi^{(1)}}{\psrc(y)\psrc(y')\qsrc(y,y')/\pi^{(0)}}\\
&=
\beta_y\beta_{y'}\frac{\qtar(y,y')}{\pi^{(1)}}\pi^{(0)}\ge
\beta_{\min}^2\frac{q_{\min}^{(1)}}{\pi^{(1)}}\pi^{(0)}.
\end{align*}
Since the weights
$f_y(x_u)f_{y'}(x_v)$ are nonnegative and sum to one, we obtain
\[
\Sf(\Ws;x_u,x_v)
=
\sum_{y,y'=1}^L f_y(x_u)f_{y'}(x_v)\qsrc(y,y')\Ws_{yy'}
\ge
\beta_{\min}^2\frac{q_{\min}^{(1)}}{\pi^{(1)}}\pi^{(0)},
\]
for all $(x_u,x_v)$. For sparse CSBMs~\citep{deshpande2018contextual}, where
$\qtar(y,y')\asymp 1/\ntar$ uniformly over class pairs, both $q_{\min}^{(1)}$ and $\pi^{(1)}$
are of order $1/\ntar$. So the
lower bound at $\Ws$ in~\assumpref{plsa_lower_bound} is satisfied with $\taumin\asymp\beta_{\min}^2$.

\paragraph{(ii) Predictors bounded away from zero.}
Suppose that every coordinate of $f$ is at least $\gamma/L$ for some $\gamma>0$. For example,
this holds for the smoothed predictor $(1-\gamma)f+\gamma\mathbf 1/L$ with $\gamma\in(0,1]$.
Then, for any $W\in\Wcal$,
\[
\Sf(W;x_u,x_v)
\ge
\left(\frac{\gamma}{L}\right)^2\sum_{y,y'=1}^L\qsrc(y,y')W_{yy'}.
\]
The constraint in~\eqnref{Wcalcon} can be written as
$\sum_{y,y'}\psrc(y)\psrc(y')\qsrc(y,y')W_{yy'}=\pi^{(0)}$. Since $\psrc(y)\psrc(y')\le1$ and
all terms are nonnegative, this gives $\sum_{y,y'}\qsrc(y,y')W_{yy'}\ge\pi^{(0)}$, and hence
\[
\Sf(W;x_u,x_v)
\ge
\left(\frac{\gamma}{L}\right)^2\pi^{(0)}
\text{ for all }W\in\Wcal.
\]
Since $\Wf,\Ws\in\Wcal$, both lower bounds in~\assumpref{plsa_lower_bound} hold with
$\taumin=(\gamma/L)^2$.

\section{Experimental details}\label{app:exp_details}
This section details the experimental setup and implementations for the numerical studies presented in~\sectionref{numerical_experiments}.

\subsection{Datasets}

\paragraph{CSBM}

We give details of the simulated data generated from the CSBM described
in~\sectionref{numerical_experiments}. For each experimental run, we generate
two independent source data from the same source CSBM, one for training the
source predictor and the other for calibrating the predictor via BCTS. We also
generate an independent target data from the target CSBM. The node features
are generated as $20$-dimensional Gaussian vectors. Specifically, for a node
with class label $y$, the feature vector is drawn from
$\mathcal{N}(\mu_y,\sigma^2\ident)$, where we set $\sigma=1$. The
class-conditional mean vectors $\mu_y$ are sampled from the prior distribution
$\mathcal{N}(0,\ident/20)$.

Let $Q^{(0)}\in\mathbb{R}^{L\times L}$ and
$Q^{(1)}\in\mathbb{R}^{L\times L}$ denote the source and target connection
probability matrices, respectively, where
$
    (Q^{(e)})_{yy'} = q^{(e)}(y,y'), e\in\{0,1\}.
$
We then generate $5000$ nodes for each of the source training,
source calibration, and target graphs under the binary class case with a uniform
class prior. To introduce CSS, we fix the source connection probabilities while
varying the target connection probabilities.
Specifically, the source connection matrix is fixed as
\[
    Q^{(0)}
    =
    \begin{bmatrix}
        0.02 & 0.005 \\
        0.005 & 0.02
    \end{bmatrix}.
\]
For the target domain, the connection matrix is defined with variable
parameters $p_1$, $p_2$, and $q$ as
\[
    Q^{(1)}
    =
    \begin{bmatrix}
        p_1 & q \\
        q & p_2
    \end{bmatrix},
\]
where
$
    p_1 \in \{0.01,0.015,0.02,0.025,0.03\},
    p_2 \in \{0.01,0.015\},
    q \in \{0.0025,0.0075\}.
$
The results corresponding to these settings are presented
in~\figureref{fig1}.

\paragraph{ACM and DBLP}

We use the processed versions of the ACM and DBLP datasets provided
by~\citet{wu2020unsupervised}, which are originally curated from the ArnetMiner
system~\citep{tang2008arnetminer}. In these graphs, nodes correspond to
academic papers and edges represent undirected citation relationships. The node
features are bag-of-words vectors representing paper content, and each paper is
assigned to one of six research topics: Database, Data Mining, Artificial
Intelligence, Computer Vision, Information Security, and High Performance
Computing. The ACM dataset is based on ACMv9 and consists of papers published
between 2000 and 2010, while the DBLP dataset is based on DBLPv8 and consists
of papers published after 2010. This temporal separation, together with
differences in publication venues, naturally induces distribution shift between
the two domains.

The dataset statistics are as follows:
\begin{itemize}
    \item ACM: $7410$ nodes and $22046$ edges.
    \item DBLP: $5578$ nodes and $14580$ edges.
\end{itemize}

We evaluate two adaptation directions, ACM $\rightarrow$ DBLP and
DBLP $\rightarrow$ ACM. For each direction, we split the source graph into
$70\%$ for training the source predictor and $30\%$ for calibration. After
estimating the CSS importance weights, we apply the edge reweighting scheme
described in~\sectionref{adjust_graph} to construct an adjusted source graph.
The downstream GNN is then trained on the adjusted source graph and evaluated
on the target graph.

\subsection{Training details and network architectures}\label{app:training_details}

Both PLSA and Pair-Align need a base source predictor for their implementation.
In all experiments, we use an MLP with one hidden layer and ReLU activation,
trained on the source data (without the source graph) using the Adam optimizer
with a learning rate of $10^{-3}$. After training, we apply BCTS calibration on
a held-out calibration set to improve the predictor's calibration.
For the CSBM experiments, the hidden layer has 32 units and the model is trained
for 60 epochs with batch size 256. For the ACM and DBLP experiments, the hidden
layer has 16 units and the model is trained for 50 epochs with batch size 64.

For the ACM and DBLP experiments, once the importance weights are estimated,
we reweight the source graph following the procedure described
in~\sectionref{adjust_graph}. We then train GNNs on this adjusted source graph
for target label prediction. All four GDA methods (A2GNN~\citep{liu2024rethinking}, DGSDA~\citep{yangdisentangled},
SpecReg~\citep{you2023graph}, and SAGDA~\citep{pang2023sa})
use the same backbone architecture: a three-layer GCN encoder with
hidden dimension $32$, ReLU activations after each GCN layer, and a two-layer
MLP classifier with hidden dimension $32$ and output dimension $L$, where $L$
is the number of classes. Using the same backbone across all methods ensures that the
comparison focuses on the effect of structure correction rather than differences in model capacity. The backbone is
trained for $50$ epochs using the Adam optimizer, with learning rate $10^{-3}$
for A2GNN, DGSDA, and SpecReg, and $4\times 10^{-3}$ for SAGDA.
Method-specific hyperparameters, such as adversarial weights, spectral
regularization weights, and MMD coefficients, follow the defaults reported in
the respective original papers.

After training the source-domain MLP and applying BCTS calibration, we estimate
the label-shift importance weights
$\widehat\beta_y \approx p^{(1)}(y)/p^{(0)}(y)$ using MLLS
\citep{garg2020unified} on the calibrated target predictions. To improve
stability when the calibration set is small, we include an optional
penalty $\lambda_w\sum_y(\beta_y-1)^2$, which encourages the estimated
label-shift weights to be close to $1$. The empirical edge densities
$\widehat\pi^{(0)}$ and $\widehat\pi^{(1)}$ are computed as the
upper-triangular edge rates of $\Asrc$ and $\Atar$, respectively. Given an
edge-conditioned label-pair ratio estimate $\widehat W$, obtained either from
PLSA or from Pair-Align, we recover the CSS importance weights as
$\widehat r_{yy'}=\widehat W_{yy'}\widehat\pi^{(1)}/
(\widehat\beta_y\widehat\beta_{y'}\widehat\pi^{(0)})$, and use these weights
to adjust the source graph as described in~\sectionref{adjust_graph}.

\paragraph{Implementation of PLSA and Pair-Align.}
For the PLSA objective in~\eqnref{plsa_emp}, we run the EG algorithm for
$3000$ iterations (with early stopping in the CSBM experiments), with step size $\eta=5\times 10^{-2}$. We additionally
include a quadratic penalty
$\lambda_{\mathrm{PLSA}}\cdot\|W-\mathbf{1}\mathbf{1}^{\top}\|_F^2$. The Pair-Align baseline is solved
using the implementation released by~\citet{liu2024pairwise}, with an optional quadratic penalty $\lambda_{\mathrm{Pair}}\cdot\|w-\mathbf{1}\|_2^2$ as in the original
paper.

\paragraph{Compute resources.}
All experiments were run on local Linux servers equipped with NVIDIA GeForce
RTX 4090 GPUs with 24GB memory and NVIDIA RTX 6000 Ada Generation GPUs with 48GB memory. Independent trials and hyperparameter settings
were run in parallel on available GPUs. For the real-data experiments, a single
run for one dataset, adaptation direction, method, and backbone took approximately 10-11
seconds on average, including data loading and model cold start. The experiments
used lightweight MLP/GCN architectures and did not require large-scale GPU
resources.

\subsection{Experiment pipeline and hyperparameter selection}
\label{app:pipeline}

We describe the experiment pipeline and hyperparameter selection used for the
ACM/DBLP experiments in~\sectionref{numerical_experiments} and the additional
real data experiments in~\appref{exp_additional}. Before estimating structure
shift, we first apply MMD-based feature alignment to reduce feature mismatch between
the source and target node features, and vary
$\lambda_{\mathrm{MMD}}\in\{0.01,0.1,1.0\}$ to obtain aligned feature
representations.
Concretely, for each fixed value of $\lambda_{\mathrm{MMD}}$, the feature
alignment map is trained by minimizing the source classification loss together
with an MMD penalty between source and target representations.
We then train the source-domain MLP predictor on the source
data, calibrate it using BCTS on a held-out source calibration set, and use the
calibrated predictions for label-shift and CSS estimation. For label shift, we
use the MLLS shrinkage penalty with $\lambda_w\in\{0,0.1,1.0\}$. For CSS
estimation, we select the PLSA penalty from
$\lambda_{\mathrm{PLSA}}\in\{0, 0.01, 0.1, 0.5\}$ and the Pair-Align
penalty from $\lambda_{\mathrm{Pair}}\in\{0,0.1,1,10\}$. For PLSA, we optionally apply temperature smoothing to the calibrated
predictions before solving the likelihood objective, with
$\lambda_{\mathrm{sm}}\in\{0.1,0.5,1.0,2.5\}$.

For StruRW, we follow the original edge-weight interpolation
scheme~\citep{liu2023structural} and use
$(1-\lambda)\mathbf{1}\mathbf{1}^{\top}+\lambda\widehat r$ for source graph
adjustment, with $\lambda\in\{0.2,0.6,1.0\}$. Here $\lambda=1$ uses the
estimated structure weights directly, while smaller values shrink the correction
toward the no-structure-shift baseline. We apply the same interpolation rule to
PLSA and Pair-Align.

\subsection{Optimization via exponentiated gradient (EG) algorithm}
\label{subsec:optimization_eg}

To efficiently solve the maximization problem in~\eqnref{plsa_emp},
we use the exponentiated gradient (EG) algorithm~\citep{kivinen1997exponentiated}.
The edge-conditioned PLSA estimator optimizes a symmetric matrix
$W\in\mathbb{S}^L$ over the feasible set $\Wcal$. We introduce
a reparameterization variable $\Theta\in\R^{L\times L}$ defined by
\[
\Theta_{y y'}
\defn
\frac{\psrc(y)\psrc(y')\qsrc(y,y')}{\pi^{(0)}}W_{y y'},
\qquad y,y'\in\Ycal.
\]
By the definition of the edge-conditioned source label-pair distribution, under the CSBM,
\[
\frac{\psrc(y)\psrc(y')\qsrc(y,y')}{\pi^{(0)}}
=
\psrc(y_u=y,y_v=y'\mid \asrc_{uv}=1).
\]
Hence the simplex constraint defining $\Wcal$ gives
\[
\sum_{y,y'}\Theta_{yy'}
=
\sum_{y,y'}
\psrc(y_u=y,y_v=y'\mid \asrc_{uv}=1)W_{yy'}
=
1.
\]
Thus $\Theta$ lies in the probability simplex in $\R^{L^2}$. Moreover, since
$W$ and $\qsrc$ are symmetric, $\Theta$ is symmetric as well.
The empirical objective $\losshf(W)$
can then be rewritten as a concave function $\mathcal L(\Theta)$ through the
linear change of variables $W=W(\Theta)$. The multiplicative EG update is
given by
$
\Theta^{(t+1)}
\propto
\Theta^{(t)}
\odot
\exp\!\left(
\eta\nabla_\Theta \mathcal L(\Theta^{(t)})
\right),
$
followed by normalization, where here $\odot$ denotes element-wise multiplication.
This simple renormalization gives an efficient implementation of the projection
step onto the simplex constraint, avoiding the computational overhead of
Euclidean projection.

\section{Additional experimental results}\label{app:exp_additional}
In this section, we provide additional experimental results on both synthetic and real-world datasets.
The real-data experiments in
Tables~\ref{tab:twitch_benchmark},~\ref{tab:cora_benchmark}, and~\ref{tab:benchmark_airport}
follow the same feature-alignment, label-shift estimation, graph-adjustment, and downstream GDA
procedure described in~\appref{pipeline}.
Additionally, in~\appref{ls_css}, we consider a modified procedure on ACM/DBLP that
corrects label shift jointly with CSS, where the estimated label-shift weights
$\widehat\beta_y$ are also used to account for label shift in feature alignment and in training
the downstream GDA backbone.

\begin{figure*}
    \centering
    \includegraphics[width=0.8\textwidth]{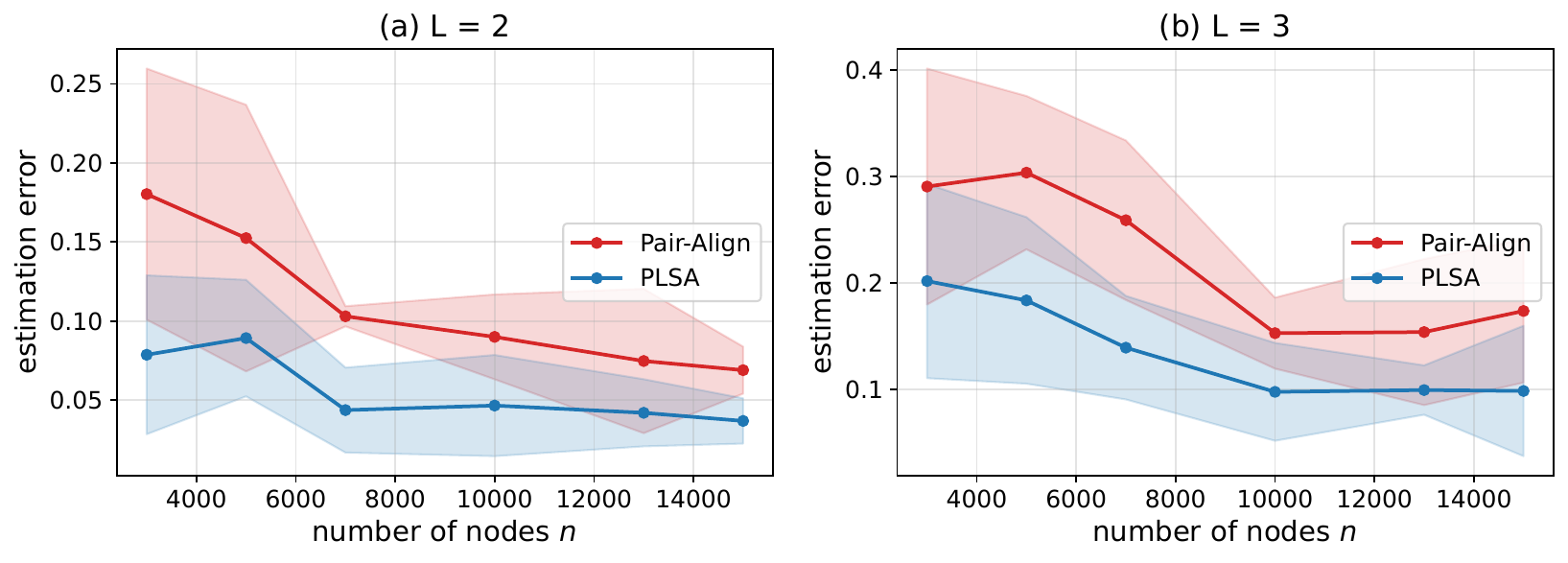}
    \caption{Estimation error of the CSS importance weights as the number of
    source and target graph nodes ($\nsrc=\ntar$) varies under the CSBM with
    binary ($L=2$) and three-class ($L=3$) settings. Results are averaged over
    $5$ trials.}
    \label{fig:fig2}
\end{figure*}

\subsection{Additional CSBM experiments with varying graph sizes}
We additionally evaluate the effect of the graph size on CSS estimation under
the CSBM. The data generation protocol is the same as in
\sectionref{numerical_experiments}, where node labels are sampled uniformly, and
node features are generated from class-conditional Gaussian distributions. We
vary the number of nodes in both the source and target graphs as
$\nsrc=\ntar\in\{3000,5000,7000,10000,13000,15000\}$, and consider both
binary ($L=2$) and three-class ($L=3$) settings.

For the binary case, the source and target connection probability matrices are
fixed as
\[
    Q^{(0)}
    =
    \begin{bmatrix}
        0.02 & 0.005 \\
        0.005 & 0.02
    \end{bmatrix},
    \qquad
    Q^{(1)}
    =
    \begin{bmatrix}
        0.03 & 0.0075 \\
        0.0075 & 0.01
    \end{bmatrix}.
\]
For the three-class case, we use
\[
    Q^{(0)}
    =
    \begin{bmatrix}
        0.02 & 0.005 & 0.005 \\
        0.005 & 0.02 & 0.005 \\
        0.005 & 0.005 & 0.02
    \end{bmatrix},
    \qquad
    Q^{(1)}
    =
    \begin{bmatrix}
        0.03 & 0.005 & 0.0025 \\
        0.005 & 0.015 & 0.001 \\
        0.0025 & 0.001 & 0.01
    \end{bmatrix}.
\]
The results are shown in~\figureref{fig2}. As the number of nodes increases,
the estimation errors of both PLSA and Pair-Align generally decrease, which is consistent with the
dependence on the number of nodes shown in~\thmref{plsa_finite_sample}
and~\thmref{pairalign_finite_sample}. PLSA achieves lower error than Pair-Align for every
graph size in both the binary and three-class settings.

\subsection{Twitch dataset}

We evaluate our framework on the Twitch social network datasets, originally
released as the Twitch Social Networks
dataset.\footnote{https://snap.stanford.edu/data/twitch-social-networks.html}
The datasets consist of user-user networks from six regions: Germany (DE),
England (ENGB), Spain (ES), France (FR), Portugal (PT), and Russia (RU).
Nodes correspond to Twitch users, and edges represent friendship links between
users. Node features are extracted from user information such as preferred
games, geographical location, and streaming habits. The prediction task is
binary node classification, where the goal is to predict whether a user uses
explicit language.
In our experiments, we use the Germany and England domains, denoted by DE and
ENGB, respectively, and evaluate both directions, DE $\to$ ENGB and
ENGB $\to$ DE. The dataset statistics are as follows:
\begin{itemize}
    \item ENGB: $7126$ nodes, $35324$ edges.
    \item DE: $9498$ nodes, $153138$ edges.
\end{itemize}
Both graphs have $3170$-dimensional node features and binary labels.

\begin{table*}[t]
    \centering
    \small
    \setlength{\tabcolsep}{4pt}
    \begin{tabular}{ll|cccc}
        \toprule
        Setting & Downstream model & Plain & PLSA & Pair-Align & StruRW \\
        \midrule
        \multirow{4}{*}{Twitch DE $\to$ ENGB}
            & A2GNN   & 58.63 $\pm$ 0.5 & 58.79 $\pm$ 0.6 & \textbf{58.85 $\pm$ 0.6} & 58.82 $\pm$ 0.5 \\
            & SpecReg & 58.65 $\pm$ 0.5 & 58.79 $\pm$ 0.6 & \textbf{58.88 $\pm$ 0.6} & 58.79 $\pm$ 0.5 \\
            & DGSDA   & 58.09 $\pm$ 0.6 & \textbf{58.88 $\pm$ 0.4} & \textbf{58.88 $\pm$ 0.4} & 58.67 $\pm$ 0.2 \\
            & SAGDA   & 57.57 $\pm$ 1.3 & \textbf{57.88 $\pm$ 0.8} & 57.75 $\pm$ 1.0 & 57.82 $\pm$ 0.8 \\
        \midrule
        \multirow{4}{*}{Twitch ENGB $\to$ DE}
            & A2GNN   & 64.99 $\pm$ 1.3 & 65.85 $\pm$ 0.6 & \textbf{65.98 $\pm$ 0.5} & 65.72 $\pm$ 0.6 \\
            & SpecReg & 64.97 $\pm$ 1.3 & 65.71 $\pm$ 0.7 & \textbf{66.02 $\pm$ 0.3} & 65.68 $\pm$ 0.4 \\
            & DGSDA   & 63.03 $\pm$ 0.9 & 64.05 $\pm$ 1.0 & \textbf{64.11 $\pm$ 0.9} & 63.97 $\pm$ 1.0 \\
            & SAGDA   & 41.32 $\pm$ 0.7 & \textbf{65.48 $\pm$ 0.5} & 65.46 $\pm$ 0.5 & 63.94 $\pm$ 0.7 \\
        \bottomrule
    \end{tabular}
    \caption{Target test accuracy (\%) on Twitch dataset. The results are averaged over 5 trials. Best per row is in
    bold.}
    \label{tab:twitch_benchmark}
\end{table*}

We use the same architecture, hyperparameters, and experiment pipeline described
in~\appref{training_details} and~\appref{pipeline}. The results are presented
in~\tabref{twitch_benchmark}. PLSA and Pair-Align perform well on Twitch in both directions, and their accuracies are comparable for all four downstream models. Pair-Align achieves the best accuracy in most settings, while PLSA achieves the best accuracy when SAGDA is used as the downstream model.
StruRW also remains competitive, particularly in the DE $\to$ ENGB direction.
Overall, the results show that PLSA and Pair-Align are effective on Twitch dataset.

\subsection{CORA dataset}

Next, we evaluate both Pair-Align and PLSA on the CORA citation network~\citep{bojchevski2017deep}. In this dataset, nodes represent scientific publications, edges represent citation links, and the task is to classify papers into research topics. In~\citet{gui2022good}, the dataset is split based on Word and Degree. Following~\citet{liu2023structural}, which reports that the Degree-based split exhibits substantial CSS, we focus on the Degree-split version. The original dataset contains 70 classes. For our experiments, we subsample the $L$ classes, $L\in\{6,8\}$, with the largest number of source examples.
After subsampling, the dataset statistics of the CORA dataset are as follows:
\begin{itemize}
\item {Source graph}: For $L=6$, the graph contains 3,141 nodes and 21,378 edges; for $L=8$, it contains 3,961 nodes and 26,680 edges.
\item {Target graph}: For $L=6$, the graph contains 663 nodes and 54 edges; for $L=8$, it contains 876 nodes and 86 edges.
\end{itemize}

We use the same architecture, hyperparameters, and experiment pipeline described
in~\appref{training_details} and~\appref{pipeline}. The results are presented
in~\tabref{cora_benchmark}. We observe that both PLSA and Pair-Align generally
improve over the Plain baseline. On CORA, Pair-Align achieves the best accuracy
in four of the eight settings, while PLSA and StruRW remain competitive and PLSA improves over Plain in most settings. The performance of most methods decreases slightly when moving from
$L=6$ to $L=8$, likely because the classification task becomes more difficult
as the number of classes increases.

\begin{table*}[t]
    \centering
    \small
    \setlength{\tabcolsep}{4pt}
    \begin{tabular}{ll|cccc}
        \toprule
        Setting & Downstream model & Plain & PLSA & Pair-Align & StruRW \\
        \midrule
        \multirow{4}{*}{CORA ($L=6$)}
            & A2GNN   & 70.90 $\pm$ 1.1 & 71.24 $\pm$ 1.3 & 71.13 $\pm$ 1.1 & \textbf{71.43 $\pm$ 1.4} \\
            & SpecReg & 70.98 $\pm$ 0.9 & \textbf{71.32 $\pm$ 1.1} & 71.09 $\pm$ 1.1 & \textbf{71.32 $\pm$ 1.3} \\
            & DGSDA   & 69.74 $\pm$ 1.4 & 70.30 $\pm$ 1.5 & \textbf{70.45 $\pm$ 1.2} & 70.23 $\pm$ 1.8 \\
            & SAGDA   & 71.09 $\pm$ 2.2 & 72.03 $\pm$ 1.9 & \textbf{72.67 $\pm$ 1.2} & 71.47 $\pm$ 0.8 \\
        \midrule
        \multirow{4}{*}{CORA ($L=8$)}
            & A2GNN   & 68.28 $\pm$ 2.1 & 69.50 $\pm$ 1.4 & 69.45 $\pm$ 1.2 & \textbf{69.56 $\pm$ 1.2} \\
            & SpecReg & 68.19 $\pm$ 2.1 & 69.33 $\pm$ 1.3 & \textbf{69.50 $\pm$ 1.2} & 69.47 $\pm$ 1.1 \\
            & DGSDA   & 66.43 $\pm$ 2.6 & \textbf{67.57 $\pm$ 1.9} & 66.63 $\pm$ 2.4 & 67.28 $\pm$ 1.8 \\
            & SAGDA   & 70.81 $\pm$ 1.4 & 70.33 $\pm$ 2.0 & \textbf{71.29 $\pm$ 1.1} & 71.21 $\pm$ 1.5 \\
        \bottomrule
    \end{tabular}
    \caption{Target test accuracy (\%) on CORA dataset with $L=6$ and $L=8$ classes.
    The results are averaged over 5 trials. Best per row is in
    bold.}
    \label{tab:cora_benchmark}
\end{table*}

\subsection{Airport dataset}

The Airport dataset~\citep{zhu2021transfer}\footnote{https://github.com/GentleZhu/EGI/tree/main/data} is a real-world graph dataset consisting of three domains: Brazil (B), Europe (E), and the USA (U). In each domain, nodes represent airports and edges represent flight connections. The nodes are categorized into four classes according to their activity level, typically measured by the number of flights or passenger throughput.
The dataset statistics of the Airport dataset are as follows:
\begin{itemize}
	\item Brazil: 131 nodes, 2,148 edges.
	\item Europe: 399 nodes, 11,990 edges.
	\item USA: 1,190 nodes, 27,198 edges.
\end{itemize}
We refer the reader to~\citet{zhu2021transfer, liu2024revisiting} for further details on the Airport dataset.

As the original dataset does not contain node features, we synthetically generate 32-dimensional features from a Gaussian distribution $\mathcal{N}(\mu_y\ones,\sigma^2 \ident)$, where $\mu_y \in \{-0.5,0,0.5,1\}$ and $\sigma=1$. Here $\ones$ denotes the all-ones vector, so each mean $\mu_y$ corresponds to a constant vector. As noted by~\citet{liu2024revisiting}, the Airport dataset is dominated by structural shift, which makes it well-suited for studying CSS.
Since a sufficiently large source graph is needed to train a calibrated
predictor, we use USA as the source domain and Brazil and Europe as target
domains. The results are shown in~\tabref{benchmark_airport}. Across both adaptation
directions and downstream backbones, PLSA-based graph reweighting consistently
improves target accuracy over Plain. On USA $\to$ Europe, PLSA achieves the best accuracy for three of the four downstream
models, while Pair-Align achieves the best accuracy for SAGDA. On USA $\to$ Brazil, both PLSA and Pair-Align achieve high accuracy, each performing best for two of the four backbones.

\begin{table*}[t]
    \centering
    \small
    \setlength{\tabcolsep}{4pt}
    \begin{tabular}{ll|cccc}
        \toprule
        Setting & Downstream model & Plain & PLSA & Pair-Align & StruRW \\
        \midrule
        \multirow{4}{*}{USA $\to$ Brazil}
            & A2GNN   & 40.57 $\pm$ 4.1 & 49.62 $\pm$ 3.6 & \textbf{50.94 $\pm$ 6.5} & 44.15 $\pm$ 0.4 \\
            & SpecReg & 40.19 $\pm$ 3.9 & 44.15 $\pm$ 4.6 & \textbf{51.51 $\pm$ 5.7} & 43.96 $\pm$ 1.1 \\
            & DGSDA   & 47.74 $\pm$ 7.1 & \textbf{50.00 $\pm$ 4.6} & 48.11 $\pm$ 2.3 & 31.89 $\pm$ 9.3 \\
            & SAGDA   & 49.81 $\pm$ 7.2 & \textbf{62.64 $\pm$ 4.9} & 55.28 $\pm$ 8.3 & 62.26 $\pm$ 5.1 \\
        \midrule
        \multirow{4}{*}{USA $\to$ Europe}
            & A2GNN   & 34.91 $\pm$ 1.1 & \textbf{41.37 $\pm$ 4.2} & 38.32 $\pm$ 4.0 & 39.44 $\pm$ 3.6 \\
            & SpecReg & 35.03 $\pm$ 1.0 & \textbf{40.12 $\pm$ 5.3} & 37.64 $\pm$ 2.1 & 37.27 $\pm$ 2.1 \\
            & DGSDA   & 38.51 $\pm$ 4.6 & \textbf{42.55 $\pm$ 5.0} & 38.01 $\pm$ 1.9 & 37.83 $\pm$ 0.5 \\
            & SAGDA   & 40.25 $\pm$ 4.4 & 52.67 $\pm$ 2.5 & \textbf{53.54 $\pm$ 1.0} & 51.30 $\pm$ 2.4 \\
        \bottomrule
    \end{tabular}
    \caption{Target test accuracy (\%) on Airport datasets.
    The results are averaged over 5 trials. Best per row is in
    bold.}
    \label{tab:benchmark_airport}
\end{table*}

\subsection{Effect of calibration}

Our theoretical results in~\sectionref{theory} show that the estimation error
of PLSA consists of both a finite-sample term and a miscalibration term. Thus,
calibration plays an important role in the consistency and accuracy of our
method. To examine this effect empirically, we conduct an ablation study using
CSBM simulations.

Specifically, we generate graphs with $5000$ nodes for each of the source
training, source calibration, and target datasets. The source and target
connection probability matrices, $Q^{(0)}$ and $Q^{(1)}$, are set as
\begin{align*}
\begin{cases}
    Q^{(0)}
    &=
    \begin{bmatrix}
        0.02 & 0.005 \\
        0.005 & 0.02
    \end{bmatrix},
    \\[10pt]
    Q^{(1)}
    &=
    \begin{bmatrix}
        x & 0.0025 \\
        0.0025 & 0.01
    \end{bmatrix},
\end{cases}
\end{align*}
where $x$ varies over $\{0.01,0.015,0.02,0.025\}$ for settings
(I, V), (II, VI), (III, VII), and (IV, VIII), respectively. We consider two
scenarios: uniform class priors (settings I--IV) with class probabilities
$(0.5,0.5)$, and imbalanced class priors (settings V--VIII) with class
probabilities $(0.2,0.8)$.

\begin{table}[t]
\centering
\begin{tabular}{lcccc}
\toprule
\multicolumn{5}{c}{\textbf{Uniform class priors}} \\
\midrule
Setting & I ($x=0.01$) & II ($x=0.015$) & III ($x=0.02$) & IV ($x=0.025$) \\
\midrule
PLSA (Cal.) & $0.0957 \pm 0.0208$ & $0.1035 \pm 0.0274$ & $0.1083 \pm 0.0317$ & $0.1126 \pm 0.0369$ \\
PLSA (Uncal.) & $0.1583 \pm 0.0731$ & $0.1703 \pm 0.0884$ & $0.1761 \pm 0.0978$ & $0.1756 \pm 0.1019$ \\
Pair-Align & $0.2200 \pm 0.1021$ & $0.2400 \pm 0.1250$ & $0.2481 \pm 0.1395$ & $0.2511 \pm 0.1499$ \\
\bottomrule
\end{tabular}
\vspace{4pt}
\begin{tabular}{lcccc}
\toprule
\multicolumn{5}{c}{\textbf{Imbalanced class priors}} \\
\midrule
Setting & V ($x=0.01$) & VI ($x=0.015$) & VII ($x=0.02$) & VIII ($x=0.025$) \\
\midrule
PLSA (Cal.) & $0.1159 \pm 0.0837$ & $0.1093 \pm 0.0756$ & $0.1008 \pm 0.0749$ & $0.0982 \pm 0.0713$ \\
PLSA (Uncal.) & $0.1520 \pm 0.0256$ & $0.1804 \pm 0.0399$ & $0.2004 \pm 0.0518$ & $0.2130 \pm 0.0601$ \\
Pair-Align & $0.1382 \pm 0.0539$ & $0.1746 \pm 0.0247$ & $0.1941 \pm 0.0382$ & $0.2206 \pm 0.0419$ \\
\bottomrule
\end{tabular}
\vspace{4pt}
\caption{Ablation on calibration: estimation error of the importance weights (CSBM, $n{=}5000$, $L{=}2$). The results are averaged over 5 trials.}
\label{tab:calib-ablation}
\end{table}

The results are presented in~\tabref{calib-ablation}. Calibration substantially
improves the performance of PLSA across all settings. In contrast, removing the
calibration step leads to noticeably larger errors, and in some settings the
uncalibrated version performs worse than Pair-Align. This confirms the role
of the miscalibration term in our theory. At the same time, uncalibrated PLSA
still performs comparably to, or better than, Pair-Align in several settings,
suggesting that soft probabilistic predictions can provide useful fine-grained
information beyond hard pairwise assignments.

\subsection{Combining label shift and CSS correction}\label{app:ls_css}

In many practical settings, conditional feature shift, label shift, and CSS often occur
simultaneously~\citep{liu2024revisiting}. While our analysis mainly focuses on CSS because label shift can be
handled by established methods~\citep{lipton2018detecting,garg2020unified}, incorporating
label-shift correction into our framework is also straightforward. Computing $\widehat r_{yy'}$ from
$\widehat W_{yy'}$ in~\sectionref{adjust_graph} already requires estimates $\widehat\beta_y$ of the label-shift
weights $\beta_y=\ptar(y)/\psrc(y)$, and~\citet{liu2024pairwise} similarly combine Pair-Align with
BBSE. In the procedure of~\appref{pipeline}, however, label shift is accounted for only in
computing $\widehat r_{yy'}$, and the feature alignment map and the downstream GDA backbone
ignore it. To better correct for label shift, we then also use $\widehat\beta$ for importance
weighting in feature alignment~\citep{wu2025prominent} and in training the downstream GDA
backbone.

Specifically, we follow the procedure of~\appref{pipeline} with the following three changes. First, we
estimate $\widehat\beta$ from the raw features before feature alignment, rather than from the
original source predictor trained on the aligned features, since aligning the
marginal feature distributions under label shift also changes the class-conditional feature
distributions~\citep{chen2021domain,tachet2020domain,wu2025prominent}. We run MLLS~\citep{saerens2002adjusting,garg2020unified}
with a linear softmax classifier trained on the raw source features and calibrated by vector
scaling~\citep{guo2017calibration,alexandari2020maximum}, and we use this $\widehat\beta$ in all
later steps. Second, we optionally train the
feature alignment map with an importance-weighted MMD penalty, where each source node $u$ is
sampled with probability proportional to $\widehat\beta_{y_u}$, so that the sampled source labels
follow the estimated target label distribution. Third, we optionally weight the source
classification loss of the GDA backbone by $\widehat\beta_{y_u}$. These two options are
selected together with the other hyperparameters on the validation set.

\begin{table*}[t]
    \centering
    \small
    \setlength{\tabcolsep}{4pt}
    \begin{tabular}{llcccc}
        \toprule
        Setting & Backbone & Plain & PLSA & Pair-Align & StruRW \\
        \midrule
        \multirow{4}{*}{ACM $\to$ DBLP}
            & A2GNN   & $64.10 \pm 7.6$ & $\mathbf{68.60 \pm 5.1}$ & $66.56 \pm 6.3$ & $63.16 \pm 6.1$ \\
            & SpecReg & $63.88 \pm 7.7$ & $\mathbf{68.23 \pm 5.3}$ & $66.39 \pm 6.5$ & $62.97 \pm 6.2$ \\
            & DGSDA   & $48.93 \pm 6.4$ & $\mathbf{64.09 \pm 7.6}$ & $57.44 \pm 6.9$ & $54.54 \pm 7.6$ \\
            & SAGDA   & $63.64 \pm 8.0$ & $\mathbf{74.13 \pm 8.3}$ & $68.97 \pm 7.2$ & $64.34 \pm 6.8$ \\
        \midrule
        \multirow{4}{*}{DBLP $\to$ ACM}
            & A2GNN   & $72.22 \pm 1.2$ & $\mathbf{73.94 \pm 1.6}$ & $73.34 \pm 1.3$ & $73.14 \pm 0.9$ \\
            & SpecReg & $72.27 \pm 0.9$ & $\mathbf{73.90 \pm 1.6}$ & $73.18 \pm 1.2$ & $73.12 \pm 0.9$ \\
            & DGSDA   & $71.81 \pm 0.9$ & $\mathbf{72.24 \pm 1.7}$ & $72.08 \pm 1.1$ & $71.79 \pm 1.1$ \\
            & SAGDA   & $72.19 \pm 4.0$ & $\mathbf{74.44 \pm 1.2}$ & $73.35 \pm 3.1$ & $73.66 \pm 2.0$ \\
        \bottomrule
    \end{tabular}
    \caption{Target test accuracy (\%) on ACM/DBLP when label shift is corrected
    jointly with CSS. The results are averaged over 5 trials. Best per row is in bold.}
    \label{tab:ls_css}
\end{table*}

The results on ACM/DBLP are presented in~\tabref{ls_css}. Comparing with~\tabref{real_benchmark},
correcting label shift improves the accuracy across all methods and backbones. With label shift corrected, PLSA achieves the best accuracy for every backbone in both
directions. These results show that label-shift correction can be effectively combined with CSS correction in
a straightforward way and that CSS correction can be beneficial even after label shift is corrected.

\section{Additional theoretical results}\label{app:theory_extensions}
In this section, we provide additional theoretical results. In~\appref{fully_empirical_plsa}, we
bound the error of PLSA and Pair-Align when the source quantities that are treated as known in
Theorems~\ref{thm:plsa_finite_sample} and~\ref{thm:pairalign_finite_sample} are estimated from the
source graph. In~\appref{approx_invariance}, we bound the error of PLSA when the conditional
feature invariance in~\assumpref{gss} holds only approximately. In~\appref{css_weights_error},
we bound the error of the CSS importance weights used to adjust the source graph in~\sectionref{adjust_graph}.
Throughout, the source predictor $f$ used in PLSA and the classifier $h$ used in Pair-Align are treated as fixed.

\subsection{Error bounds when source quantities are estimated}\label{app:fully_empirical_plsa}

Theorems~\ref{thm:plsa_finite_sample} and~\ref{thm:pairalign_finite_sample} assume that the feasible set is known, and
Theorem~\ref{thm:plsa_finite_sample} also assumes that $\qsrc$ is known. Here we estimate them from the source graph.

First, we consider PLSA. Plugging estimates of $\qsrc$ and $\Wcal$ into the PLSA
estimator~\eqref{eqn:plsa_emp} gives the following plug-in estimator
\begin{align}
\Wt\in\argmax_{W\in\Wtcal}
\sum_{u<v:\atar_{uv}=1}
\log\!\left\{
\sum_{y,y'}
 f_y(\xtar_u)f_{y'}(\xtar_v)
\qhsrc(y,y')W_{yy'}
\right\},
\label{eqn:plsa_emp_plugin}
\end{align}
where
\[
\Wtcal=
\left\{
W\in\mathbb S^L:W\ge0,\quad
\sum_{y,y'}
\phsrc(y_u=y,y_v=y'\mid a_{uv}=1)W_{yy'}=1
\right\}.
\]
Here $\phsrc(y,y')$, $\qhsrc(y,y')$, and $\widehat\pi^{(0)}$ are the fractions of ordered source node
pairs corresponding to $\psrc(y,y')=\psrc(y)\psrc(y')$, $\qsrc(y,y')$, and $\pi^{(0)}$, and
$\phsrc(y_u=y,y_v=y'\mid a_{uv}=1)$ is the fraction of
pairs with labels $(y,y')$ among connected source node pairs.
The following theorem extends~\thmref{plsa_finite_sample} to $\Wt$, whose proof is given
in~\appref{proof_plsa_fully_plugin}.

\begin{theorem}\label{thm:plsa_fully_plugin}
Suppose the assumptions of Theorem~\ref{thm:plsa_finite_sample} hold, and assume that $n^{(0)}$ and
$n^{(1)}$ satisfy the sample-size conditions specified in~\appref{proof_plsa_fully_plugin}. Then,
with probability at least $1-5\delta$,
\[
\norm{\vech(\Wt)-\vech(\Wf)}_2
\le
\sum_{e\in\{0,1\}}
\alpha_e
\left\{
\sqrt{\frac{r_\delta}{n^{(e)}}}
+
\frac{\log(3L^2)r_\delta}{n^{(e)}}
+
\sqrt{\frac{r_\delta}{N^{(e)}\pi^{(e)}}}
+
\frac{r_\delta}{N^{(e)}\pi^{(e)}}
\right\},
\]
where $\alpha_1=C_{\rm PLSA}$ and $\alpha_0=C_{\rm src}$ depends on
fixed problem parameters specified in~\appref{proof_plsa_fully_plugin}.
\end{theorem}

\thmref{plsa_fully_plugin} follows from bounding $\norm{\vech(\Wt)-\vech(\Wh)}_2$, where the source
error term appears, and combining this with the bound on $\norm{\vech(\Wh)-\vech(\Wf)}_2$
from~\thmref{plsa_finite_sample}.

Next, we consider Pair-Align. Since \thmref{pairalign_finite_sample} already estimates $\Sigma$ on
the source graph, only the feasible set changes. Plugging the estimate of the feasible set into the
estimator $\wh$ in~\thmref{pairalign_finite_sample} gives the following plug-in estimator
\[
\widetilde w_{\rm PA}\in\argmin_{w\in\Wtcal_{\mathrm{PA}}}
\tfrac12\norm{\widehat\Sigma w-\widehat\nu}_2^2,
\]
where $\widehat\Sigma$ and $\widehat\nu$ are the estimates of $\Sigma$ and $\nu$, and
\[
\Wtcal_{\mathrm{PA}}
=
\left\{
w\in\R^{L^2}:w\ge0,\quad
\sum_{y,y'}
\phsrc(y_u=y,y_v=y'\mid a_{uv}=1)w_{(y,y')}=1
\right\}.
\]
The following theorem extends~\thmref{pairalign_finite_sample} to $\widetilde w_{\rm PA}$, whose
proof is given in~\appref{proof_pairalign_empirical_feasible}.

\begin{theorem}
\label{thm:pairalign_empirical_feasible}
Suppose the assumptions of Theorem~\ref{thm:pairalign_finite_sample} hold, and assume that $n^{(0)}$
satisfies the additional sample-size condition specified
in~\appref{proof_pairalign_empirical_feasible}. Then, with probability at least $1-2\delta$,
\[
\norm{\widetilde w_{\rm PA}-\ws}_2
\le
C_{\rm PA}'
\sum_{e\in\{0,1\}}
\alpha_e
\left\{
\sqrt{\frac{r_\delta}{n^{(e)}}}
+
\frac{\log(3L^2)r_\delta}{n^{(e)}}
+
\sqrt{\frac{r_\delta}{N^{(e)}\pi^{(e)}}}
+
\frac{r_\delta}{N^{(e)}\pi^{(e)}}
\right\},
\]
where $\alpha_1=1$, $\alpha_0=\norm{\ws}_2$, and $C_{\rm PA}'$ is a constant multiple of
$\norm{\ws}_1C_{\rm PA}$.
\end{theorem}

\thmref{pairalign_empirical_feasible} shows that estimating the feasible set adds an error of the
same form as the source error term in~\thmref{pairalign_finite_sample}, so only the constant
changes from $C_{\rm PA}$ to $C_{\rm PA}'$.

\subsection{Error bounds when conditional feature invariance holds only approximately}
\label{app:approx_invariance}

We next relax the exact conditional feature invariance in
Assumption~\ref{assump:gss}. Let $d_{\rm TV}(P_1,P_2)=\sup_A|P_1(A)-P_2(A)|$ denote the total
variation (TV) distance between two distributions $P_1$ and $P_2$. Suppose that, for some $\epsilon\ge0$,
\begin{align}
\max_{y\in\Ycal}
d_{\rm TV}\!\left(
p^{(1)}(x\mid y),
p^{(0)}(x\mid y)
\right)
\le \epsilon.
\label{eqn:approx_invariance}
\end{align}

The following theorem extends~\thmref{plsa_calibration_bias} to this setting, whose proof is given
in~\appref{proof_plsa_approx_invariance}.

\begin{theorem}
\label{thm:plsa_approx_invariance}
Suppose the source and target graphs follow the CSBM and~\eqref{eqn:approx_invariance} holds.
Assume $\lambda_{\min,f}>0$ and Assumption~\ref{assump:plsa_lower_bound}. Assume also that
$\Sf(\Ws;x_u,x_v)\ge\taumin\pi^{(0)}$ for all
$(x_u,x_v)\in\operatorname{supp}\{\psrc(x_u,x_v\mid\asrc_{uv}=1)\}$. Then
\begin{align*}
\norm{\vech(\Wf)-\vech(\Ws)}_2
\le
C_{\rm cal}\MC(f)
+
C_{\rm approx}\epsilon,
\end{align*}
where $C_{\rm cal}$ is the constant in~\thmref{plsa_calibration_bias} and $C_{\rm approx}$ is
specified in~\appref{proof_plsa_approx_invariance}.
\end{theorem}

Comparing with~\thmref{plsa_calibration_bias}, approximate conditional feature invariance adds only
the term $C_{\rm approx}\epsilon$ to the bound. The additional lower bound holds in both settings
of~\appref{score_lower_bound}, where the bound at $\Ws$ holds for all $(x_u,x_v)$.

\subsection{Error bounds for the CSS importance weights}
\label{app:css_weights_error}

In this subsection, we bound the error of the CSS importance weights $\rcss$ used to adjust the source graph
in~\sectionref{adjust_graph}. Let $\beta_{\min}:=\min_y\beta_y>0$, where $\beta_y=\ptar(y)/\psrc(y)$, and let
$\widehat r_{yy'}=\Wh_{yy'}\widehat\pi^{(1)}/(\widehat\beta_y\widehat\beta_{y'}\widehat\pi^{(0)})$ be the
estimated importance weights as defined in~\sectionref{adjust_graph}. The following
corollary gives an error bound for $\widehat r$.

\begin{corollary}
\label{cor:css_weights_error}
Suppose $\norm{\widehat\beta-\beta}_\infty\le\beta_{\min}/2$ and
$|\widehat\pi^{(e)}-\pi^{(e)}|\le\pi^{(e)}/2$ for $e\in\{0,1\}$. Then
\[
\norm{\widehat r-\rcss}_\infty
\le
C_{\rm CSS}\left\{
\norm{\Wh-\Ws}_\infty
+
\norm{\widehat\beta-\beta}_\infty
+
\sum_{e\in\{0,1\}}\frac{|\widehat\pi^{(e)}-\pi^{(e)}|}{\pi^{(e)}}
\right\},
\]
where $C_{\rm CSS}$ depends only on $\beta_{\min}^{-1}$, $\norm{\beta}_\infty$, $\pi^{(1)}/\pi^{(0)}$, and
$\norm{\Ws}_\infty$.
\end{corollary}

\corref{css_weights_error} shows that the error of $\widehat r$ is bounded by the sum of
the errors of $\Wh$, $\widehat\beta$, and $\widehat\pi^{(e)}$. Here $\norm{\Wh-\Ws}_\infty$ is
controlled by Theorems~\ref{thm:plsa_finite_sample}
and~\ref{thm:plsa_calibration_bias} (or~\thmref{plsa_approx_invariance} under approximate conditional
invariance), $|\widehat\pi^{(e)}-\pi^{(e)}|$ by Hoeffding's and Bernstein's inequalities, and
$\norm{\widehat\beta-\beta}_\infty$ by existing label shift
results~\citep{lipton2018detecting,garg2020unified}.

\begin{proof}[Proof sketch of~\corref{css_weights_error}]
By~\sectionref{adjust_graph}, $\rcss(y,y')=\Ws_{yy'}\pi^{(1)}/(\beta_y\beta_{y'}\pi^{(0)})$, and hence
\[
\widehat r_{yy'}-\rcss(y,y')
=
(\Wh_{yy'}-\Ws_{yy'})
\frac{\widehat\pi^{(1)}}{\widehat\beta_y\widehat\beta_{y'}\widehat\pi^{(0)}}
+
\Ws_{yy'}
\left(
\frac{\widehat\pi^{(1)}}{\widehat\beta_y\widehat\beta_{y'}\widehat\pi^{(0)}}
-
\frac{\pi^{(1)}}{\beta_y\beta_{y'}\pi^{(0)}}
\right).
\]
Under the stated conditions, $\widehat\beta_y\ge\beta_{\min}/2$, $\widehat\pi^{(0)}\ge\pi^{(0)}/2$, and
$\widehat\pi^{(1)}\le3\pi^{(1)}/2$, so~\corref{css_weights_error} follows easily by bounding each term.
\end{proof}

\section{Concentration inequalities for U-statistics under CSBM}\label{app:concen_u_statistics}

Here we present a Bernstein-type concentration inequality for
{edge-weighted} U-statistics under the CSBM data generating process.
This is the main concentration tool used for the finite-sample
results in~\sectionref{theory}.

Throughout we work on a probability space that supports an infinite sequence
of labels $(y_u)_{u\in\mathbb N}$, features $(x_u)_{u\in\mathbb N}$,
and an infinite upper-triangular array of edges $(a_{uv})_{u<v}$
satisfying the CSBM structure:
\[
\begin{aligned}
	& y_u \stackrel{\mathrm{i.i.d.}}{\sim} p(y),\\
	& x_u \mid y_u=y \sim p(x\mid y),
	\qquad x_u \;\perp\!\!\!\perp\; \{x_v,y_v,a_{vw}\}_{v\neq u,w}\; \big|\; y_u,\\
	& a_{uv} \mid (y_u=y, y_v=y') \sim \mathrm{Ber}\big(q(y,y')\big),
	\qquad a_{uv} \;\perp\!\!\!\perp\; \{a_{u'v'}:(u',v')\neq(u,v)\}\; \big|\; (y_u,y_v),
\end{aligned}
\]
with \(a_{vu}=a_{uv}\) and \(a_{uu}=0\).
The existence of such a probability space is guaranteed by Kolmogorov's
theorem.
For any sample size $n \in \mathbb{N}$, the observed data consists of the
first $n$ nodes and their pairwise interactions,
$\{(x_u, y_u)_{1\le u \le n}, (a_{uv})_{1\le u < v \le n}\}$,
which follows the distribution specified by the CSBM with $n$ nodes.

For a matrix-valued measurable function
$H: \Xcal \times \Xcal \to \mathbb{S}^d$ that is symmetric in its two arguments
(i.e., $H(x,x')=H(x',x)$), let $N\defn\binom{n}{2}$ and define the
edge-weighted U-statistic and its population analogue
\begin{align*}
P_n(H) &\defn \frac{1}{N}\sum_{1\le u<v\le n} a_{uv}H(x_u,x_v),\\
P(H) &\defn \mathbb{E}\!\left[a_{uv}H(x_u,x_v)\right]
=\pi\cdot\mathbb{E}\!\left[H(x_u,x_v)\mid a_{uv}=1\right],
\end{align*}
where $\pi\defn p(a_{uv}=1)=\sum_{y,y'} p(y)p(y')q(y,y')$ is the marginal
edge probability. The weight $a_{uv}$ inside $P_n$ ensures that only
observed edges contribute, which matches the form of the empirical PLSA
objective in~\eqnref{plsa_emp}.
We also introduce the following quantities, which will
be used to state our main concentration results:
\begin{align*}
d_y
&\defn
\mathbb{E}\!\left[q(y_u,y_v)\mid y_u=y\right]
=
\sum_{y'\in\Ycal} p(y')q(y,y'),\\
\Delta
&\defn
\Bigl(\sum_{y\in\Ycal} p(y)d_y^2\Bigr)^{1/2},
\qquad
q_{\max}
\defn
\max_{y,y'\in\Ycal} q(y,y'),
\end{align*}
where $d_y$ represents the average connection probability of a class-$y$ node,
$\Delta$ captures the overall scale of the class-level connection probabilities,
and $q_{\max}$ is the largest class-pair connection probability.

The following lemma establishes a high-probability bound on
the deviation $\norm{P_n(H)-P(H)}$ when $H$ is bounded.
\begin{lemma}\label{lem:concen_random_bounded_functions}
Let $H: \Xcal \times \Xcal \to \mathbb{S}^d$ be a kernel function that is
symmetric in its two arguments and bounded such that $\norm{H(x,x')}\le M$
for all $(x,x')$ in the support of $(x_u,x_v)$. Then there exist universal
constants $c,c'>0$ such that, for any $\delta\in(0,1)$, if
$n\ge \max\{\log(3d),\log(16d/\delta)\}$
and
\begin{align}\label{eqn:rate_condition_appE}
\Delta\cdot\sqrt{\frac{\log(16d/\delta)}{n}}
+
q_{\max}\frac{\log(3d)\log(16d/\delta)}{n}
\le
c\pi,
\end{align}
then with probability at least $1-\delta$,
\begin{align}\label{eqn:concen_bound_appE}
\norm{P_n(H)-P(H)}
\le
c'M\Bigg[
&
\Delta\cdot\sqrt{\frac{\log(16d/\delta)}{n}}
+
q_{\max}\frac{\log(3d)\log(16d/\delta)}{n}
\nonumber\\
&+
\sqrt{\frac{\pi\log(16d/\delta)}{N}}
+
\frac{\log(16d/\delta)}{N}
\Bigg].
\end{align}
\end{lemma}
The proof of \lemref{concen_random_bounded_functions} is given in
\appref{proof_concen}. A key difficulty in proving~\lemref{concen_random_bounded_functions} is that standard concentration
inequalities for U-statistics typically treat the pairwise kernel as a function
of independent node variables. In the CSBM, however, the edge indicator
$a_{uv}$ is coupled with the node features $(x_u,x_v)$ through the latent labels
$(y_u,y_v)$, so these standard bounds cannot be applied directly.
We overcome
this difficulty by conditioning on the latent labels. Conditional on the labels,
the features are independent across nodes and the edges are independent
Bernoulli variables with parameters $q(y_u,y_v)$. This allows us to decompose
the edge-weighted average into a node-level term involving the conditional edge
probabilities $q(y_u,y_v)$ and an edge-noise term involving the Bernoulli
fluctuations of $a_{uv}$ given the nodes. We control the node-level term using
a matrix-valued U-statistic bound and the edge-noise term using a conditional
matrix Bernstein bound.

This decomposition is reflected in the bound in~\eqnref{concen_bound_appE}.
The first two terms come from averaging over the node variables, through the
class-dependent edge probabilities $q(y_u,y_v)$. The last two terms come from
the Bernoulli randomness of the observed edges among the $N=\binom n2$ possible
node pairs. Thus, for the edge-noise part, the relevant sample size is the
expected number of observed edges, i.e., $N\pi$.
This distinction is particularly important in sparse graphs. For example, in a
homogeneous sparse regime where all class-pair connection probabilities are of
order $1/n$, we have $\pi\asymp 1/n$ and $\Delta,q_{\max}\lesssim \pi$. After
normalizing by $\pi$, the bound becomes, up to logarithmic factors,
\[
    \sqrt{\frac{1}{n}}
    +
    \sqrt{\frac{1}{N\pi}}.
\]
Since $N\pi\asymp n$ in this regime, the normalized concentration error remains
of order $n^{-1/2}$, up to logarithmic factors.

A useful specialization of \lemref{concen_random_bounded_functions}
is for vector-valued kernels.
Consider a measurable function $G: \Xcal \times \Xcal \to \R^d$ that is
symmetric in its two arguments.
Embedding $G$ into a symmetric matrix $H \in \mathbb{S}^{d+1}$ via the
self-adjoint dilation
\begin{align*}
	H(x,x') = \begin{bmatrix}
		0 & G(x,x')^\top \\
		G(x,x') & 0
	\end{bmatrix},
\end{align*}
and noting that $\norm{H(x,x')}=\norm{G(x,x')}_2$, we obtain the following
corollary.
\begin{corollary}\label{cor:concen_random_vector_bounded_functions}
Let $G: \Xcal \times \Xcal \to \R^d$ be symmetric in its two arguments and
bounded such that $\norm{G(x,x')}_2 \le M$ for all $(x,x')$ in the support of
$(x_u,x_v)$. Then there exist universal
constants $c,c'>0$ such that, for any $\delta\in(0,1)$, if
$n\ge \max\{\log(3d),\log(16d/\delta)\}$
and
\[
\Delta\cdot\sqrt{\frac{\log(16d/\delta)}{n}}
+
q_{\max}\frac{\log(3d)\log(16d/\delta)}{n}
\le
c\pi,
\]
then with probability at least $1-\delta$,
\begin{align*}
\norm{P_n(G)-P(G)}_2
\le
c'M\Bigg[
&
\Delta\cdot\sqrt{\frac{\log(16d/\delta)}{n}}
+
q_{\max}\frac{\log(3d)\log(16d/\delta)}{n}
\\
&+
\sqrt{\frac{\pi\log(16d/\delta)}{N}}
+
\frac{\log(16d/\delta)}{N}
\Bigg].
\end{align*}
\end{corollary}
The proof is immediate from \lemref{concen_random_bounded_functions} applied to
the self-adjoint dilation $H$. Indeed,
\[
P_n(H)-P(H)
=
\begin{bmatrix}
0 & (P_n(G)-P(G))^\top\\
P_n(G)-P(G) & 0
\end{bmatrix},
\]
so $\norm{P_n(H)-P(H)}=\norm{P_n(G)-P(G)}_2$. The logarithmic factors involving
$d+1$ from the dilation are absorbed into the universal constants since
$d\ge1$.

The same argument also gives a rectangular matrix version as shown below.
\begin{corollary}\label{cor:concen_rectangular_matrix}
Let $G:\Xcal\times\Xcal\to\R^{K\times L}$ be symmetric in its two arguments
and bounded such that $\norm{G(x,x')}\le M$ for all $(x,x')$ in the support of
$(x_u,x_v)$. Then there exist universal
constants $c,c'>0$ such that, for any $\delta\in(0,1)$, if
$n \ge \max\{\log(3(K+L)), \log(16(K+L)/\delta)\}$
and
\[
\Delta\sqrt{\frac{\log(16(K+L)/\delta)}{n}}
+
q_{\max}
\frac{\log(3(K+L))\log(16(K+L)/\delta)}{n}
\le
c\pi,
\]
then with probability at least $1-\delta$,
\begin{align*}
\norm{P_n(G)-P(G)}
\le
c'M\Bigg[
&
\Delta\sqrt{\frac{\log(16(K+L)/\delta)}{n}}
+
q_{\max}
\frac{\log(3(K+L))\log(16(K+L)/\delta)}{n}
\\
&+
\sqrt{\frac{\pi\log(16(K+L)/\delta)}{N}}
+
\frac{\log(16(K+L)/\delta)}{N}
\Bigg].
\end{align*}
\end{corollary}

Indeed, we apply \lemref{concen_random_bounded_functions} to the self-adjoint
dilation
\[
\widetilde H(x,x')
=
\begin{bmatrix}
0 & G(x,x')\\
G(x,x')^\top & 0
\end{bmatrix}
\in\mathbb S^{K+L}.
\]
Since $\norm{\widetilde H(x,x')}=\norm{G(x,x')}$ and
$P_n(\widetilde H)-P(\widetilde H)$ has $P_n(G)-P(G)$ as its off-diagonal
block, the desired bound follows.

\section{Proof of theorems}\label{app:thm_proof}

	\begin{table}\centering
	\begin{tabular}{|c|c|}
		\hline
		Notation&Definition\\\hline
		$[n]$& $\{1,\ldots,n\}$ for $n\in \mathbb{N}$ \\\hline
		$\binom{n}{k}$& binomial coefficient \\\hline
		$\norm{x}_1$& $\ell_1$ norm of vector $x$\\\hline
		$\norm{x}_2$& $\ell_2$ norm of vector $x$\\\hline
		$\inner{x}{y}$& Euclidean inner product $\sum_i x_i y_i$\\\hline
		$x\odot y$& entry-wise (Hadamard) product of vectors $x,y$\\\hline
		$\mathbb{S}^d$& set of real $d\times d$ symmetric matrices\\\hline
		$\lammin(A)$& minimum eigenvalue of symmetric matrix $A$\\\hline
		$\lambda_{\max}(A)$& maximum eigenvalue of symmetric matrix $A$\\\hline
		$\vect(A)$& vectorization of matrix $A$ (column-stacking)  \\\hline
		$\vech(A)$& half-vectorization of symmetric matrix $A$  \\\hline
		$D_L$& duplication matrix on $\mathbb{S}^L$ satisfying $D_L\vech(W)=\vect(W)$\\\hline
		$A\succeq B$& the matrix $A-B$ is positive semidefinite \\\hline
		\makecell{$c, c', c'', \dots$ \\ or $c_1, c_2, \dots$} & universal constants (whose definitions may \\& change from one result to another)\\\hline
	\end{tabular}
	\caption{Notation used throughout the proofs.}
	\label{tab:notation}
\end{table}

Throughout the proofs, we use $e=0$ and $e=1$ to denote the source and target
domains, respectively. For each domain $e\in\{0,1\}$, let $n^{(e)}$ be the
number of nodes, $N^{(e)}=\binom{n^{(e)}}{2}$, and
\[
    \pi^{(e)}
    =
    \mathbb P^{(e)}(a_{uv}=1)
    =
    \sum_{y,y'=1}^L
    p^{(e)}(y)p^{(e)}(y')q^{(e)}(y,y').
\]
We also write
$p_{\min}=\min_y p^{(0)}(y)$,
$q_{\min}^{(0)}=\min_{y,y'}q^{(0)}(y,y')$, and
$q_{\max}^{(e)}=\max_{y,y'}q^{(e)}(y,y')$. To state the concentration bounds,
we use
\begin{equation}\label{eqn:avg_connection_prob}
    d_y^{(e)}=\sum_{y'=1}^L p^{(e)}(y')q^{(e)}(y,y'),
    \qquad
    \Delta^{(e)}
    =
    \left\{
        \sum_{y=1}^L p^{(e)}(y)(d_y^{(e)})^2
    \right\}^{1/2},
\end{equation}
where $d_y^{(e)}$ represents the average edge probability of a class-$y$ node in
domain $e$, and $\Delta^{(e)}$ represents the overall scale of these class-level
edge probabilities under the class prior $p^{(e)}$.

\subsection{Gradients and Hessians of the edge-conditioned pairwise likelihood}\label{app:vec_derivativese}

Before proving the main theorems, we first derive the gradients and Hessians of
the edge-conditioned pairwise log-likelihood. Recall from~\sectionref{plsa}
that the edge likelihood score is given by
\begin{align*}
\Sf(W;x_u,x_v)
= \sum_{y,y'=1}^{L} f_y(x_u)f_{y'}(x_v)\qsrc(y,y')W_{y y'},
\qquad W\in\Wcal,
\end{align*}
where the feasible set $\Wcal\subset\mathbb{S}^L$ is the edge-conditioned
simplex defined in~\eqnref{Wcalcon}.

For the proof, we work with the unnormalized edge-weighted population and
empirical objectives
\begin{align*}
\lossf(W)
&\defn \mathbb{E}\!\left[\atar_{uv}\log \Sf(W;\xtar_u,\xtar_v)\right],\\
\losshf(W)
&\defn \frac{1}{\binom{\ntar}{2}}\sum_{1\le u<v\le \ntar}
\atar_{uv}\log \Sf(W;\xtar_u,\xtar_v),
\end{align*}
so that $\Wf = \argmax_{W\in\Wcal}\lossf(W)$ and
$\Wh = \argmax_{W\in\Wcal}\losshf(W)$.
These objectives have the same maximizers as their edge-conditioned versions
introduced in~\sectionref{plsa}. Indeed, by the definition of conditional
expectation,
\begin{align}
\lossf(W)
&=
\mathbb{E}\!\left[
    \atar_{uv}\log \Sf(W;\xtar_u,\xtar_v)
\right]\nonumber\\
&=
\mathbb{P}^{(1)}(\atar_{uv}=1)
\mathbb{E}\!\left[
    \log \Sf(W;\xtar_u,\xtar_v)
    \,\middle|\,
    \atar_{uv}=1
\right]\nonumber\\
&=
\pi^{(1)}
\mathbb{E}\!\left[
    \log \Sf(W;\xtar_u,\xtar_v)
    \,\middle|\,
    \atar_{uv}=1
\right].
\label{eqn:objective_relation}
\end{align}
Since $\pi^{(1)}$ does not depend on $W$, maximizing $\lossf(W)$ over
$\Wcal$ is equivalent to maximizing the edge-conditioned population objective
in~\eqnref{plsa_pop}.
The same argument applies to $\losshf(W)$, where it is the empirical edge-only
objective in~\eqnref{plsa_emp} multiplied by $1/\binom{\ntar}{2}$, and hence
has the same maximizers.
The unnormalized form
is convenient because it puts the empirical objective into the form of edge-weighted
U-statistic given in~\appref{concen_u_statistics}.

For any matrix $A\in\R^{L\times L}$, let
$\vect(A)\in\R^{L^2}$ denote the vectorization of $A$ formed by stacking its
columns. Since the parameter $W\in\Wcal$ is an $L\times L$ symmetric matrix,
its full vectorization is $\vect(W)\in\R^{L^2}$. Let
\[
Z_{uv} \defn \vect\bigl(f(\xtar_u)f(\xtar_v)^\top\bigr)\in\R^{L^2},
\qquad
q_{\mathrm{vec}}^{(0)} \defn \vect(\Qsrc)\in\R^{L^2},
\]
where $\Qsrc=(\qsrc(y,y'))_{y,y'=1}^L\in\R^{L\times L}$ is the source connection probability
matrix. Since
\[
\Sf(W;\xtar_u,\xtar_v)
=
\vect(W)^\top\bigl(q_{\mathrm{vec}}^{(0)}\odot Z_{uv}\bigr),
\]
the score is linear in $\vect(W)$, and its gradient with respect to
$\vect(W)$ is $q_{\mathrm{vec}}^{(0)}\odot Z_{uv}$. Consequently,
\[
\nabla_{\vect(W)}\lossf(W)
=
\mathbb{E}\!\left[
\atar_{uv}
\frac{q_{\mathrm{vec}}^{(0)}\odot Z_{uv}}
{\Sf(W;\xtar_u,\xtar_v)}
\right].
\]
Differentiating once more gives
\[
\nabla^2_{\vect(W)}\lossf(W)
=
-\mathbb{E}\!\left[
\atar_{uv}
\frac{
\bigl(q_{\mathrm{vec}}^{(0)}\odot Z_{uv}\bigr)
\bigl(q_{\mathrm{vec}}^{(0)}\odot Z_{uv}\bigr)^\top
}
{\Sf^2(W;\xtar_u,\xtar_v)}
\right].
\]
The empirical gradient and Hessian have the same form with the expectation
replaced by the sample average over node pairs, i.e.,
\begin{align*}
\nabla_{\vect(W)}\losshf(W)
&=
\frac{1}{\binom{\ntar}{2}}
\sum_{u<v}
\atar_{uv}
\frac{q_{\mathrm{vec}}^{(0)}\odot Z_{uv}}
{\Sf(W;\xtar_u,\xtar_v)},\\
\nabla^2_{\vect(W)}\losshf(W)
&=
-\frac{1}{\binom{\ntar}{2}}
\sum_{u<v}
\atar_{uv}
\frac{
\bigl(q_{\mathrm{vec}}^{(0)}\odot Z_{uv}\bigr)
\bigl(q_{\mathrm{vec}}^{(0)}\odot Z_{uv}\bigr)^\top
}
{\Sf^2(W;\xtar_u,\xtar_v)}.
\end{align*}

Since $W$ is symmetric, it is more natural to parameterize it
using the half-vectorization operator~\citep[Chapter 3.8]{magnus2019matrix}.
Let $\vech(A)\in\R^{L(L+1)/2}$ denote the vector obtained by stacking the
upper-triangular entries of a symmetric matrix $A\in\R^{L\times L}$.
Let $D_L\in\R^{L^2\times L(L+1)/2}$ be the duplication
matrix~\citep[Equation~(22)]{magnus2019matrix} satisfying
\begin{align*}
\vect(A) = D_L\vech(A),\qquad \vech(A) = D_L^\dagger\vect(A),
\end{align*}
for any symmetric $A$, where $D_L^\dagger = (D_L^\top D_L)^{-1}D_L^\top$
is the Moore--Penrose inverse of $D_L$.
By the chain rule, the derivatives with respect to $\vech(W)$ are obtained
from the derivatives with respect to $\vect(W)$ via the linear transformation
$D_L^\top$.
For the population objective, it follows that
\begin{align*}
\nabla_{\vech(W)}\lossf(W)
&= D_L^\top\nabla_{\vect(W)}\lossf(W),\\
\nabla^2_{\vech(W)}\lossf(W)
&= D_L^\top\nabla^2_{\vect(W)}\lossf(W)D_L,
\end{align*}
and analogously,
\begin{align*}
\nabla_{\vech(W)}\losshf(W)
&= D_L^\top\nabla_{\vect(W)}\losshf(W),\\
\nabla^2_{\vech(W)}\losshf(W)
&= D_L^\top\nabla^2_{\vect(W)}\losshf(W)D_L.
\end{align*}
Combining with the expressions for the derivatives with respect to $\vect(W)$
above, we obtain closed-form expressions for the gradient and Hessian of the
edge-conditioned likelihood with respect to the half-vectorized parameter
$\vech(W)$.

\subsection{Proof of~\thmref{plsa_finite_sample}}\label{app:proof_thm_main}

We first introduce the target domain concentration radius used in the
concentration bounds. Let $r_\delta \defn \log(16L^2/\delta)$. Recalling the
definitions in~\eqref{eqn:avg_connection_prob}, define
\[
\mathcal E(\delta)
\defn
\Delta^{(1)}\sqrt{\frac{r_\delta}{\ntar}}
+
q_{\max}^{(1)}
\frac{\log(3L^2)r_\delta}{\ntar}
+
\sqrt{\frac{\pi^{(1)}r_\delta}{N^{(1)}}}
+
\frac{r_\delta}{N^{(1)}} .
\]
The sample-size conditions used in~\thmref{plsa_finite_sample} are
\begin{equation}\label{eqn:plsa_sample_size_conditions}
\begin{cases}
\displaystyle
\ntar
\ge
\max\{\log(3L^2),r_\delta\}, \\[0.8em]
\displaystyle
\Delta^{(1)}\sqrt{\frac{r_\delta}{\ntar}}
+
q_{\max}^{(1)}
\frac{\log(3L^2)r_\delta}{\ntar}
\le
c\pi^{(1)}, \\[0.8em]
\displaystyle
c_0
\frac{(q_{\max}^{(0)})^2}{\taumin^2(\pi^{(0)})^2}
\mathcal E(\delta)
\le
\frac{\pi^{(1)}\lamminf}{2},
\end{cases}
\end{equation}
where $c,c_0>0$ are universal constants.
Our proof strategy closely follows the standard framework for the finite-sample analysis of M-estimation, with the concentration bounds tailored to
the edge-weighted U-statistics. In particular, the main concentration tool is~\lemref{concen_random_bounded_functions}.

For notational convenience, let $w\defn\vech(W)$ be the half-vectorized parameter,
and define
$\wf\defn\vech(\Wf)$, and
$\wh\defn\vech(\Wh)$. We abuse notation to write the loss functions in terms of the vector $w$, i.e.,
\begin{align*}
\loss(w) &\defn \lossf(W) = \mathbb{E}\!\left[\atar_{uv}\log\Sf(W;\xtar_u,\xtar_v)\right],\\
\lossh(w) &\defn \losshf(W) = \frac{1}{\binom{\ntar}{2}}\sum_{u<v}\atar_{uv}\log\Sf(W;\xtar_u,\xtar_v).
\end{align*}
Since $\wh$ maximizes the empirical objective $\lossh(w)$ over $\Wcal$, Taylor's theorem
gives, for some $t\in(0,1)$,
\begin{align}\label{eqn:plsa_taylor_expansion}
0
\le
\lossh(\wh)-\lossh(\wf)
=
\inner{\nabla\lossh(\wf)}{\wh-\wf}
-
\frac12(\wh-\wf)^\top H(w_t)(\wh-\wf),
\end{align}
where $w_t\defn (1-t)\wf+t\wh$ and
$H(w)\defn-\nabla^2\lossh(w)$ is the negative empirical Hessian.
Recall from~\appref{vec_derivativese} that
\[
H(w)
=
\frac{1}{\binom{\ntar}{2}}
\sum_{u<v}
\atar_{uv}
\frac{\Psi_{uv}\Psi_{uv}^\top}
{\Sf^2(W;\xtar_u,\xtar_v)},
\qquad
\Psi_{uv}
\defn
D_L^\top\!\left(q_{\mathrm{vec}}^{(0)}\odot Z_{uv}\right),
\]
where
\[
Z_{uv}
=
\vect\bigl(f(\xtar_u)f(\xtar_v)^\top\bigr),
\qquad \text{ and } \qquad
q_{\mathrm{vec}}^{(0)}
=
\vect(\Qsrc).
\]
We first derive a deterministic upper bound on $\Sf$ over $\Wcal$.
By definition, under CSBM, $W\in\Wcal$ gives
 $   \sum_{y,y'}
    \psrc(y)\psrc(y')\qsrc(y,y')W_{yy'}
    =
    \pi^{(0)}.
$
Since all summands are nonnegative, for all $(y,y')$,
\[
    \qsrc(y,y')W_{yy'}
    \le
    \frac{\pi^{(0)}}{\psrc(y)\psrc(y')}
    \le
    \frac{\pi^{(0)}}{\pmin^2}.
\]
Therefore, using $f(x)\in\Delta^{L-1}$, we have
\[
    \Sf(W;x_u,x_v)
    =
    \sum_{y,y'}
    f_y(x_u)f_{y'}(x_v)\qsrc(y,y')W_{yy'}
    \le
    \frac{\pi^{(0)}}{\pmin^2},
\]
for all $W\in\Wcal$ and all $(x_u,x_v)$.

Combining this upper bound with Assumption~\ref{assump:plsa_lower_bound},
which gives $\Sf(\Wf;x_u,x_v)\ge \taumin\pi^{(0)}$ on the edge support,
we obtain, for any point on the segment between $\Wf$ and $\Wh$,
\begin{align}
	H(w_t)
	&=
	\frac{1}{\binom{\ntar}{2}}\sum_{u<v}\atar_{uv}
	\frac{\Psi_{uv}\Psi_{uv}^\top}{\Sf^2(W_t;\xtar_u,\xtar_v)}
	\nonumber\\
	&\succeq
	\frac{\pmin^4}{(\pi^{(0)})^2}
	\cdot
	\frac{1}{\binom{\ntar}{2}}\sum_{u<v}
	\atar_{uv}\Psi_{uv}\Psi_{uv}^\top
	\nonumber\\
	&\succeq
	\taumin^2\pmin^4
	\cdot
	\frac{1}{\binom{\ntar}{2}}\sum_{u<v}
	\atar_{uv}
	\frac{\Psi_{uv}\Psi_{uv}^\top}{\Sf^2(\Wf;\xtar_u,\xtar_v)}
	=
	\taumin^2\pmin^4H(\wf).
	\label{eqn:plsa_hessian_path_lower}
\end{align}
Substituting~\eqref{eqn:plsa_hessian_path_lower}
into~\eqref{eqn:plsa_taylor_expansion}, we obtain
\begin{align}\label{eqn:plsa_taylor_post_hess}
\frac{\taumin^2\pmin^4}{2}
(\wh-\wf)^\top H(\wf)(\wh-\wf)
\le
\inner{\nabla\lossh(\wf)}{\wh-\wf}.
\end{align}
Since $\wf$ maximizes the population objective $\loss(w)$ over the feasible
set, the first-order optimality condition gives
\[
    \inner{\nabla\loss(\wf)}{\wh-\wf}\le 0.
\]
Combining this with~\eqref{eqn:plsa_taylor_post_hess}, we obtain
\begin{align*}
\frac{\taumin^2\pmin^4}{2}
(\wh-\wf)^\top H(\wf)(\wh-\wf)
&\le
\inner{\nabla\lossh(\wf)-\nabla\loss(\wf)}{\wh-\wf}.
\end{align*}
Applying the Cauchy--Schwarz inequality to the right-hand side yields
\begin{align}
\frac{\taumin^2\pmin^4}{2}
\lambda_{\min}\!\bigl(H(\wf)\bigr)
\norm{\wh-\wf}_2^2
\le
\norm{\nabla\lossh(\wf)-\nabla\loss(\wf)}_2
\norm{\wh-\wf}_2 .
\label{eqn:plsa_gradient_to_error}
\end{align}

To control the terms in~\eqref{eqn:plsa_gradient_to_error}, we use two
concentration bounds.
\begin{lemma}\label{lem:plsa_hessian_concentration}
	Suppose Assumption~\ref{assump:plsa_lower_bound} holds, and assume that
	\[\ntar\ge \max\{\log(3L^2), r_\delta\}, \qquad \text{ and } \qquad
	\Delta^{(1)}\sqrt{\frac{r_\delta}{\ntar}}
	+
	q_{\max}^{(1)}
	\frac{\log(3L^2)r_\delta}{\ntar}
	\le
	c\pi^{(1)},
	\]
	where $c>0$ is the universal constant in
	\lemref{concen_random_bounded_functions}. Then there exists a universal
	constant $c_0>0$ such that, with probability at least $1-\delta$,
	\[
	\norm{H(\wf)-(-\nabla^2\loss(\wf))}
	\le
	c_0
	\frac{(q_{\max}^{(0)})^2}{\taumin^2(\pi^{(0)})^2}
	\mathcal E(\delta).
	\]
	\end{lemma}

	\begin{lemma}\label{lem:plsa_gradient_concentration}
		Suppose Assumption~\ref{assump:plsa_lower_bound} holds, and assume that
			\[\ntar\ge \max\{\log(3L^2), r_\delta\}, \qquad \text{ and } \qquad
	\Delta^{(1)}\sqrt{\frac{r_\delta}{\ntar}}
	+
	q_{\max}^{(1)}
	\frac{\log(3L^2)r_\delta}{\ntar}
	\le
	c\pi^{(1)},
	\]
		where $c>0$ is the universal constant in
		\lemref{concen_random_bounded_functions}. Then there exists a universal
		constant $c_1>0$ such that, with probability at least $1-\delta$,
		\[
		\norm{\nabla\lossh(\wf)-\nabla\loss(\wf)}_2
		\le
		c_1
		\frac{q_{\max}^{(0)}}{\taumin\pi^{(0)}}
		\mathcal E(\delta).
		\]
		\end{lemma}

	Due to~\eqnref{objective_relation}, we have $\lambda_{\text{min}}(-\nabla^2 \ell(w_f))=
    \pi^{(1)}\lamminf$. Then, by Lemmas~\ref{lem:plsa_hessian_concentration}
and~\ref{lem:plsa_gradient_concentration}, Weyl's inequality, and a union bound,
with probability at least $1-2\delta$,
\begin{align*}
\frac{\taumin^2\pmin^4}{2}
\left(
\pi^{(1)}\lamminf
-
c_0
\frac{(q_{\max}^{(0)})^2}{\taumin^2(\pi^{(0)})^2}
\mathcal E(\delta)
\right)
\norm{\wh-\wf}_2^2
\le
c_1
\frac{q_{\max}^{(0)}}{\taumin\pi^{(0)}}
\mathcal E(\delta)
\norm{\wh-\wf}_2 .
\end{align*}
By~\eqnref{plsa_sample_size_conditions}, we have
$c_0
\frac{(q_{\max}^{(0)})^2}{\taumin^2(\pi^{(0)})^2}
\mathcal E(\delta)
\le
\frac{\pi^{(1)}\lamminf}{2},
$
so the above inequality simplifies to
\[
\frac{\taumin^2\pmin^4\pi^{(1)}\lamminf}{4}
\norm{\wh-\wf}_2^2
\le
c_1
\frac{q_{\max}^{(0)}}{\taumin\pi^{(0)}}
\mathcal E(\delta)
\norm{\wh-\wf}_2 .
\]
Dividing both sides by $\norm{\wh-\wf}_2$, we obtain
\[
\norm{\wh-\wf}_2
\le
\frac{4c_1}{\pi^{(1)}\lamminf\taumin^3\pmin^4}
\frac{q_{\max}^{(0)}}{\pi^{(0)}}
\mathcal E(\delta).
\]
Since $\pi^{(1)}\le\Delta^{(1)}\le q_{\max}^{(1)}$ by~\eqref{eqn:avg_connection_prob}
and Jensen's inequality, the right-hand side is at most
\[
\underbrace{
\frac{4c_1}{\lamminf\taumin^3\pmin^4}
\frac{q_{\max}^{(0)}}{\pi^{(0)}}
\frac{q_{\max}^{(1)}}{\pi^{(1)}}
}_{=:C_{\rm PLSA}}
\left\{
\sqrt{\frac{r_\delta}{\ntar}}
+
\frac{\log(3L^2)r_\delta}{\ntar}
+
\sqrt{\frac{r_\delta}{N^{(1)}\pi^{(1)}}}
+
\frac{r_\delta}{N^{(1)}\pi^{(1)}}
\right\}.
\]
Here, $C_{\rm PLSA}$ is bounded as long as $\lamminf^{-1}$, $\taumin^{-1}$, $\pmin^{-1}$, and the
ratios $q_{\max}^{(e)}/\pi^{(e)}$ are bounded. This proves the desired result.

\subsection{Proof of~\thmref{plsa_calibration_bias}}\label{app:proof_thm_main_two}

For notational convenience, let $w=\vech(W)$ be the half-vectorized parameter,
and
define
$\wf\defn\vech(\Wf)$ and $\ws\defn\vech(\Ws)$. We write the
edge-conditioned population objectives associated with $f$ and $f^\star$ as
\begin{align*}
\ell(w)
&\defn
\mathbb E\!\left[
    \log\Sf(W;\xtar_u,\xtar_v)
    \mid \atar_{uv}=1
\right],\\
\ell^\star(w)
&\defn
\mathbb E\!\left[
    \log\Sfs(W;\xtar_u,\xtar_v)
    \mid \atar_{uv}=1
\right],
\end{align*}
where $\Sfs$ denotes the score obtained by replacing $f$ with $f^\star$ in
$\Sf$.

Taylor expansion of $\ell$ around $\ws$ gives, for some $t\in(0,1)$,
\[
\ell(\wf)
=
\ell(\ws)
+
\inner{\nabla\ell(\ws)}{\wf-\ws}
+
\frac12
(\wf-\ws)^\top
\nabla^2\ell\bigl((1-t)\ws+t\wf\bigr)
(\wf-\ws).
\]
As in the proof of~\thmref{plsa_finite_sample}, the upper bound
$\Sf(W;x_u,x_v)\le \pi^{(0)}/\pmin^2$ for all $W\in\Wcal$, together with
Assumption~\ref{assump:plsa_lower_bound},
$\Sf(\Wf;x_u,x_v)\ge \taumin\pi^{(0)}$ on the edge support, implies the
following inequality
\[
-\nabla^2\ell\bigl((1-t)\ws+t\wf\bigr)
\succeq
\taumin^2\pmin^4\{-\nabla^2\ell(\wf)\}.
\]
Since $\lamminf=\lambda_{\min}(-\nabla^2\ell(\wf))$, we have
\[
(\wf-\ws)^\top
\nabla^2\ell\bigl((1-t)\ws+t\wf\bigr)
(\wf-\ws)
\le
-\taumin^2\pmin^4\lamminf
\norm{\wf-\ws}_2^2.
\]
Combining this with the Taylor expansion and the fact that
$\ell(\wf)\ge \ell(\ws)$ by the optimality of $\wf$, we obtain
\[
0
\le
\ell(\wf)-\ell(\ws)
\le
\inner{\nabla\ell(\ws)}{\wf-\ws}
-
\frac{\taumin^2\pmin^4\lamminf}{2}
\norm{\wf-\ws}_2^2.
\]
Rearranging terms yields
\begin{align}
\frac{\taumin^2\pmin^4\lamminf}{2}
\norm{\wf-\ws}_2^2
\le
\inner{\nabla\ell(\ws)}{\wf-\ws}.
\label{eqn:plsa_cal_taylor}
\end{align}

Now consider the objective $\ell^\star$. Since $\ell^\star$ is concave and $\ws$ maximizes
$\ell^\star$ over the convex set $\Wcal$, the first-order optimality condition
implies
\[
\inner{\nabla\ell^\star(\ws)}{\wf-\ws}\le 0.
\]
Combining this with~\eqref{eqn:plsa_cal_taylor}, we get
\[
\frac{\taumin^2\pmin^4\lamminf}{2}
\norm{\wf-\ws}_2^2
\le
\inner{\nabla\ell(\ws)-\nabla\ell^\star(\ws)}{\wf-\ws}.
\]
Applying Cauchy--Schwarz and simplifying, we obtain
\begin{align}
\norm{\wf-\ws}_2
\le
\frac{2}{\taumin^2\pmin^4\lamminf}
\norm{\nabla\ell(\ws)-\nabla\ell^\star(\ws)}_2.
\label{eqn:plsa_cal_grad_diff}
\end{align}

We now bound $\norm{\nabla\ell(\ws)-\nabla\ell^\star(\ws)}_2$.
Using the explicit gradient expression derived in~\appref{vec_derivativese},
the gradient difference is given by
\begin{align*}
\nabla\ell(\ws)-\nabla\ell^\star(\ws)
=
\mathbb E\!\left[
D_L^\top
\left\{
\frac{q_{\mathrm{vec}}^{(0)}\odot Z_{uv}}
{\Sf(\Ws;\xtar_u,\xtar_v)}
-
\frac{q_{\mathrm{vec}}^{(0)}\odot Z_{uv}^\star}
{\Sfs(\Ws;\xtar_u,\xtar_v)}
\right\}
\,\middle|\,
\atar_{uv}=1
\right],
\end{align*}
where
\[
Z_{uv}= \vect\bigl(f(\xtar_u)f(\xtar_v)^\top\bigr),
\qquad
Z_{uv}^\star= \vect\bigl(f^\star(\xtar_u)f^\star(\xtar_v)^\top\bigr).
\]
By~\lemref{duplication_matrix_basic}, $\norm{D_L^\top}\le\sqrt2$.
Therefore, Jensen's inequality gives
\begin{align}
\norm{\nabla\ell(\ws)-\nabla\ell^\star(\ws)}_2
&\le
\sqrt2q_{\max}^{(0)}
\mathbb E\!\left[
\left\|
\frac{Z_{uv}}{\Sf(\Ws;\xtar_u,\xtar_v)}
-
\frac{Z_{uv}^\star}{\Sfs(\Ws;\xtar_u,\xtar_v)}
\right\|_2
\,\middle|\,
\atar_{uv}=1
\right].
\label{eqn:plsa_cal_grad_diff_jensen}
\end{align}

To bound the right-hand side of~\eqref{eqn:plsa_cal_grad_diff_jensen}, we use the following two
lemmas, whose proofs are given in~\appref{proof_lemmas}.

\begin{lemma}\label{lem:diff_rank_one_vec}
For any vectors $w_1,w_2,w_1',w_2'\in\mathbb R^L$,
\begin{align*}
\norm{\vect(w_1w_2^\top)-\vect(w_1'w_2'{}^\top)}_1
\le
\norm{w_1}_1\norm{w_2-w_2'}_1
+
\norm{w_2'}_1\norm{w_1-w_1'}_1.
\end{align*}
\end{lemma}

\begin{lemma}\label{lem:edge_mis_to_source_mis}
Under Assumption~\ref{assump:gss}, for every nonnegative measurable function
$\varphi:\Xcal\to\mathbb R$,
\begin{align*}
\mathbb E\!\left[
\varphi(\xtar_u)
\,\middle|\,
\atar_{uv}=1
\right]
\le
\left(
\max_{y\in\Ycal}
\frac{p^{(1)}(y)d_y^{(1)}}
{\pi^{(1)}p^{(0)}(y)}
\right)
\mathbb E\!\left[
\varphi(\xsrc)
\right].
\end{align*}
\end{lemma}

The following lemma then bounds the right-hand side of~\eqref{eqn:plsa_cal_grad_diff_jensen}.

\begin{lemma}\label{lem:plsa_calibration_two_scores}
Suppose \assumpref{gss} holds and $\Sf(\Ws;x_u,x_v)\ge\taumin\pi^{(0)}$ on the target edge support. Then
\begin{align}
\norm{\nabla\ell(\ws)-\nabla\ell^\star(\ws)}_2
\le
C_{\rm grad}\MC(f),
\label{eqn:plsa_cal_gradient_two_scores}
\end{align}
where
\[
C_{\rm grad}
:=
\frac{2\sqrt2q_{\max}^{(0)}}{\taumin\pi^{(0)}}
\left(
\max_{y\in\Ycal}\frac{\ptar(y)d_y^{(1)}}{\pi^{(1)}\psrc(y)}
+\pmin^{-2}
\right).
\]
\end{lemma}

The proof is given in Appendix~\ref{app:proof_plsa_calibration_two_scores}.
Substituting~\eqref{eqn:plsa_cal_gradient_two_scores} into
\eqref{eqn:plsa_cal_grad_diff} gives
\[
\norm{\wf-\ws}_2
\le
\underbrace{
\frac{4\sqrt2}{\lamminf\taumin^3\pmin^4}
\frac{q_{\max}^{(0)}}{\pi^{(0)}}
\left(
\max_{y\in\Ycal}\frac{\ptar(y)d_y^{(1)}}{\pi^{(1)}\psrc(y)}
+\pmin^{-2}
\right)
}_{=:C_{\rm cal}}
\MC(f).
\]
This completes the proof of~\thmref{plsa_calibration_bias}.

\subsection{Proof of~\thmref{pairalign_finite_sample}}
\label{app:proof_pairalign_finite_sample}

Let $r_\delta=\log(16L^2/\delta)$. Recalling the definitions
in~\eqref{eqn:avg_connection_prob}, define the concentration radius
\begin{equation}\label{eqn:envelope2}
\mathcal E_e(\delta)
\defn
\Delta^{(e)}\sqrt{\frac{r_\delta}{n^{(e)}}}
+
q_{\max}^{(e)}
\frac{\log(3L^2)r_\delta}{n^{(e)}}
+
\sqrt{\frac{\pi^{(e)}r_\delta}{N^{(e)}}}
+
\frac{r_\delta}{N^{(e)}},
\qquad e\in\{0,1\}.
\end{equation}
The sample-size conditions used in~\thmref{pairalign_finite_sample} are
\begin{equation}\label{eqn:pairalign_sample_size_conditions}
\begin{cases}
\displaystyle
n^{(e)}
\ge
\max\{\log(3L^2),r_\delta\},
\qquad e\in\{0,1\}, \\[0.8em]
\displaystyle
\mathcal E_e(\delta)
\le
c\pi^{(e)},
\qquad e\in\{0,1\}, \\[0.8em]
\displaystyle
c_0\frac{\mathcal E_0(\delta)}{\pi^{(0)}}
\le
\frac{\sigminpa}{2},
\end{cases}
\end{equation}
where $c>0$ is a sufficiently small universal constant and $c_0>0$ is a
sufficiently large universal constant.

Now we first recall the population Pair-Align formulation from~\eqnref{pairalign}.
Let $\ws=\vect(\Ws)$ denote the population target. Then $\ws$ satisfies the
linear system
\begin{equation*}
    \Sigma w = \nu
    \quad\text{subject to}\quad
    \sum_{y,y'} w_{(y,y')}
    \psrc(y_u=y,y_v=y'\mid \asrc_{uv}=1)=1,
\end{equation*}
where $\Sigma\in\R^{L^2\times L^2}$ is the source edge-conditioned pairwise
confusion matrix and $\nu\in\R^{L^2}$ is the target edge-conditioned prediction
moment.

We consider the following constrained finite-sample version of the
Pair-Align estimator:
\begin{equation}\label{eqn:pair_finite_sample}
\wh\in\argmin_{w\in\Wcal_{\mathrm{PA}}}
\tfrac12\norm{\widehat{\Sigma}w-\widehat{\nu}}_2^2,
\end{equation}
where $\widehat{\Sigma}$ and $\widehat{\nu}$ are the plug-in estimators of
$\Sigma$ and $\nu$ given by
\begin{align*}
\widehat{\Sigma}_{(\tilde y,\tilde y'),(y,y')}
&=
\frac{1}{\abs{E_{\rm ord}^{(0)}}}
\sum_{(u,v)\in E_{\rm ord}^{(0)}}
\One{
h(\xsrc_u)=\tilde y,
h(\xsrc_v)=\tilde y',
\ysrc_u=y,
\ysrc_v=y'
},\\
\widehat{\nu}_{(\tilde y,\tilde y')}
&=
\frac{1}{\abs{E_{\rm ord}^{(1)}}}
\sum_{(u,v)\in E_{\rm ord}^{(1)}}
\One{
h(\xtar_u)=\tilde y,
h(\xtar_v)=\tilde y'
},
\end{align*}
where $
E_{\rm ord}^{(e)}
=
\{(u,v):1\le u\ne v\le n^{(e)},a^{(e)}_{uv}=1\},
 e\in\{0,1\}.
$
The constraint set is written as
\[
\Wcal_{\mathrm{PA}}
=
\biggl\{
w\in\R^{L^2}:w\ge 0,
\sum_{y,y'} w_{(y,y')}
\psrc(y_u=y,y_v=y'\mid \asrc_{uv}=1)=1
\biggr\}.
\]

Now let
$
    \Delta = \wh-\ws
$
and
$
    r^\star = \widehat{\Sigma}\ws-\widehat{\nu}.
$
Since $\ws\in\Wcal_{\mathrm{PA}}$, the optimality of $\wh$ gives
\[
    \norm{\widehat{\Sigma}\wh-\widehat{\nu}}_2^2
    \le
    \norm{\widehat{\Sigma}\ws-\widehat{\nu}}_2^2
    =
    \norm{r^\star}_2^2 .
\]
Further, since
$
    \widehat{\Sigma}\wh-\widehat{\nu}
    =
    \widehat{\Sigma}\Delta+r^\star,
$
we have
$
    \norm{\widehat{\Sigma}\Delta+r^\star}_2
    \le
    \norm{r^\star}_2.
$
By the triangle inequality, it follows that
\begin{align}
    \norm{\widehat{\Sigma}\Delta}_2
    &\le
    \norm{\widehat{\Sigma}\Delta+r^\star}_2
    +
    \norm{r^\star}_2
    \le
    2\norm{r^\star}_2 .
    \label{eqn:pairalign_basic_ineq}
\end{align}

Next, we control the residual $r^\star$ and the conditioning of
$\widehat{\Sigma}$. Since $\ws$ solves the population equation
$\Sigma\ws=\nu$, we have
$
    r^\star
    =
    \widehat{\Sigma}\ws-\widehat{\nu}
    =
    (\widehat{\Sigma}-\Sigma)\ws
    -
    (\widehat{\nu}-\nu).
$
Therefore,
\begin{align}
    \norm{r^\star}_2
    &\le
    \norm{\widehat{\Sigma}-\Sigma}\norm{\ws}_2
    +
    \norm{\widehat{\nu}-\nu}_2.
    \label{eqn:pairalign_residual_bound}
\end{align}

We now apply the edge-weighted U-statistic concentration bound from
\lemref{concen_random_bounded_functions}.
We first control $\widehat\nu$. Define the empirical target edge density
\[
    \widehat\pi^{(1)}
    \defn
    \frac{1}{N^{(1)}}\sum_{1\le u<v\le n^{(1)}}\atar_{uv}.
\]
For $u<v$, write
$
    b_{uv}^{(1)}
    =
    \bigl(
    \mathbf 1\{h(\xtar_u)=\tilde y,
          h(\xtar_v)=\tilde y'\}
    \bigr)_{(\tilde y,\tilde y')\in\Ycal^2}
    \in\R^{L^2},
$
and define the symmetrized kernel
\[
    \bar b_{uv}^{(1)}
    =
    \frac12\left(b_{uv}^{(1)}+b_{vu}^{(1)}\right).
\]
Then $\norm{\bar b_{uv}^{(1)}}_2\le 1$, and $\widehat\nu$ can be
written as the ratio
\[
    \widehat\nu
    =
    \frac{
    N^{(1)-1}\sum_{u<v}\atar_{uv}\bar b_{uv}^{(1)}
    }{
    \widehat\pi^{(1)}
    }.
\]
Moreover, by exchangeability of the two endpoints under CSBM,
\[
    \mathbb E\!\left[\atar_{uv}\bar b_{uv}^{(1)}\right]
    =
    \pi^{(1)}\nu.
\]
Applying~\corref{concen_random_vector_bounded_functions}
to the bounded symmetric kernel $\bar b_{uv}^{(1)}$, and applying the scalar
version of~\lemref{concen_random_bounded_functions} to the kernel identically
equal to one, gives, after a union bound and adjusting universal constants,
with probability at least $1-\delta$,
\[
    \left\|
    \frac1{N^{(1)}}\sum_{u<v}\atar_{uv}\bar b_{uv}^{(1)}
    -
    \pi^{(1)}\nu
    \right\|_2
    \le
    c\mathcal E_1(\delta),
    \qquad
    |\widehat\pi^{(1)}-\pi^{(1)}|
    \le
    c\mathcal E_1(\delta).
\]
By the condition~\eqnref{pairalign_sample_size_conditions}, with the universal constant chosen sufficiently
small, we have $\widehat\pi^{(1)}\ge \pi^{(1)}/2$ on this event. Since
$\norm{\nu}_2\le 1$, it follows that
\begin{align}
\norm{\widehat\nu-\nu}_2
&=
\left\|
\frac{
N^{(1)-1}\sum_{u<v}\atar_{uv}\bar b_{uv}^{(1)}
}{
\widehat\pi^{(1)}
}
-
\frac{\pi^{(1)}\nu}{\pi^{(1)}}
\right\|_2
\nonumber\\
&\le
\frac{
\left\|
N^{(1)-1}\sum_{u<v}\atar_{uv}\bar b_{uv}^{(1)}
-
\pi^{(1)}\nu
\right\|_2
+
|\widehat\pi^{(1)}-\pi^{(1)}|\norm{\nu}_2
}{
\widehat\pi^{(1)}
}
\nonumber\\
&\le
c\frac{\mathcal E_1(\delta)}{\pi^{(1)}}.
\label{eqn:pairalign_nu_conc}
\end{align}

Next, we control $\widehat\Sigma$. Define
$
    \widehat\pi^{(0)}
    =
    \frac{1}{N^{(0)}}\sum_{1\le u<v\le n^{(0)}}\asrc_{uv}.
$
For $u<v$, write
$
    b_{uv}^{(0)}
    =
    \bigl(
    \mathbf 1\{h(\xsrc_u)=\tilde y,
          h(\xsrc_v)=\tilde y'\}
    \bigr)_{(\tilde y,\tilde y')\in\Ycal^2}
    \in\R^{L^2},
$
and let $e_{yy'}\in\R^{L^2}$ denote the standard basis vector corresponding to
the label pair $(y,y')$. Define the symmetrized matrix-valued kernel
\[
    K_{uv}^{(0)}
    =
    \frac12
    \left[
    b_{uv}^{(0)}e_{\ysrc_u\ysrc_v}^{\top}
    +
    b_{vu}^{(0)}e_{\ysrc_v\ysrc_u}^{\top}
    \right].
\]
The kernel $K_{uv}^{(0)}$ is symmetric in $(u,v)$ and satisfies
$\norm{K_{uv}^{(0)}}\le 1$. Then $\widehat\Sigma$ can be written as
\[
    \widehat\Sigma
    =
    \frac{
    N^{(0)-1}\sum_{u<v}\asrc_{uv}K_{uv}^{(0)}
    }{
    \widehat\pi^{(0)}
    }.
\]
Moreover,
\[
    \mathbb E\!\left[\asrc_{uv}K_{uv}^{(0)}\right]
    =
    \pi^{(0)}\Sigma.
\]
Applying~\corref{concen_rectangular_matrix} to the bounded rectangular kernel
$K_{uv}^{(0)}$, and applying the scalar version of
\lemref{concen_random_bounded_functions} to the kernel identically equal to
one, gives, after a union bound and adjusting universal constants, with
probability at least $1-\delta$,
\[
    \left\|
    \frac1{N^{(0)}}\sum_{u<v}\asrc_{uv}K_{uv}^{(0)}
    -
    \pi^{(0)}\Sigma
    \right\|
    \le
    c\mathcal E_0(\delta),
    \qquad
    |\widehat\pi^{(0)}-\pi^{(0)}|
    \le
    c\mathcal E_0(\delta).
\]
By the condition~\eqnref{pairalign_sample_size_conditions}, with the universal constant chosen
sufficiently small, we have $\widehat\pi^{(0)}\ge \pi^{(0)}/2$ on this event.
Since $\norm{\Sigma}\le 1$, the same ratio argument gives
\begin{align}
    \norm{\widehat{\Sigma}-\Sigma}
    \le
    c\frac{\mathcal E_0(\delta)}{\pi^{(0)}}.
    \label{eqn:pairalign_sigma_conc}
\end{align}

Combining~\eqref{eqn:pairalign_residual_bound},
\eqref{eqn:pairalign_nu_conc}, and~\eqref{eqn:pairalign_sigma_conc}, we obtain,
with probability at least $1-2\delta$,
\begin{align}
    \norm{r^\star}_2
    \le
    c\left[
    \norm{\ws}_2\frac{\mathcal E_0(\delta)}{\pi^{(0)}}
    +
    \frac{\mathcal E_1(\delta)}{\pi^{(1)}}
    \right].
    \label{eqn:pairalign_residual_final}
\end{align}

It remains to lower bound $\norm{\widehat{\Sigma}\Delta}_2$ in terms of
$\norm{\Delta}_2$. By~\eqref{eqn:pairalign_sample_size_conditions} and~\eqref{eqn:pairalign_sigma_conc}, we have
\[
    \norm{\widehat{\Sigma}-\Sigma}
    \le
    c_0\frac{\mathcal E_0(\delta)}{\pi^{(0)}}
    \le
    \frac{\sigma_{\min}^{\mathrm{PA}}}{2}.
\]
Therefore, by Weyl's inequality, it follows that
\[
    \sigma_{\min}(\widehat{\Sigma})
    \ge
    \sigma_{\min}(\Sigma)-\norm{\widehat{\Sigma}-\Sigma}
    \ge
    \frac{\sigma_{\min}^{\mathrm{PA}}}{2}.
\]
Consequently,
\[
    \norm{\widehat{\Sigma}\Delta}_2
    \ge
    \frac{\sigma_{\min}^{\mathrm{PA}}}{2}\norm{\Delta}_2.
\]
Combining this with~\eqref{eqn:pairalign_basic_ineq} and
\eqref{eqn:pairalign_residual_final}, we obtain
\[
    \norm{\wh-\ws}_2
    =
    \norm{\Delta}_2
    \le
    c(\sigma_{\min}^{\mathrm{PA}})^{-1}
    \left[
    \norm{\ws}_2\frac{\mathcal E_0(\delta)}{\pi^{(0)}}
    +
    \frac{\mathcal E_1(\delta)}{\pi^{(1)}}
    \right].
\]
Since $\pi^{(e)}\le\Delta^{(e)}\le q_{\max}^{(e)}$ by~\eqref{eqn:avg_connection_prob}
and Jensen's inequality, expanding $\mathcal E_0(\delta)$ and $\mathcal E_1(\delta)$ gives
\[
\norm{\wh-\ws}_2
\le
\underbrace{
c(\sigma_{\min}^{\mathrm{PA}})^{-1}
\max_{e\in\{0,1\}}\frac{q_{\max}^{(e)}}{\pi^{(e)}}
}_{=:C_{\mathrm{PA}}}
\sum_{e\in\{0,1\}}
\alpha_e
\left\{
\sqrt{\frac{r_\delta}{n^{(e)}}}
+
\frac{\log(3L^2)r_\delta}{n^{(e)}}
+
\sqrt{\frac{r_\delta}{N^{(e)}\pi^{(e)}}}
+
\frac{r_\delta}{N^{(e)}\pi^{(e)}}
\right\},
\]
where $\alpha_1=1$ and $\alpha_0=\norm{\ws}_2$. This completes the proof.

\subsection{Proof of~\thmref{plsa_fully_plugin}}\label{app:proof_plsa_fully_plugin}

Recall the concentration radius $\mathcal E_e(\delta)$ defined in~\eqref{eqn:envelope2}. In addition
to the conditions in~\thmref{plsa_finite_sample}, the sample-size conditions used
in~\thmref{plsa_fully_plugin} are
\begin{equation}\label{eqn:plugin_sample_size_conditions}
\begin{cases}
\displaystyle
\frac{\mathcal E_0(\delta)}{\pi^{(0)}}
\le
c\min\Bigl\{\pmin^2,\min_{y,y'}\psrc(y_u=y,y_v=y'\mid a_{uv}=1)\Bigr\}, \\[0.8em]
\displaystyle
\text{the right-hand side of the bound in~\thmref{plsa_finite_sample}}
\le
\frac{\taumin\pi^{(0)}}{2q_{\max}^{(0)}},
\end{cases}
\end{equation}
where $c>0$ is a sufficiently small universal constant. Note that the right-hand side of the first condition
is positive: indeed, since
$\psrc(y_u=y,y_v=y'\mid a_{uv}=1)=\psrc(y,y')\qsrc(y,y')/\pi^{(0)}$, it suffices to show that
$\qsrc(y,y')>0$ for all $y,y'$. If $\qsrc(y,y')=0$ for some $y,y'$, then $\Sf(W;x_u,x_v)$ does not depend on
$W_{yy'}$, so the Hessian in the definition of $\lamminf$ has a zero row, which contradicts
$\lamminf>0$.

Now by the triangle inequality and~\thmref{plsa_finite_sample}, it suffices to bound
$\norm{\vech(\Wt)-\vech(\Wh)}_2$. The argument follows precisely the proof
of~\thmref{plsa_finite_sample}, and all gradients and Hessians below are taken in $\vech$
coordinates as in~\appref{vec_derivativese}. Throughout this proof, $C>0$ denotes a constant that
depends only on $L,\pmin,\taumin,\lamminf$, and $\min_{y,y'}\psrc(y_u=y,y_v=y'\mid a_{uv}=1)$, and
may change from line to line.

To compare $\Wh$ and $\Wt$, we first reparameterize them. Write
$\rho_{yy'}=\psrc(y_u=y,y_v=y'\mid a_{uv}=1)$, let
$\widehat\rho_{yy'}=\phsrc(y_u=y,y_v=y'\mid a_{uv}=1)$, and set $\widehat\Theta=\rho\odot\Wh$ and
$\widetilde\Theta=\widehat\rho\odot\Wt$. Since $\Wh\in\Wcal$ and $\Wt\in\Wtcal$, both $\widehat\Theta$ and $\widetilde\Theta$ are symmetric and lie in the
probability simplex in $\R^{L^2}$ (see Appendix~\ref{subsec:optimization_eg}). Since
$\rho_{yy'}=\psrc(y,y')\qsrc(y,y')/\pi^{(0)}$ and
$\widehat\rho_{yy'}=\phsrc(y,y')\qhsrc(y,y')/\widehat\pi^{(0)}$, we have
$\qsrc(y,y')W_{yy'}=\pi^{(0)}\Theta_{yy'}/\psrc(y,y')$ for $\Theta=\rho\odot W$, and
$\qhsrc(y,y')W_{yy'}=\widehat\pi^{(0)}\Theta_{yy'}/\phsrc(y,y')$ for $\Theta=\widehat\rho\odot W$. So
substituting into~\eqref{eqn:plsa_emp} and~\eqref{eqn:plsa_emp_plugin} and dropping terms independent of
$\Theta$ shows that, with $\theta=\vech(\Theta)$, the vectors $\widehat\theta=\vech(\widehat\Theta)$ and
$\widetilde\theta=\vech(\widetilde\Theta)$ maximize, over the simplex,
\[
\widehat\ell(\theta)=\frac{1}{N^{(1)}}\sum_{u<v}\atar_{uv}\log\inner{v_{uv}}{\theta},
\qquad
\widetilde\ell(\theta)=\frac{1}{N^{(1)}}\sum_{u<v}\atar_{uv}\log\inner{\widetilde v_{uv}}{\theta},
\]
where $v_{uv}=D_L^\top\vect(V_{uv})$ and $\widetilde v_{uv}=D_L^\top\vect(\widetilde V_{uv})$, with
$(V_{uv})_{yy'}=f_y(\xtar_u)f_{y'}(\xtar_v)/\psrc(y,y')$ and
$(\widetilde V_{uv})_{yy'}=f_y(\xtar_u)f_{y'}(\xtar_v)/\phsrc(y,y')$.

We next control the estimated source quantities. Since the labels are i.i.d., $\phsrc(y,y')$ is a
U-statistic of order two with a kernel taking values in $\{0,1\}$. Hoeffding's inequality for
U-statistics~\citep[Corollary~3.3]{pitcan2017note} and a union bound over $(y,y')$ then give, with
probability at least $1-\delta$,
\[
\max_{y,y'}\left|\phsrc(y,y')-\psrc(y,y')\right|
\le
2\sqrt{\frac{r_\delta}{n^{(0)}}}
\le
2\frac{\mathcal E_0(\delta)}{\pi^{(0)}},
\]
where the last step uses $\pi^{(0)}\le\Delta^{(0)}$. Moreover, $\widehat\rho_{yy'}$ is a
ratio of the same form as $\widehat\Sigma$ in the proof of~\thmref{pairalign_finite_sample}, with the
indicator of the labels $(y,y')$ in place of the kernel $K_{uv}^{(0)}$. The first condition in~\eqref{eqn:plugin_sample_size_conditions} implies
the conditions used for~\eqref{eqn:pairalign_sigma_conc}, so the same argument gives, with probability at
least $1-\delta$, $\norm{\widehat\rho-\rho}_\infty\le c_1\mathcal E_0(\delta)/\pi^{(0)}$ for a universal
constant $c_1>0$. Therefore, by the first
condition in~\eqref{eqn:plugin_sample_size_conditions}, for all $y,y'$, we have
\begin{align}
\frac12\psrc(y,y')
\le
\phsrc(y,y')
\le
\frac32\psrc(y,y'),
\qquad
\widehat\rho_{yy'}\ge\frac12\rho_{yy'}.
\label{eqn:plugin_source_bounds}
\end{align}

We next lower bound $\inner{v_{uv}}{\widehat\theta}$ and $\inner{\widetilde v_{uv}}{\widehat\theta}$ on the target edges. On the event of~\thmref{plsa_finite_sample}, the second condition
in~\eqref{eqn:plugin_sample_size_conditions} gives
$\norm{\vech(\Wh)-\vech(\Wf)}_2\le\taumin\pi^{(0)}/(2q_{\max}^{(0)})$. Since the weights
$f_y(x_u)f_{y'}(x_v)$ are nonnegative and sum to one, it follows that
\[
\Sf(\Wh;x_u,x_v)
\ge
\Sf(\Wf;x_u,x_v)-q_{\max}^{(0)}\norm{\vech(\Wh)-\vech(\Wf)}_2
\ge
\frac{\taumin\pi^{(0)}}{2},
\]
on the target edge support. Therefore,
$\inner{v_{uv}}{\widehat\theta}=\Sf(\Wh;\xtar_u,\xtar_v)/\pi^{(0)}\ge\taumin/2$,
and~\eqref{eqn:plugin_source_bounds} gives $\inner{\widetilde v_{uv}}{\widehat\theta}\ge\taumin/3$.

Now let $\kappa=\inf_{t\in[0,1]}\lambda_{\min}\bigl(-\nabla^2\widetilde\ell((1-t)\widehat\theta+t\widetilde\theta)\bigr)$. Since $\widetilde\theta$ maximizes $\widetilde\ell$ and
$\widehat\theta$ maximizes $\widehat\ell$ over the simplex, the argument
in~\eqref{eqn:plsa_taylor_expansion}-\eqref{eqn:plsa_gradient_to_error} applies with
$\widetilde\ell,\widehat\ell,\widetilde\theta,\widehat\theta$ in place of
$\lossh,\loss,\wh,\wf$, and gives
\begin{align}
\norm{\widetilde\theta-\widehat\theta}_2
\le
\frac{2}{\kappa}
\norm{\nabla\widetilde\ell(\widehat\theta)-\nabla\widehat\ell(\widehat\theta)}_2.
\label{eqn:plugin_basic}
\end{align}
It remains to bound $\kappa$ and the gradient difference in~\eqref{eqn:plugin_basic}. For $\kappa$, note that
\[
-\nabla^2\widetilde\ell(\theta)
=
\frac{1}{N^{(1)}}\sum_{u<v}\atar_{uv}
\frac{\widetilde v_{uv}\widetilde v_{uv}^\top}{\inner{\widetilde v_{uv}}{\theta}^2}.
\]
For $\theta=(1-t)\widehat\theta+t\widetilde\theta$ with $t\in[0,1]$, we have
$f_y(\xtar_u)f_{y'}(\xtar_v)\le1$ and the entries of $\Theta$ sum to one,
so~\eqref{eqn:plugin_source_bounds} gives
$\inner{\widetilde v_{uv}}{\theta}\le\max_{y,y'}\phsrc(y,y')^{-1}\le2/\pmin^2$, and hence
\[
-\nabla^2\widetilde\ell(\theta)
\succeq
\frac{\pmin^4}{4}\cdot\frac{1}{N^{(1)}}\sum_{u<v}\atar_{uv}\widetilde v_{uv}\widetilde v_{uv}^\top.
\]
Recall $\Psi_{uv}$ and $H(w)$ from~\appref{proof_thm_main}. Comparing coordinates gives
$\widetilde v_{uv}=D\Psi_{uv}$, where $D$ is diagonal with entries
$1/\{\phsrc(y,y')\qsrc(y,y')\}\ge2/(3\pi^{(0)})$ by~\eqref{eqn:plugin_source_bounds}. Since
$\Sf(\Wf;x_u,x_v)\ge\taumin\pi^{(0)}$ by~\assumpref{plsa_lower_bound}, the smallest eigenvalue of the
right-hand side above is at least $\pmin^4\taumin^2\lambda_{\min}(H(\wf))/9$. On the event
of~\thmref{plsa_finite_sample}, $\lambda_{\min}(H(\wf))\ge\pi^{(1)}\lamminf/2$, and therefore
$\kappa\ge\pmin^4\taumin^2\lamminf\pi^{(1)}/18$.

For the gradient difference, we have
\begin{align}
\nabla\widetilde\ell(\widehat\theta)-\nabla\widehat\ell(\widehat\theta)
=
\frac{1}{N^{(1)}}\sum_{u<v}\atar_{uv}
\left(
\frac{\widetilde v_{uv}}{\inner{\widetilde v_{uv}}{\widehat\theta}}
-
\frac{v_{uv}}{\inner{v_{uv}}{\widehat\theta}}
\right).
\label{eqn:plugin_grad_diff}
\end{align}
By~\eqref{eqn:plugin_source_bounds} and the bound on $|\phsrc(y,y')-\psrc(y,y')|$ above, we have
$|1/\phsrc(y,y')-1/\psrc(y,y')|\le C\mathcal E_0(\delta)/\pi^{(0)}$, so
$\norm{\widetilde v_{uv}-v_{uv}}_2$ and $|\inner{\widetilde v_{uv}-v_{uv}}{\widehat\theta}|$ are both at
most $C\mathcal E_0(\delta)/\pi^{(0)}$. Together with the lower bounds on $\inner{v_{uv}}{\widehat\theta}$ and
$\inner{\widetilde v_{uv}}{\widehat\theta}$, this shows that
the term in parentheses in~\eqref{eqn:plugin_grad_diff} has norm at most
$C\mathcal E_0(\delta)/\pi^{(0)}$.
Further, by the proof of~\thmref{pairalign_finite_sample}, with probability at least $1-\delta$,
$|\widehat\pi^{(1)}-\pi^{(1)}|\le c_2\mathcal E_1(\delta)$ for a universal constant $c_2>0$, so
$\widehat\pi^{(1)}\le C\pi^{(1)}$ under the
conditions in~\thmref{plsa_finite_sample}. Hence,~\eqref{eqn:plugin_grad_diff} gives
$\norm{\nabla\widetilde\ell(\widehat\theta)-\nabla\widehat\ell(\widehat\theta)}_2\le C\pi^{(1)}\mathcal E_0(\delta)/\pi^{(0)}$.

Finally, substituting the last two bounds into~\eqref{eqn:plugin_basic} gives
$\norm{\widetilde\theta-\widehat\theta}_2\le C\mathcal E_0(\delta)/\pi^{(0)}$. Since
$\Wh=\widehat\Theta/\rho$ and $\Wt=\widetilde\Theta/\widehat\rho$ entrywise,
\[
|\Wt_{yy'}-\Wh_{yy'}|
\le
\frac{|\widetilde\Theta_{yy'}-\widehat\Theta_{yy'}|}{\widehat\rho_{yy'}}
+
\frac{\widehat\Theta_{yy'}|\widehat\rho_{yy'}-\rho_{yy'}|}{\rho_{yy'}\widehat\rho_{yy'}}
\le
C\frac{\mathcal E_0(\delta)}{\pi^{(0)}},
\]
where the last step uses~\eqref{eqn:plugin_source_bounds}, $\widehat\Theta_{yy'}\le1$, and the bounds on
$\norm{\widetilde\theta-\widehat\theta}_2$ and $\norm{\widehat\rho-\rho}_\infty$.
Since $\pi^{(0)}\le\Delta^{(0)}\le q_{\max}^{(0)}$, expanding $\mathcal E_0(\delta)$ gives
\[
\norm{\vech(\Wt)-\vech(\Wh)}_2
\le
\underbrace{
C\frac{q_{\max}^{(0)}}{\pi^{(0)}}
}_{=:C_{\rm src}}
\left\{
\sqrt{\frac{r_\delta}{n^{(0)}}}
+
\frac{\log(3L^2)r_\delta}{n^{(0)}}
+
\sqrt{\frac{r_\delta}{N^{(0)}\pi^{(0)}}}
+
\frac{r_\delta}{N^{(0)}\pi^{(0)}}
\right\}.
\]
Combining this with~\thmref{plsa_finite_sample} completes the proof.

\subsection{Proof of~\thmref{pairalign_empirical_feasible}}\label{app:proof_pairalign_empirical_feasible}

Recall again the concentration radius $\mathcal E_e(\delta)$ defined in~\eqref{eqn:envelope2}. In addition to
the conditions in~\thmref{pairalign_finite_sample}, the sample-size condition used
in~\thmref{pairalign_empirical_feasible} is
\begin{equation}\label{eqn:pairalign_plugin_condition}
\norm{\ws}_1\frac{\mathcal E_0(\delta)}{\pi^{(0)}}\le c,
\end{equation}
where $c>0$ is a sufficiently small constant depending only on $L$. Throughout this proof, we work on
the event in the proof of~\thmref{pairalign_finite_sample}, and $C>0$ denotes a constant that depends
only on $L$ and may change from line to line.

Since $\ws$ need not lie in $\Wtcal_{\mathrm{PA}}$, we first rescale it. Recall $\rho$ and
$\widehat\rho$ from the proof of~\thmref{plsa_fully_plugin}. Since
$\widehat\rho=\widehat\Sigma^\top\mathbf 1$ and $\rho=\Sigma^\top\mathbf 1$,~\eqref{eqn:pairalign_sigma_conc}
gives $\norm{\widehat\rho-\rho}_\infty\le C\mathcal E_0(\delta)/\pi^{(0)}$. Let
$\bar w=\ws/\inner{\widehat\rho}{\ws}$. Since $\inner{\rho}{\ws}=1$, H\"older's inequality
and~\eqref{eqn:pairalign_plugin_condition} give
\[
|\inner{\widehat\rho}{\ws}-1|
=
|\inner{\widehat\rho-\rho}{\ws}|
\le
\norm{\widehat\rho-\rho}_\infty\norm{\ws}_1
\le
C\norm{\ws}_1\frac{\mathcal E_0(\delta)}{\pi^{(0)}}
\le
\frac12.
\]
Hence $\bar w\in\Wtcal_{\mathrm{PA}}$ and
\begin{align}
\norm{\bar w-\ws}_2
\le
2|\inner{\widehat\rho}{\ws}-1|\norm{\ws}_2
\le
C\norm{\ws}_1\norm{\ws}_2\frac{\mathcal E_0(\delta)}{\pi^{(0)}}.
\label{eqn:pairalign_rescale}
\end{align}

We now repeat the proof of~\thmref{pairalign_finite_sample} with $\bar w$ in place of $\ws$. The
optimality of $\widetilde w_{\rm PA}$ gives, as in~\eqref{eqn:pairalign_basic_ineq},
\[
\norm{\widehat\Sigma(\widetilde w_{\rm PA}-\bar w)}_2
\le
2\norm{\widehat\Sigma\bar w-\widehat\nu}_2
\le
2\norm{r^\star}_2+2\norm{\bar w-\ws}_2,
\]
where the last step uses $\widehat\Sigma\bar w-\widehat\nu=r^\star+\widehat\Sigma(\bar w-\ws)$ and
$\norm{\widehat\Sigma}\le1$. Since $\sigma_{\min}(\widehat\Sigma)\ge\sigma_{\min}^{\mathrm{PA}}/2$,
\[
\norm{\widetilde w_{\rm PA}-\ws}_2
\le
\norm{\widetilde w_{\rm PA}-\bar w}_2+\norm{\bar w-\ws}_2
\le
\frac{4}{\sigma_{\min}^{\mathrm{PA}}}\norm{r^\star}_2
+
\left(1+\frac{4}{\sigma_{\min}^{\mathrm{PA}}}\right)\norm{\bar w-\ws}_2.
\]
Note that $\sigma_{\min}^{\mathrm{PA}}\le\norm{\Sigma}\le1$, and that $\rho_{yy'}\le1$ and
$\inner{\rho}{\ws}=1$ imply $\norm{\ws}_1\ge1$. Substituting~\eqref{eqn:pairalign_residual_final}
and~\eqref{eqn:pairalign_rescale} therefore gives
\[
\norm{\widetilde w_{\rm PA}-\ws}_2
\le
\frac{C\norm{\ws}_1}{\sigma_{\min}^{\mathrm{PA}}}
\left[
\norm{\ws}_2\frac{\mathcal E_0(\delta)}{\pi^{(0)}}
+
\frac{\mathcal E_1(\delta)}{\pi^{(1)}}
\right].
\]
Expanding $\mathcal E_0(\delta)$ and $\mathcal E_1(\delta)$ as in the proof
of~\thmref{pairalign_finite_sample} gives the bound with $C_{\rm PA}'=C\norm{\ws}_1C_{\rm PA}$. This
completes the proof.

\subsection{Proof of~\thmref{plsa_approx_invariance}}\label{app:proof_plsa_approx_invariance}

Write $z=f(x)$, and recall the objective $\ell$ from the proof of~\thmref{plsa_calibration_bias}. Since
the scores depend on $(x_u,x_v)$ only through $(z_u,z_v)$, we can define
\[
\widetilde\ell(w)
=
\mathbb E_{p_{\Ws}}\!\left[\log\Sf(W;x_u,x_v)\right],
\qquad
\widetilde\ell^\star(w)
=
\mathbb E_{p_{\Ws}}\!\left[\log\Sfs(W;x_u,x_v)\right],
\]
where $\mathbb E_{p_{\Ws}}$ denotes the expectation over $(z_u,z_v)$ under
$p_{\Ws}(z_u,z_v\mid a_{uv}=1)$.

We first compare $p_{\Ws}(z_u,z_v\mid a_{uv}=1)$ with the target edge distribution. By the definition
of $\Ws$,
\[
p_{\Ws}(z_u,z_v\mid a_{uv}=1)
=
\sum_{y,y'}\ptar(y_u=y,y_v=y'\mid a_{uv}=1)\psrc(z_u\mid y)\psrc(z_v\mid y'),
\]
and $\ptar(z_u,z_v\mid a_{uv}=1)$ has the same form with $\ptar(z\mid y)$ in place of
$\psrc(z\mid y)$. Since $z=f(x)$,~\eqref{eqn:approx_invariance} gives
$d_{\rm TV}(\ptar(z\mid y),\psrc(z\mid y))\le\epsilon$ for every $y$. The TV distance
between two product distributions is at most the sum of the distances between their factors, so
\begin{align}
d_{\rm TV}\left(\ptar(z_u,z_v\mid a_{uv}=1),p_{\Ws}(z_u,z_v\mid a_{uv}=1)\right)
\le
2\epsilon.
\label{eqn:approx_tv}
\end{align}

We next reduce the problem to a gradient bound. By the expression for $p_W$ in~\sectionref{plsa}, for
any $W\in\Wcal$,
\[
\widetilde\ell^\star(\ws)-\widetilde\ell^\star(w)
=
\kl{p_{\Ws}(\cdot\mid a_{uv}=1)}{p_W(\cdot\mid a_{uv}=1)}
\ge0,
\]
so $\ws$ maximizes $\widetilde\ell^\star$ over $\Wcal$. The proof
of~\thmref{plsa_calibration_bias} up to~\eqref{eqn:plsa_cal_grad_diff} therefore applies with
$\widetilde\ell^\star$ in place of $\ell^\star$, and gives
\begin{align}
\norm{\wf-\ws}_2
\le
\frac{2}{\taumin^2\pmin^4\lamminf}
\left(
\norm{\nabla\ell(\ws)-\nabla\widetilde\ell(\ws)}_2
+
\norm{\nabla\widetilde\ell(\ws)-\nabla\widetilde\ell^\star(\ws)}_2
\right).
\label{eqn:approx_grad_decomp}
\end{align}

It remains to bound the two terms in~\eqref{eqn:approx_grad_decomp}. For the first term, $\nabla\ell(\ws)$ and
$\nabla\widetilde\ell(\ws)$ are the expectations of the same function
$g=D_L^\top(q_{\mathrm{vec}}^{(0)}\odot Z_{uv})/\Sf(\Ws;x_u,x_v)$ under the target edge distribution and
under $p_{\Ws}(z_u,z_v\mid a_{uv}=1)$. Moreover,
$\norm{g}_2\le\sqrt2q_{\max}^{(0)}/(\taumin\pi^{(0)})$ wherever
$\Sf(\Ws;x_u,x_v)\ge\taumin\pi^{(0)}$. This lower bound holds on the support of
$\ptar(z_u,z_v\mid a_{uv}=1)$ by~\assumpref{plsa_lower_bound}. It also holds on the support of
$p_{\Ws}(z_u,z_v\mid a_{uv}=1)$ by the additional assumption in~\thmref{plsa_approx_invariance}, since
$p_{\Ws}(z_u,z_v\mid a_{uv}=1)=0$ wherever $\psrc(z_u,z_v\mid a_{uv}=1)=0$ by the definition of $p_W$. Therefore,
\begin{align*}
\norm{\nabla\ell(\ws)-\nabla\widetilde\ell(\ws)}_2
&\le
2\sup_{\mathcal S}\norm{g}_2\cdot
d_{\rm TV}\left(\ptar(z_u,z_v\mid a_{uv}=1),p_{\Ws}(z_u,z_v\mid a_{uv}=1)\right)\\
&\le
\frac{4\sqrt2q_{\max}^{(0)}}{\taumin\pi^{(0)}}\epsilon,
\end{align*}
where $\mathcal S=\operatorname{supp}\{\ptar(z_u,z_v\mid a_{uv}=1)\}\cup\operatorname{supp}\{p_{\Ws}(z_u,z_v\mid a_{uv}=1)\}$ is
the union of the two supports, and the last step uses~\eqref{eqn:approx_tv}.
For the second term, note that it is the quantity bounded in~\lemref{plsa_calibration_two_scores}, with
expectations under
$p_{\Ws}(z_u,z_v\mid a_{uv}=1)$ instead of the target edge distribution.
\lemref{plsa_calibration_two_scores} uses~\assumpref{gss} only to make these two distributions equal
(see~\sectionref{dist_matching_structure_estimation}). So, since
$\Sf(\Ws;x_u,x_v)\ge\taumin\pi^{(0)}$ on the support of $p_{\Ws}(z_u,z_v\mid a_{uv}=1)$, we can deduce that the same
bound holds, i.e.,
\[
\norm{\nabla\widetilde\ell(\ws)-\nabla\widetilde\ell^\star(\ws)}_2
\le
C_{\rm grad}\MC(f).
\]
Substituting these bounds into~\eqref{eqn:approx_grad_decomp} gives
\[
\norm{\wf-\ws}_2
\le
C_{\rm cal}\MC(f)
+
\underbrace{
\frac{8\sqrt2}{\lamminf\taumin^3\pmin^4}
\frac{q_{\max}^{(0)}}{\pi^{(0)}}
}_{=:C_{\rm approx}}
\epsilon,
\]
where $C_{\rm cal}$ is the constant in~\thmref{plsa_calibration_bias}. This completes the proof.

\section{Proof of propositions}

\subsection{Proof of~\propref{uniqueness_edge}}

Note that $\Ws\in\Wcal$ by definition, and that $\Ws$ satisfies the
matching equation~\eqnref{matching_eqn_conditioned} (see~\appref{details_pcon}), which
proves the ``if'' direction. For the ``only if'' direction, assume that the set
$\{\psrc(z\mid y):y=1,\ldots,L\}$ is linearly independent. Suppose that
$W\in\Wcal$ satisfies the matching equation. Since $\Ws$ is also a solution, we have
\[
    p_W(z_u,z_v\mid a_{uv}=1)
    =
    p_{\Ws}(z_u,z_v\mid a_{uv}=1),
\]
for all $z_u,z_v\in\Zcal$.

Recall that, under the CSBM and Assumption~\ref{assump:gss}, the
edge-conditioned source distribution factorizes as
\[
\psrc(z_u,z_v,y_u,y_v\mid a_{uv}=1)
=
\psrc(z_u\mid y_u)\psrc(z_v\mid y_v)
\frac{\qsrc(y_u,y_v)\psrc(y_u)\psrc(y_v)}{\pi^{(0)}} .
\]
Substituting this into the definitions of $p_W$ and $p_{\Ws}$ and rearranging
terms, we obtain
\begin{align*}
0
&=
p_W(z_u,z_v\mid a_{uv}=1)
-
p_{\Ws}(z_u,z_v\mid a_{uv}=1)\\
&=
\sum_{y_u,y_v=1}^{L}
\psrc(z_u\mid y_u)\psrc(z_v\mid y_v)
\frac{\qsrc(y_u,y_v)\psrc(y_u)\psrc(y_v)}{\pi^{(0)}}
\left(W_{y_u y_v}-(\Ws)_{y_u y_v}\right).
\end{align*}
Since $\{\psrc(z\mid y):y=1,\ldots,L\}$ is linearly independent, the set of functions
\[
\left\{
(z_u,z_v)\mapsto
\psrc(z_u\mid y_u)\psrc(z_v\mid y_v)
:
y_u,y_v=1,\ldots,L
\right\},
\]
is also linearly independent on $\Zcal\times\Zcal$. This implies that, for
all pairs $(y_u,y_v)$,
\[
\frac{\qsrc(y_u,y_v)\psrc(y_u)\psrc(y_v)}{\pi^{(0)}}
\left(W_{y_u y_v}-(\Ws)_{y_u y_v}\right)
=0.
\]
By the assumption that
$\psrc(y_u=y,y_v=y'\mid a_{uv}=1)>0$ for all $y,y'$, we have
$\qsrc(y,y')\psrc(y)\psrc(y')>0$. Hence we can obtain
$W_{y_u y_v}=(\Ws)_{y_u y_v}$ for all pairs $(y_u,y_v)$. Thus $W=\Ws$,
proving uniqueness.

Conversely, suppose that all entries of $\Ws$ are strictly positive and
that the set
$\{\psrc(z\mid y):y=1,\ldots,L\}$ is linearly dependent. Then there exists a
nonzero vector $v=(v_1,\ldots,v_L)\in\R^L$ such that
$
    \sum_{y=1}^{L}v_y\psrc(z\mid y)=0
$
for all $z\in\Zcal$. Define a perturbation $\Delta\in\mathbb S^L$ as
\[
    \Delta_{yy'}
    =
    \frac{v_yv_{y'}\pi^{(0)}}
    {\qsrc(y,y')\psrc(y)\psrc(y')}.
\]
Let $\widetilde W=\Ws+\epsilon\Delta$ for some $\epsilon\in\R$. Since $v$ is
nonzero, $\Delta$ is nonzero, so $\widetilde W\ne \Ws$ whenever
$\epsilon\ne0$. We prove that $\widetilde W$ satisfies the matching equation.

Indeed, we have
\begin{align*}
&p_{\widetilde W}(z_u,z_v\mid a_{uv}=1)
-
p_{\Ws}(z_u,z_v\mid a_{uv}=1)\\
&\quad =
\epsilon
\sum_{y_u,y_v=1}^{L}
\psrc(z_u\mid y_u)\psrc(z_v\mid y_v)
\frac{\qsrc(y_u,y_v)\psrc(y_u)\psrc(y_v)}{\pi^{(0)}}
\Delta_{y_u y_v}\\
&\quad =
\epsilon
\sum_{y_u,y_v=1}^{L}
\psrc(z_u\mid y_u)\psrc(z_v\mid y_v)
v_{y_u}v_{y_v}\\
&\quad =
\epsilon
\left(
\sum_{y_u=1}^{L}v_{y_u}\psrc(z_u\mid y_u)
\right)
\left(
\sum_{y_v=1}^{L}v_{y_v}\psrc(z_v\mid y_v)
\right)
=0,
\end{align*}
since $\sum_{y=1}^{L}v_y\psrc(z\mid y)=0$. Thus
$p_{\widetilde W}=p_{\Ws}=\ptar$ in the edge-conditioned distribution, so
$\widetilde W$ satisfies the matching equation.

Finally, we check the constraint for $\widetilde W\in\Wcal$. Integrating
$\sum_y v_y\psrc(z\mid y)=0$ over $z$ gives $\sum_y v_y=0$. Hence
\begin{align*}
\sum_{y,y'}\psrc(y,y'\mid a_{uv}=1)\Delta_{yy'}
&=
\sum_{y,y'}
\frac{\qsrc(y,y')\psrc(y)\psrc(y')}{\pi^{(0)}}
\frac{v_yv_{y'}\pi^{(0)}}
{\qsrc(y,y')\psrc(y)\psrc(y')}\\
&=
\sum_{y,y'}v_yv_{y'}
=
\left(\sum_y v_y\right)^2
=0.
\end{align*}
Since $\Ws\in\Wcal$, it follows that $\widetilde W=\Ws+\epsilon\Delta$ also
satisfies
\[
\sum_{y,y'}\psrc(y,y'\mid a_{uv}=1)\widetilde W_{yy'}=1.
\]
Note that we also need $\widetilde W\ge0$. Since $\epsilon\Delta$ can be made
arbitrarily small by choosing $\epsilon$ sufficiently small and the entries
of $\Ws$ are strictly positive by assumption, then for sufficiently small
$\epsilon$, $\widetilde W$ remains in the feasible set $\Wcal$. Thus
uniqueness does not hold, completing the proof.

\subsection{Proof of~\propref{equivalence_edge}}

The proof follows directly from the definition of canonical calibration and the
identifiability result in~\propref{uniqueness_edge}. Recall that a predictor
$f$ is canonically calibrated on the source distribution if
$
    f_y(x)=\psrc(y\mid f(x))
$
for all $x\in\Xcal$ and $y\in\Ycal$. Let $z=f(x)\in\Delta^{L-1}$ denote the
latent feature vector. Then we can substitute the predicted probability
$f_y(\xtar_u)$ with the true source conditional probability
$\psrc(y\mid z^{(1)}_u)$ in the objective function~\eqnref{plsa_pop}, so the
population objective for $\Wf$ can be rewritten as
\begin{align*}
&\mathbb E\!\left[
    \log\left(
    \sum_{y,y'=1}^L
    f_y(\xtar_u)f_{y'}(\xtar_v)\qsrc(y,y')W_{yy'}
    \right)
    \,\middle|\,
    \atar_{uv}=1
\right]\\
&\quad =
\mathbb E\!\left[
    \log\left(
    \sum_{y,y'=1}^L
    \psrc(y\mid z^{(1)}_u)\psrc(y'\mid z^{(1)}_v)
    \qsrc(y,y')W_{yy'}
    \right)
    \,\middle|\,
    \atar_{uv}=1
\right].
\end{align*}
This expression is identical to
\eqnref{plsa_kl_objective}. Therefore,
\propref{uniqueness_edge} guarantees that $\Ws$ is the unique parameter in
$\Wcal$ that satisfies the edge-conditioned distribution matching equation
and, equivalently, maximizes the expected edge-conditioned log-likelihood.
Since the two objectives are identical under canonical calibration, it follows
that $\Wf=\Ws$.

\subsection{Proof of~\propref{hessian_lower_bound}}
		Fix any $h\in\R^{L(L+1)/2}$ and let $H\in\mathbb S^L$ be the symmetric matrix
		with $\vech(H)=h$. Define $B_H\in\mathbb S^L$ entrywise by
		\[
			(B_H)_{yy'} := \qsrc(y,y')H_{yy'} .
		\]
		For the path $W_t=\Wf+tH$, the directional derivative of the score is given by
		\[
			\frac{d}{dt}\Sf(W_t;x_u,x_v)
			=
			f(x_u)^\top B_H f(x_v).
		\]
		Therefore,
		\begin{align}\label{eqn:lower_bound1}
			h^\top(-\nabla^2_{\vech(W)}\lossf(\Wf))h
			&=
			\mathbb{E}\!\left[
				\frac{
				\{f(\xtar_u)^\top B_H f(\xtar_v)\}^2
				}{
				\Sf(\Wf;\xtar_u,\xtar_v)^2
				}
				\,\middle|\, \atar_{uv}=1
			\right] \nonumber \\
			&\ge
			\frac{1}{S_{f,\max}^2}
			\mathbb{E}\!\left[
				\{f(\xtar_u)^\top B_H f(\xtar_v)\}^2
				\,\middle|\, \atar_{uv}=1
			\right],
\end{align}
		where
		\[
			S_{f,\max}
			:=
			\sup_{(x_u,x_v)\in \mathrm{supp}\{\ptar(x_u,x_v\mid \atar_{uv}=1)\}}
			\Sf(\Wf;x_u,x_v).
		\]

		It remains to lower bound the last expectation in~\eqnref{lower_bound1}. Condition on
		$(\ytar_u,\ytar_v)=(y,y')$. Under the CSBM, $\xtar_u$ and $\xtar_v$ are
		conditionally independent of $\atar_{uv}$ given $(\ytar_u,\ytar_v)$, and are
		conditionally independent of each other. Hence
		\[
		\begin{aligned}
		&\mathbb{E}\!\left[
			\{f(\xtar_u)^\top B_H f(\xtar_v)\}^2
			\mid \ytar_u=y,\ytar_v=y',\atar_{uv}=1
		\right]  \\
		&\qquad =
		\operatorname{tr}\!\left(
			B_H^\top
			\mathbb{E}[f(\xtar_u)f(\xtar_u)^\top\mid \ytar_u=y]
			B_H
			\mathbb{E}[f(\xtar_v)f(\xtar_v)^\top\mid \ytar_v=y']
		\right)  \\
		&\qquad \ge
		\nu^2\norm{B_H}_F^2 .
		\end{aligned}
		\]
		Since $B_H$ is defined entrywise by $(B_H)_{ij}=\qsrc(i,j)H_{ij}$ and
		$\qsrc(i,j)\ge q_{\min}^{(0)}$ for all $i,j$,
		\[
			\norm{B_H}_F^2
			=
			\sum_{i,j}\qsrc(i,j)^2 H_{ij}^2
			\ge
			(q_{\min}^{(0)})^2\norm{H}_F^2
			\ge
			c(q_{\min}^{(0)})^2\norm{h}_2^2,
		\]
		where $c>0$ is a universal constant. Therefore, for every label pair
		$(y,y')$ with positive probability under
		$\ptar(\ytar_u,\ytar_v\mid \atar_{uv}=1)$,
		\[
		\mathbb{E}\!\left[
			\{f(\xtar_u)^\top B_H f(\xtar_v)\}^2
			\mid \ytar_u=y,\ytar_v=y',\atar_{uv}=1
		\right]
		\ge
		c\nu^2(q_{\min}^{(0)})^2\norm{h}_2^2 .
		\]
		Averaging this inequality over the conditional distribution of
		$(\ytar_u,\ytar_v)$ given $\atar_{uv}=1$ gives
		\[
		\begin{aligned}
		&\mathbb{E}\!\left[
			\{f(\xtar_u)^\top B_H f(\xtar_v)\}^2
			\mid \atar_{uv}=1
		\right] \\
		& =
		\sum_{y,y'}
		\ptar(\ytar_u=y,\ytar_v=y'\mid \atar_{uv}=1)\\
		&\qquad\qquad\times
		\mathbb{E}\!\left[
			\{f(\xtar_u)^\top B_H f(\xtar_v)\}^2
			\mid \ytar_u=y,\ytar_v=y',\atar_{uv}=1
		\right] \\
		& \ge
		c\nu^2(q_{\min}^{(0)})^2\norm{h}_2^2
		\sum_{y,y'}\ptar(\ytar_u=y,\ytar_v=y'\mid \atar_{uv}=1) \\
		& =
		c\nu^2(q_{\min}^{(0)})^2\norm{h}_2^2 .
		\end{aligned}
		\]
		Combining with~\eqnref{lower_bound1}, we obtain
		\begin{equation}\label{eqn:lower_bound_2}
			h^\top\{-\nabla^2_{\vech(W)}\lossf(\Wf)\}h
		\ge
		\frac{c\nu^2(q_{\min}^{(0)})^2}{S_{f,\max}^2}\norm{h}_2^2 .
		\end{equation}
		To simplify the bound, we further control $S_{f,\max}$. Since $\Wf\in\Wcal$,
		\[
			\sum_{y,y'}\psrc(y,y'\mid a_{uv}=1)(\Wf)_{yy'}=1,
			\qquad \Wf\ge 0.
		\]
		Since $\psrc(y,y'\mid a_{uv}=1)
			=
			\frac{\qsrc(y,y')\psrc(y)\psrc(y')}{\pi^{(0)}}$ under the CSBM,
		we obtain, for every $(y,y')$,
		\[
			\qsrc(y,y')(\Wf)_{yy'}
			\le
			\frac{\pi^{(0)}}{\psrc(y)\psrc(y')}
			\le
			\frac{\pi^{(0)}}{\pmin^2}.
		\]
		Because $f(x_u),f(x_v)\in\Delta^{L-1}$, this implies
		\[
			\Sf(\Wf;x_u,x_v)
			=
			\sum_{y,y'} f_y(x_u)f_{y'}(x_v)
			\qsrc(y,y')(\Wf)_{yy'}
			\le
			\frac{\pi^{(0)}}{\pmin^2}.
		\]
		Hence $S_{f,\max}\le \pi^{(0)}/\pmin^2$. Substituting this into~\eqnref{lower_bound_2} yields
		\[
		h^\top\{-\nabla^2_{\vech(W)}\lossf(\Wf)\}h
		\ge
		c\nu^2
		\left(\frac{q_{\min}^{(0)}}{\pi^{(0)}}\right)^2
		\pmin^4
		\norm{h}_2^2 .
		\]
		Since this holds for any $h$, the lower bound in
		\eqref{eqn:lamminf_bound} follows.

\section{Proof of lemmas}\label{app:proof_lemmas}

\subsection{Proof of~\lemref{concen_random_bounded_functions}}\label{app:proof_concen}

Let $o_u=(y_u,x_u)$ denote the label and feature of node $u$,
and write $q_{uv}=q(y_u,y_v)$.
Under the CSBM, $a_{uv}$ is conditionally independent of $(x_u,x_v)$ given
$(y_u,y_v)$ and follows $a_{uv}\mid y_{u},y_v\sim\mathrm{Ber}(q_{uv})$, so by the tower property,
$
P(H)
= \mathbb{E}\!\left[a_{uv}H(x_u,x_v)\right]
= \mathbb{E}\!\left[
    H(x_u,x_v)
    \mathbb{E}\!\left[a_{uv}\mid o_u,o_v\right]
\right]
= \mathbb{E}\!\left[q_{uv}H(x_u,x_v)\right].
$
We then have the decomposition
\begin{align*}
P_n(H)-P(H)
&= \underbrace{\frac{1}{N}\sum_{u<v}\bigl\{q_{uv}H(x_u,x_v)-\mathbb{E}[q_{uv}H(x_u,x_v)]\bigr\}}_{=:T_1}
+ \underbrace{\frac{1}{N}\sum_{u<v}(a_{uv}-q_{uv})H(x_u,x_v)}_{=:T_2}.
\end{align*}
The term $T_1$ is an ordinary U-statistic of order $2$ in the node variables
$o_1,\ldots,o_n$ with kernel $h(o_u,o_v)= q_{uv}H(x_u,x_v)$,
whereas $T_2$ is a sum of conditionally independent Bernoulli fluctuations
given the nodes.
Our strategy is to derive concentration bounds for each term.

\paragraph{Bound on $T_1$.}
For the kernel $h(o_u,o_v)=q(y_u,y_v)H(x_u,x_v)$, define
\[
    U_n=\sum_{u<v} h(o_u,o_v).
\]
Since $H$ is symmetric and $q(y_u,y_v)=q(y_v,y_u)$, the kernel $h$ is also symmetric, i.e.,
$h(o_u,o_v)=h(o_v,o_u)$.
Hoeffding's decomposition for the U-statistic $U_n$~\citep{lee2019u} then gives
\begin{align*}
    U_n-\mathbb E[U_n]
    &=
    \underbrace{
    \sum_{u<v}
    \Bigl(
        h(o_u,o_v)
        -
        \mathbb E_{o_u}\!\left[h(o_u,o_v)\right]
        -
        \mathbb E_{o_v}\!\left[h(o_u,o_v)\right]
        +
        \mathbb E_{o_u,o_v}\!\left[h(o_u,o_v)\right]
    \Bigr)
    }_{=:T_3}\\
    &\quad
    +
    \underbrace{
    (n-1)\sum_{u=1}^n
    \Bigl(
        \mathbb E_{o_v}\!\left[h(o_u,o_v)\right]
        -
        \mathbb E_{o_u,o_v}\!\left[h(o_u,o_v)\right]
    \Bigr)
    }_{=:T_4},
\end{align*}
where $\mathbb E_{o_v}[\cdot]$ denotes expectation over an independent copy
$o_v$ with $o_u$ fixed, $\mathbb E_{o_u}[\cdot]$ denotes expectation over an
independent copy $o_u$ with $o_v$ fixed, and $\mathbb E_{o_u,o_v}[\cdot]$
denotes expectation over two independent copies $o_u,o_v$.

The term $T_3$ is a canonical matrix-valued U-statistic of order $2$. Writing
\[
    g(o_u,o_v)
    =
    h(o_u,o_v)
    -
    \mathbb E_{o_u}\!\left[h(o_u,o_v)\right]
    -
    \mathbb E_{o_v}\!\left[h(o_u,o_v)\right]
    +
    \mathbb E_{o_u,o_v}\!\left[h(o_u,o_v)\right],
\]
we have
$
    T_3=\sum_{u<v}g(o_u,o_v).
$
Since
$
\|h(o_u,o_v)\|
    =
    q(y_u,y_v)\|H(x_u,x_v)\|
    \le Mq_{\max}
$,
the triangle inequality gives $\|g(o_u,o_v)\|\le 4Mq_{\max}$ almost surely.

We now apply the matrix-valued concentration inequality for canonical U-statistics
\citep[Equation~(14), Theorem~4.1, and the subsequent inequalities]
{minsker2019moment}. In particular, for every $q\ge 1$ and $t\ge 2$, there exists a
universal constant $c>0$ such that
\begin{align}
    \mathbb P
    \Biggl\{
        \|T_3\|
        \ge
        c\left(
            \mathbb E\|T_3\|
            +
            A\sqrt t
            +
            Bt
            +
            Ct^{3/2}
            +
            Dt^2
        \right)
    \Biggr\}
    \le e^{-t},
    \label{eqn:T3-minsker-wei}
\end{align}
where
\begin{align*}
    A
    &=
    2\log(de)
    \left(
        \sum_u
        \mathbb E_{o_u}
        \left\|
            \sum_{v:v>u}
            \mathbb E_{o_v}\!\left[g(o_u,o_v)^2\right]
        \right\|
        +
        \left\|
            \sum_{u<v}
            \mathbb E_{o_u,o_v}\!\left[g(o_u,o_v)^2\right]
        \right\|
    \right)^{1/2},\\
    B
    &=
    2
    \left\|
        \sum_{u<v}
        \mathbb E_{o_u,o_v}\!\left[g(o_u,o_v)^2\right]
    \right\|^{1/2},\\
    C
    &=
    2\sqrt{1+\frac{\log d}{q}}
    \left(
        \sum_u
        \mathbb E_{o_u}
        \left\|
            \sum_{v:v>u}
            \mathbb E_{o_v}\!\left[g(o_u,o_v)^2\right]
        \right\|^q
    \right)^{1/(2q)},\\
    D
    &=
    2
    \left(
        \sum_{u<v}
        \mathbb E_{o_u,o_v}
        \left\|g(o_u,o_v)^2\right\|^q
    \right)^{1/(2q)}
    \\
    &\quad
    +
    \left(1+\frac{\log d}{q}\right)
    \left(
        \sum_u
        \mathbb E_{o_u,o_v}
        \max_{v:v>u}
        \left\|g(o_u,o_v)^2\right\|^q
    \right)^{1/(2q)}.
\end{align*}

We bound these four quantities individually. By the submultiplicativity of
the operator norm, we have
$
    \left\|g(o_u,o_v)^2\right\|
    \le
    16M^2q_{\max}^2
$
almost surely. Hence Jensen's inequality and the triangle inequality imply
\[
    A
    \le
    2\log(de)\left(16n(n-1)M^2q_{\max}^2\right)^{1/2}
    \le
    8Mq_{\max}\log(3d)n,
\]
and
\[
    B
    \le
    2\left(8n^2M^2q_{\max}^2\right)^{1/2}
    \le
    2\sqrt 8Mq_{\max}n.
\]
Next, since the function $\|\cdot\|^q$ is convex for $q\ge 1$, Minkowski's
inequality and Jensen's inequality yield
\begin{align*}
    \sum_u
    \mathbb E_{o_u}
    \left\|
        \sum_{v:v>u}
        \mathbb E_{o_v}\!\left[g(o_u,o_v)^2\right]
    \right\|^q
    &\le
    \sum_u
    (n-u)^{q-1}
    \sum_{v:v>u}
    \mathbb E_{o_u}
    \left\|
        \mathbb E_{o_v}\!\left[g(o_u,o_v)^2\right]
    \right\|^q\\
    &\le
    \sum_u
    (n-u)^{q-1}
    \sum_{v:v>u}
    \mathbb E_{o_u,o_v}
    \left\|g(o_u,o_v)^2\right\|^q\\
    &\le
    16^q n^{q+1}M^{2q}q_{\max}^{2q}.
\end{align*}
Using this bound, $C$ can be bounded as
\[
    C
    \le
    8Mq_{\max}
    \sqrt{1+\frac{\log d}{q}}
    n^{1/2+1/(2q)}.
\]
Since this holds for every $q\ge 1$, taking $q\to\infty$ gives
\[
    C\le 8Mq_{\max}\sqrt n.
\]
Finally, $D$ can be bounded as
\begin{align*}
    D
    &\le
    2
    \left(
        \frac{n(n-1)}{2}16^qM^{2q}q_{\max}^{2q}
    \right)^{1/(2q)}
    +
    \left(1+\frac{\log d}{q}\right)
    \left(
        16^qM^{2q}q_{\max}^{2q}n
    \right)^{1/(2q)}\\
    &\le
    8Mq_{\max} n^{1/q}
    +
    4Mq_{\max}
    \left(1+\frac{\log d}{q}\right)
    n^{1/(2q)}.
\end{align*}
Since this also holds for every $q\ge 1$, letting $q\to\infty$ gives
\[
    D\le 12Mq_{\max}.
\]
Combining the bounds for $A,B,C,D$ and plugging them into
\eqref{eqn:T3-minsker-wei} yields
\begin{align}
    \mathbb P
    \Biggl\{
        \|T_3\|
        \ge
        c'
        \Bigl[
            \mathbb E\|T_3\|
            +
            Mq_{\max}\log(3d)n\sqrt t
            +
            Mq_{\max}nt
            +
            Mq_{\max}\sqrt nt^{3/2}
            +
            Mq_{\max}t^2
        \Bigr]
    \Biggr\}
    \le e^{-t}.
    \label{eqn:T3-tail-before-expectation}
\end{align}

It remains to bound $\mathbb E\|T_3\|$. By
\citet[Equation~(12)]{minsker2019moment}, we have
\begin{align*}
    \mathbb E\|T_3\|
    &\le
    c''\log d
    \Biggl[
        \left(
            \sum_u
            \mathbb E_{o_u}
            \left\|
                \sum_{v:v>u}
                \mathbb E_{o_v}
                \left[g(o_u,o_v)^2\right]
            \right\|
        \right)^{1/2}\\
    &\qquad
        +
        \left\|
            \sum_{u<v}
            \mathbb E_{o_u,o_v}
            \left[g(o_u,o_v)^2\right]
        \right\|^{1/2}
        +
        \sqrt{\log d}
        \left(
            \mathbb E_{o_u,o_v}
            \max_u
            \left\|
                \sum_{v:v>u}g(o_u,o_v)^2
            \right\|
        \right)^{1/2}
    \Biggr].
\end{align*}
Using Jensen's inequality and the triangle inequality, and using
$\|g(o_u,o_v)^2\|\le 16M^2q_{\max}^2$, we can bound the right-hand side
similarly to the term $A$, to get
\begin{align*}
    \mathbb E\|T_3\|
    &\le
    c''\log d
    \left(
        2\sqrt{8n(n-1)M^2q_{\max}^2}
        +
        \sqrt{\log d}\sqrt{16(n-1)M^2q_{\max}^2}
    \right)\\
    &\le
    c''Mq_{\max}
    \left(
        \log d\cdot n
        +
        (\log d)^{3/2}\sqrt n
    \right).
\end{align*}
Plugging this bound into \eqref{eqn:T3-tail-before-expectation} and simplifying,
we obtain
\begin{align}
    \mathbb P
    \Biggl\{
        \|T_3\|
        \ge
        c'''Mq_{\max}
        \Bigl[
            \log(3d)n(1+\sqrt t)
            +
            nt
            +
            \sqrt n\{(\log d)^{3/2}+t^{3/2}\}
            +
            t^2
        \Bigr]
    \Biggr\}
    \le e^{-t}.
    \label{eqn:T3-final-tail-t}
\end{align}
Setting $t=\log(4/\delta)$ gives $e^{-t}=\delta/4$. Moreover, if
$n\ge \max\{\log(3d),\log(4/\delta)\}$, then
$
    \sqrt n(\log d)^{3/2}
    \le
    c n\log(3d),
    \sqrt nt^{3/2}
    \le
    c nt,
    t^2\le nt
$.
Therefore, \eqref{eqn:T3-final-tail-t} implies
\[
    \mathbb P
    \left\{
        \|T_3\|
        \ge
        c_1Mq_{\max}
        \left[
            \log(3d)n
            \left(1+\sqrt{\log(4/\delta)}\right)
            +
            n\log(4/\delta)
        \right]
    \right\}
    \le
    \frac{\delta}{4}.
\]

Turning to $T_4$, define
\[
    \bar h(o_u)
    :=
    \mathbb E_{o_v}\!\left[h(o_u,o_v)\right]
    -
    \mathbb E_{o_u,o_v}\!\left[h(o_u,o_v)\right].
\]
Then $T_4=(n-1)\sum_{u=1}^n \bar h(o_u)$.
The matrices $\bar h(o_1),\ldots,\bar h(o_n)$ are independent, mean-zero,
self-adjoint random matrices. We first bound their operator norm.
Recalling
the definitions of $d_y$ and $\pi$,
we have
\[
    \left\|
    \mathbb E_{o_v}\!\left[h(o_u,o_v)\right]
    \right\|
    \le
    M d_{y_u},\text{ and }
    \left\|
    \mathbb E_{o_u,o_v}\!\left[h(o_u,o_v)\right]
    \right\|
    \le
    M\pi.
\]
Hence we have
$
    \|\bar h(o_u)\|
    \le
    M(d_{y_u}+\pi)
    \le
    2Mq_{\max}
$
almost surely.
Additionally, by definition of $\Delta$, we have
\begin{align*}
    \nu
    :=
    \left\|
        \sum_{u=1}^n
        \mathbb E\!\left[\bar h(o_u)^2\right]
    \right\|
    \le
    \sum_{u=1}^n
    \mathbb E\!\left[\|\bar h(o_u)\|^2\right]
    \le
    2M^2
    \sum_{u=1}^n
    \mathbb E\!\left[d_{y_u}^2+\pi^2\right]
    \le
    4M^2 n \Delta^2,
\end{align*}
where the last step uses
$\Delta^2=\mathbb E[d_{y_u}^2]$ and
$\pi=\mathbb E[d_{y_u}]\le \Delta$.

By the matrix Bernstein inequality~\citep[Theorem~6.1.1]{tropp2015introduction}, it follows that for all $t\ge0$,
\[
    \mathbb P
    \left\{
        \left\|
            \sum_{u=1}^n \bar h(o_u)
        \right\|
        \ge t
    \right\}
    \le
    2d\exp\left(
        -\frac{t^2/2}{\nu+2Mq_{\max}t/3}
    \right).
\]
Taking
\[
    t
    =
    4M\Delta\sqrt{n\log(8d/\delta)}
    +
    \frac{8Mq_{\max}}{3}\log(8d/\delta),
\]
and using $\nu\le 4M^2n\Delta^2$, we obtain
\[
    \mathbb P
    \left\{
        \left\|
            \sum_{u=1}^n \bar h(o_u)
        \right\|
        \ge
        4M\Delta\sqrt{n\log(8d/\delta)}
        +
        \frac{8Mq_{\max}}{3}\log(8d/\delta)
    \right\}
    \le
    \frac{\delta}{4}.
\]
Since $T_4=(n-1)\sum_{u=1}^n\bar h(o_u)$ and $n-1\le n$, this implies
\[
    \mathbb P
    \left\{
        \|T_4\|
        \ge
        4M\Delta n^{3/2}\sqrt{\log(8d/\delta)}
        +
        \frac{8Mq_{\max}n}{3}\log(8d/\delta)
    \right\}
    \le
    \frac{\delta}{4}.
\]

Combining this bound with the bound for $T_3$, we obtain, by a union bound,
that with probability at least $1-\delta/2$,
\begin{align*}
    \|T_3+T_4\|
    &\le
    c_1Mq_{\max}
    \left[
        \log(3d)n
        \left(1+\sqrt{\log(4/\delta)}\right)
        +
        n\log(4/\delta)
    \right] \\
    &\quad
    +
    4M\Delta n^{3/2}\sqrt{\log(8d/\delta)}
    +
    \frac{8Mq_{\max}n}{3}\log(8d/\delta).
\end{align*}
Since $\log(4/\delta)\le \log(8d/\delta)$ and
$n\ge\max\{\log(3d),\log(4/\delta)\}$, it follows that
\[
    \|T_3+T_4\|
    \le
    c M
    \left[
        \Delta n^{3/2}\sqrt{\log(8d/\delta)}
        +
        q_{\max}n\log(3d)\log(8d/\delta)
    \right],
\]
with probability at least $1-\delta/2$.

Finally, since
\[
    T_1=\frac1N(U_n-\mathbb E[U_n])
    =
    \frac1N(T_3+T_4),
\]
and $N\ge n^2/4$ for $n\ge2$, we obtain
\begin{align}
    \norm{T_1}
    =
    \left\|
        \frac1N(U_n-\mathbb E[U_n])
    \right\|
    \le
    c M
    \left[
        \Delta\sqrt{\frac{\log(8d/\delta)}{n}}
        +
        q_{\max}
        \frac{\log(3d)\log(8d/\delta)}{n}
    \right],
    \label{eqn:T1_bound}
\end{align}
with probability at least $1-\delta/2$.

\paragraph{Bound on $T_2$.}
Let
\[
    R_n
    :=
    \sum_{u<v}(a_{uv}-q_{uv})H(x_u,x_v),
\]
so that $T_2=N^{-1}R_n$. Conditional on
$\mathcal F_o:=\sigma(o_1,\ldots,o_n)$,
the $\sigma$-algebra generated by the
node-level variables,
the summands
$(a_{uv}-q_{uv})H(x_u,x_v)$ are independent, mean-zero, self-adjoint random
matrices. Moreover,
$
    \|(a_{uv}-q_{uv})H(x_u,x_v)\|\le M
$
almost surely. By the matrix Bernstein inequality
\citep[Theorem~6.1.1]{tropp2015introduction}, conditionally on
$\mathcal F_o$, for all $t\ge0$,
\[
    \mathbb P
    \left(
        \|R_n\|\ge t
        \,\middle|\,
        \mathcal F_o
    \right)
    \le
    2d\exp\left(
        -\frac{t^2/2}{\widetilde \nu+Mt/3}
    \right),
\]
where
    \[\widetilde \nu=\left\|
        \sum_{u<v}
        \mathbb E\!\left[
            \{(a_{uv}-q_{uv})H(x_u,x_v)\}^2
            \mid \mathcal F_o
        \right]
    \right\|.
\]
Since $a_{uv}\mid\mathcal F_o\sim\mathrm{Ber}(q_{uv})$, we have
$
    \mathbb E[(a_{uv}-q_{uv})^2\mid\mathcal F_o]
    =
    q_{uv}(1-q_{uv}).
$
Thus, defining
\[
    \bar q_n:=\frac1N\sum_{u<v}q_{uv},
\]
we have
\begin{align*}
    \widetilde \nu
    \le
    \left\|
        \sum_{u<v}
        q_{uv}(1-q_{uv})H(x_u,x_v)^2
    \right\|\le
    M^2\sum_{u<v}q_{uv}
    =
    M^2N\bar q_n.
\end{align*}
Therefore, conditionally on $\mathcal F_o$, for any event on which
$\bar q_n\le 2\pi$, we have $\widetilde\nu\le 2M^2N\pi$.
On this event, taking
\[
    t
    =
    c_1M
    \left[
        \sqrt{N\pi\log(8d/\delta)}
        +
        \log(8d/\delta)
    \right],
\]
with a sufficiently large universal constant $c_1>0$ gives
\[
    \mathbb P
    \left(
        \|R_n\|
        \ge
        c_1M
        \left[
            \sqrt{N\pi\log(8d/\delta)}
            +
            \log(8d/\delta)
        \right]
        \,\middle|\,
        \mathcal F_o
    \right)
    \le
    \frac{\delta}{4},
\]
on the event $\{\bar q_n\le 2\pi\}$.

It remains to show that this event holds with high probability. To do so, we
apply the scalar Bernstein inequality for bounded U-statistics
\citep{pitcan2017note} to the kernel
$k(o_u,o_v):=q(y_u,y_v)$. Then $0\le k(o_u,o_v)\le q_{\max}$,
$\mathbb E[k(o_u,o_v)]=\pi$, and
\[
    \operatorname{Var}(k(o_u,o_v))
    \le
    \mathbb E[k(o_u,o_v)^2]
    \le
    q_{\max}\pi,
\]
where the last inequality follows from $k^2\le q_{\max}k$. Hence there exists a
universal constant $c_0>0$ such that, with probability at least $1-\delta/4$,
\[
    |\bar q_n-\pi|
    \le
    c_0
    \left[
        \sqrt{\frac{q_{\max}\pi\log(8/\delta)}{n}}
        +
        q_{\max}\frac{\log(8/\delta)}{n}
    \right].
\]
Since $\log(8/\delta)\le \log(16d/\delta)$, the condition
in~\eqref{eqn:rate_condition_appE} implies
$q_{\max}\log(8/\delta)/n\le c\pi$ and
$\sqrt{q_{\max}\pi\log(8/\delta)/n}\le \sqrt c\pi$. Therefore,
$|\bar q_n-\pi|\le c_0(\sqrt c+c)\pi$. Taking the universal constant $c>0$
in~\eqref{eqn:rate_condition_appE} sufficiently small so that
$c_0(\sqrt c+c)\le 1$, we obtain $|\bar q_n-\pi|\le \pi$.

Therefore, we have
$
    \mathbb P\{\bar q_n\le 2\pi\}\ge 1-\frac{\delta}{4}.
$
From the conditional matrix Bernstein bound derived above, on the event
$\{\bar q_n\le 2\pi\}$ we have
\[
    \mathbb P\left(
        \|R_n\|
        \ge
        c_1M
        \left[
            \sqrt{N\pi\log(8d/\delta)}
            +
            \log(8d/\delta)
        \right]
        \mid
        \mathcal F_o
    \right)
    \le
    \frac{\delta}{4}.
\]
Since the event $\{\bar q_n\le 2\pi\}$ is $\mathcal F_o$-measurable, the
tower property gives
\begin{align*}
    &\mathbb P
    \left\{
        \|R_n\|
        \ge
        c_1M
        \left[
            \sqrt{N\pi\log(8d/\delta)}
            +
            \log(8d/\delta)
        \right]
    \right\} \\
    &\quad =
    \mathbb E\Biggl[
        \mathbb P\Biggl(
            \|R_n\|
            \ge
            c_1M
            \left[
                \sqrt{N\pi\log(8d/\delta)}
                +
                \log(8d/\delta)
            \right]
            \mid
            \mathcal F_o
        \Biggr)
    \Biggr] \\
    &\quad \le
    \mathbb E\Biggl[
        \mathbf{1}\{\bar q_n\le 2\pi\}
        \mathbb P\Biggl(
            \|R_n\|
            \ge
            c_1M
            \left[
                \sqrt{N\pi\log(8d/\delta)}
                +
                \log(8d/\delta)
            \right]
            \mid
            \mathcal F_o
        \Biggr)
    \Biggr]
    +
    \mathbb P\{\bar q_n>2\pi\} \\
    &\quad \le
    \frac{\delta}{4}+\frac{\delta}{4}
    =
    \frac{\delta}{2}.
\end{align*}
Since $T_2=N^{-1}R_n$, it follows that
\[
    \mathbb P
    \left\{
        \|T_2\|
        \ge
        c_1M
        \left[
            \sqrt{\frac{\pi\log(8d/\delta)}{N}}
            +
            \frac{\log(8d/\delta)}{N}
        \right]
    \right\}
    \le
    \frac{\delta}{2},
\]
and so
\begin{align}
    \norm{T_2}
    \le
    c M
    \left[
        \sqrt{\frac{\pi\log(8d/\delta)}{N}}
        +
        \frac{\log(8d/\delta)}{N}
    \right],
    \label{eqn:T2_bound}
\end{align}
with probability at least $1-\delta/2$.

\paragraph{Putting everything together.}
Finally, combining \eqref{eqn:T1_bound} and \eqref{eqn:T2_bound} by a union bound,
we obtain that, with probability at least $1-\delta$,
\begin{align*}
    \norm{P_n(H)-P(H)}
    &\le
    c M
    \Bigg[
        \Delta\sqrt{\frac{\log(8d/\delta)}{n}}
        +
        q_{\max}
        \frac{\log(3d)\log(8d/\delta)}{n}\\
    &\hspace{4em}
        +
        \sqrt{\frac{\pi\log(8d/\delta)}{N}}
        +
        \frac{\log(8d/\delta)}{N}
    \Bigg].
\end{align*}
Using $\log(8d/\delta)\le \log(16d/\delta)$, the desired bound follows.

\subsection{Proof of~\lemref{plsa_hessian_concentration}}

	Recall that
	\[
	H(\wf)
	=
	\frac{1}{\binom{\ntar}{2}}
	\sum_{u<v}
	\atar_{uv}
	\frac{\Psi_{uv}\Psi_{uv}^{\top}}
	{\Sf^2(\Wf;\xtar_u,\xtar_v)}, \text{ and }
	-\nabla^2\loss(\wf)
	=
	\mathbb E\!\left[
	\atar_{uv}
	\frac{\Psi_{uv}\Psi_{uv}^{\top}}
	{\Sf^2(\Wf;\xtar_u,\xtar_v)}
	\right].
	\]
	We apply~\lemref{concen_random_bounded_functions} to the matrix-valued kernel
	\[
	G(x_u,x_v)
	\defn
	\frac{\Psi_{uv}\Psi_{uv}^{\top}}
	{\Sf^2(\Wf;x_u,x_v)},
	\]
	on the target edge support, and set it to zero off this support. This does not
	change the edge-weighted U-statistic because the kernel is multiplied by
	$\atar_{uv}$.

	We first verify symmetry. Write
	$\Psi_{uv}
		=
		D_L^\top\!\left(q_{\mathrm{vec}}^{(0)}\odot Z_{uv}\right)$, where
		$Z_{uv}=\vect(f(x_u)f(x_v)^\top)$.
	Equivalently, if
	\[
		B(x_u,x_v)
		=
		\Qsrc\odot f(x_u)f(x_v)^\top,
	\]
	then $\Psi_{uv}=D_L^\top\vect(B(x_u,x_v))$. Since $\Qsrc$ is symmetric,
	\[
		B(x_v,x_u)=B(x_u,x_v)^\top.
	\]
	By~\lemref{duplication_matrix_basic}, we have
	$
		D_L^\top\vect(B(x_u,x_v))
		=
		D_L^\top\vect(B(x_v,x_u)).
	$
	Thus $\Psi_{uv}$ is invariant under swapping $x_u$ and $x_v$, and therefore
	$G(x_u,x_v)=G(x_v,x_u)$.

	Next, we verify boundedness. Since $f(x)\in\Delta^{L-1}$,
	\[
		\norm{Z_{uv}}_2
		=
		\norm{\vect(f(x_u)f(x_v)^\top)}_2
		=
		\norm{f(x_u)}_2\norm{f(x_v)}_2
		\le 1.
	\]
	Hence
	\[
		\norm{q_{\mathrm{vec}}^{(0)}\odot Z_{uv}}_2
		\le
		q_{\max}^{(0)}.
	\]
	Using~\lemref{duplication_matrix_basic}, we get
	\[
		\norm{\Psi_{uv}}_2
		\le
		\norm{D_L^\top}
		\norm{q_{\mathrm{vec}}^{(0)}\odot Z_{uv}}_2
		\le
		\sqrt2q_{\max}^{(0)}.
	\]
	By Assumption~\ref{assump:plsa_lower_bound},
	$\Sf(\Wf;x_u,x_v)\ge \taumin\pi^{(0)}$ on the target edge support. Therefore,
	on this support,
	\[
		\norm{G(x_u,x_v)}
		\le
		\frac{\norm{\Psi_{uv}}_2^2}{\Sf^2(\Wf;x_u,x_v)}
		\le
		\frac{2(q_{\max}^{(0)})^2}{\taumin^2(\pi^{(0)})^2}.
	\]
	Thus $G$ satisfies the symmetry and boundedness assumptions of
	\lemref{concen_random_bounded_functions}. Applying the lemma with
	$d=L(L+1)/2\le L^2$ gives
	\[
	\norm{H(\wf)-(-\nabla^2\loss(\wf))}
	\le
	c_0
	\frac{(q_{\max}^{(0)})^2}{\taumin^2(\pi^{(0)})^2}
	\mathcal E(\delta).
	\]
	This proves the lemma.

\subsection{Proof of~\lemref{plsa_gradient_concentration}}
		Recall that
		\[
		\nabla\lossh(\wf)
		=
		\frac{1}{\binom{\ntar}{2}}
		\sum_{u<v}
		\atar_{uv}
		\frac{\Psi_{uv}}
		{\Sf(\Wf;\xtar_u,\xtar_v)}, \text{ and }
		\nabla\loss(\wf)
		=
		\mathbb E\!\left[
		\atar_{uv}
		\frac{\Psi_{uv}}
		{\Sf(\Wf;\xtar_u,\xtar_v)}
		\right].
		\]
		We apply the vector-valued version of
		\lemref{concen_random_bounded_functions} to the kernel
		\[
		G(x_u,x_v)
		\defn
		\frac{\Psi_{uv}}{\Sf(\Wf;x_u,x_v)}
		\]
		on the target edge support, and set it to zero off this support. This does not
		change the edge-weighted U-statistic because the kernel is multiplied by
		$\atar_{uv}$.

		We first verify symmetry. Write $\Psi_{uv}
			=
			D_L^\top\!\left(q_{\mathrm{vec}}^{(0)}\odot Z_{uv}\right),$ where
			$
			Z_{uv}=\vect(f(x_u)f(x_v)^\top).$
		Equivalently, if
		\[
			B(x_u,x_v)
			:=
			\Qsrc\odot f(x_u)f(x_v)^\top,
		\]
		then $\Psi_{uv}=D_L^\top\vect(B(x_u,x_v))$. Since $\Qsrc$ is symmetric,
		\[
			B(x_v,x_u)=B(x_u,x_v)^\top.
		\]
		By~\lemref{duplication_matrix_basic},
		\[
			D_L^\top\vect(B(x_u,x_v))
			=
			D_L^\top\vect(B(x_v,x_u)).
		\]
		Thus $\Psi_{uv}$ is invariant under swapping $x_u$ and $x_v$. Since
		$\Sf(\Wf;x_u,x_v)=\Sf(\Wf;x_v,x_u)$ as well, the kernel $G$ is symmetric.

		Next, we verify boundedness. Since $f(x)\in\Delta^{L-1}$,
		\[
			\norm{Z_{uv}}_2
			=
			\norm{\vect(f(x_u)f(x_v)^\top)}_2
			=
			\norm{f(x_u)}_2\norm{f(x_v)}_2
			\le 1.
		\]
		Hence
		\[
			\norm{q_{\mathrm{vec}}^{(0)}\odot Z_{uv}}_2
			\le
			q_{\max}^{(0)}.
		\]
		Using~\lemref{duplication_matrix_basic}, we get
		\[
			\norm{\Psi_{uv}}_2
			\le
			\norm{D_L^\top}
			\norm{q_{\mathrm{vec}}^{(0)}\odot Z_{uv}}_2
			\le
			\sqrt2q_{\max}^{(0)}.
		\]
		By Assumption~\ref{assump:plsa_lower_bound},
		$\Sf(\Wf;x_u,x_v)\ge \taumin\pi^{(0)}$ on the target edge support. Therefore,
		on this support,
		\[
			\norm{G(x_u,x_v)}_2
			\le
			\frac{\sqrt2q_{\max}^{(0)}}{\taumin\pi^{(0)}}.
		\]
		Thus $G$ satisfies the symmetry and boundedness assumptions required by the
		vector-valued version of~\lemref{concen_random_bounded_functions}. Applying
		that bound with dimension at most $L^2$ gives
		\[
		\norm{\nabla\lossh(\wf)-\nabla\loss(\wf)}_2
		\le
		c_1
		\frac{q_{\max}^{(0)}}{\taumin\pi^{(0)}}
		\mathcal E(\delta).
		\]
		This proves the lemma.

\subsection{Proof of~\lemref{diff_rank_one_vec}}\label{app:proof_diff_rank_one}

	Expanding the $\ell_1$ norm entrywise, we have
	\begin{align*}
	\norm{\vect(w_1 w_2^\top) - \vect(w_1'w_2'{}^\top)}_1
	&=
	\sum_{i,j}
	\bigl|(w_1)_i (w_2)_j - (w_1')_i (w_2')_j\bigr|.
	\end{align*}
	Adding and subtracting $(w_1)_i (w_2')_j$ inside the absolute value and applying
	the triangle inequality,
	\begin{align*}
	&\sum_{i,j}
	\bigl|
	(w_1)_i (w_2)_j
	-
	(w_1)_i (w_2')_j
	+
	(w_1)_i (w_2')_j
	-
	(w_1')_i (w_2')_j
	\bigr|\\
	&\quad\le
	\sum_{i,j}
	\left[
	\bigl|(w_1)_i\bigr|\bigl|(w_2)_j - (w_2')_j\bigr|
	+
	\bigl|(w_2')_j\bigr|\bigl|(w_1)_i - (w_1')_i\bigr|
	\right]\\
	&\quad=
	\left(\sum_i\bigl|(w_1)_i\bigr|\right)
	\left(\sum_j\bigl|(w_2)_j-(w_2')_j\bigr|\right)
	+
	\left(\sum_j\bigl|(w_2')_j\bigr|\right)
	\left(\sum_i\bigl|(w_1)_i-(w_1')_i\bigr|\right)\\
	&\quad=
	\norm{w_1}_1\norm{w_2-w_2'}_1
	+
	\norm{w_2'}_1\norm{w_1-w_1'}_1.
	\end{align*}

\subsection{Proof of~\lemref{edge_mis_to_source_mis}}

		By the CSBM, we have
		\[
		p^{(1)}(y_u=y\mid \atar_{uv}=1)
		=
		\frac{p^{(1)}(y)d_y^{(1)}}{\pi^{(1)}}.
		\]
		Moreover, Assumption~\ref{assump:gss} gives
		$p^{(1)}(x\mid y)=p^{(0)}(x\mid y)$. Therefore,
		\begin{align*}
		\mathbb E\!\left[
		\varphi(\xtar_u)
		\,\middle|\,
		\atar_{uv}=1
		\right]
		&=
		\sum_y
		\frac{p^{(1)}(y)d_y^{(1)}}{\pi^{(1)}}
		\mathbb E[\varphi(x)\mid y]\\
		&=
		\sum_y
		\frac{p^{(1)}(y)d_y^{(1)}}{\pi^{(1)}p^{(0)}(y)}
		p^{(0)}(y)
		\mathbb E[\varphi(x)\mid y]\\
		&\le
		\left(
		\max_y
		\frac{p^{(1)}(y)d_y^{(1)}}{\pi^{(1)}p^{(0)}(y)}
		\right)
		\mathbb E_{x\sim p^{(0)}}[\varphi(x)].
		\end{align*}

\subsection{Proof of~\lemref{plsa_calibration_two_scores}}\label{app:proof_plsa_calibration_two_scores}

We start from~\eqref{eqn:plsa_cal_grad_diff_jensen}. Write
$S(x_u,x_v)=\Sf(\Ws;x_u,x_v)$ and $S^\star(x_u,x_v)=\Sfs(\Ws;x_u,x_v)$, and drop the
arguments when they are clear from the expectation. Then
\[
\frac{Z_{uv}}{S}-\frac{Z_{uv}^\star}{S^\star}
=
\frac{Z_{uv}-Z_{uv}^\star}{S}
+
Z_{uv}^\star\frac{S^\star-S}{SS^\star},
\]
so the expectation in~\eqref{eqn:plsa_cal_grad_diff_jensen} is at most $T_1+T_2$, where
\begin{align}
T_1
:=
\mathbb E\!\left[
\frac{\norm{Z_{uv}-Z_{uv}^\star}_2}{S}
\,\middle|\,
\atar_{uv}=1
\right],
\quad
T_2
:=
\mathbb E\!\left[
\norm{Z_{uv}^\star}_2
\frac{|S^\star-S|}
{SS^\star}
\,\middle|\,
\atar_{uv}=1
\right].
\label{eqn:weak_problem_term}
\end{align}
By assumption, $S\ge\taumin\pi^{(0)}$ on the target edge support. By
\lemref{diff_rank_one_vec}, we also have
$\norm{Z_{uv}-Z_{uv}^\star}_2\le\norm{f(\xtar_u)-f^\star(\xtar_u)}_1+\norm{f(\xtar_v)-f^\star(\xtar_v)}_1$.
Since $\xtar_u$ and $\xtar_v$ have the same distribution given $\atar_{uv}=1$, this gives
\[
T_1\le
\frac{2}{\taumin\pi^{(0)}}
\mathbb E\!\left[
\norm{f(\xtar_u)-f^\star(\xtar_u)}_1
\,\middle|\,
\atar_{uv}=1
\right].
\]
Applying~\lemref{edge_mis_to_source_mis} with $\varphi(x)=\norm{f(x)-f^\star(x)}_1$ then gives
\[
T_1\le \frac{2}{\taumin\pi^{(0)}}
\left(\max_{y\in\Ycal}\frac{\ptar(y)d_y^{(1)}}{\pi^{(1)}\psrc(y)}\right)\MC(f).
\]%
To handle $T_2$, we relate expectations over target edges to expectations over
independent pairs of source nodes. Write $z=f(x)$. Taking $W=\Ws$ in the expression for $p_W$
in~\sectionref{plsa} and using $\psrc(y\mid z)=f^\star_y(x)$ gives
\[
p_{\Ws}(z_u,z_v\mid a_{uv}=1)
=
\frac{\psrc(z_u)\psrc(z_v)}{\pi^{(0)}}S^\star(x_u,x_v).
\]
Under~\assumpref{gss}, $\ptar(z_u,z_v\mid a_{uv}=1)=p_{\Ws}(z_u,z_v\mid a_{uv}=1)$. Consequently, for
every nonnegative measurable function $h$ of $(f(x_u),f(x_v))$,
\begin{align}
\mathbb E\!\left[
 h(f(\xtar_u),f(\xtar_v))
 \,\middle|\,
 \atar_{uv}=1
\right]
=
\frac{1}{\pi^{(0)}}
\mathbb E\!\left[
S^\star(\xsrc_u,\xsrc_v)
 h(f(\xsrc_u),f(\xsrc_v))
\right].
\label{eqn:weak_change_measure}
\end{align}
Taking $h=\One{S^\star=0}$ in~\eqref{eqn:weak_change_measure} shows that
$\mathbb P(S^\star=0\mid\atar_{uv}=1)=0$.
So, the ratio in~\eqref{eqn:weak_problem_term} is well defined almost surely, and we set it to
zero on $\{S^\star=0\}$.
Let $A=\{S<\taumin\pi^{(0)}\}$. By assumption, $\ptar(A\mid a_{uv}=1)=0$. Applying~\eqref{eqn:weak_change_measure}
with $h=\mathbf 1_A$ then gives $\mathbb E[S^\star(\xsrc_u,\xsrc_v)\mathbf 1_A]=0$, so
$S(\xsrc_u,\xsrc_v)\ge\taumin\pi^{(0)}$ almost surely on $\{S^\star(\xsrc_u,\xsrc_v)>0\}$. Since $\norm{Z_{uv}^\star}_2\le1$, applying~\eqref{eqn:weak_change_measure} to
$h=\One{S^\star>0}|S^\star-S|/(SS^\star)$ gives
\begin{align}
T_2
\le
\frac{1}{\pi^{(0)}}
\mathbb E\!\left[
\One{S^\star(\xsrc_u,\xsrc_v)>0}
\frac{|S^\star(\xsrc_u,\xsrc_v)-S(\xsrc_u,\xsrc_v)|}{S(\xsrc_u,\xsrc_v)}
\right].
\label{eqn:weak_cancel}
\end{align}
Write $Z(x_u,x_v)=\vect(f(x_u)f(x_v)^\top)$ and
$Z^\star(x_u,x_v)=\vect(f^\star(x_u)f^\star(x_v)^\top)$. Since $\Ws\in\Wcal$, we have
$\sum_{y,y'}\psrc(y)\psrc(y')\qsrc(y,y')\Ws_{yy'}=\pi^{(0)}$. Because all terms are nonnegative,
this gives $\qsrc(y,y')\Ws_{yy'}\le\pi^{(0)}/\pmin^2$ for all $y,y'$. Since
$S^\star-S=\sum_{y,y'}\qsrc(y,y')\Ws_{yy'}\{f^\star_y(x_u)f^\star_{y'}(x_v)-f_y(x_u)f_{y'}(x_v)\}$,
we obtain
\[
|S^\star(\xsrc_u,\xsrc_v)-S(\xsrc_u,\xsrc_v)|
\le
\frac{\pi^{(0)}}{\pmin^2}
\norm{Z^\star(\xsrc_u,\xsrc_v)-Z(\xsrc_u,\xsrc_v)}_1.
\]
Using the lower bound on $S$ in~\eqref{eqn:weak_cancel} and~\lemref{diff_rank_one_vec}, we then obtain
\begin{align*}
T_2
&\le
\frac{1}{\taumin\pi^{(0)}\pmin^2}
\mathbb E\!\left[
\norm{Z^\star(\xsrc_u,\xsrc_v)-Z(\xsrc_u,\xsrc_v)}_1
\right]\\
&\le
\frac{2}{\taumin\pi^{(0)}\pmin^2}
\mathbb E_{x\sim\psrc}\!\left[\norm{f(x)-f^\star(x)}_1\right]\\
&=
\frac{2}{\taumin\pi^{(0)}\pmin^2}\MC(f).
\end{align*}
Substituting the bounds on $T_1$ and $T_2$ into
\eqref{eqn:plsa_cal_grad_diff_jensen} proves the lemma.

		\subsection{Basic properties of the duplication matrix}

		We collect a simple property of the duplication matrix that is used to handle
symmetry under half-vectorization.

		\begin{lemma}\label{lem:duplication_matrix_basic}
			Let $D_L$ be the duplication matrix satisfying $\vect(A)=D_L\vech(A)$ for
			every symmetric $A\in\mathbb S^L$. Then $\norm{D_L^\top}\le \sqrt 2$.
			Moreover, for every $B\in\R^{L\times L}$,
			\[
				D_L^\top \vect(B)
				=
				D_L^\top \vect\!\left(\frac{B+B^\top}{2}\right).
			\]
			Consequently, if $B(x,x')^\top=B(x',x)$, then
			\[
				D_L^\top\vect(B(x,x'))=D_L^\top\vect(B(x',x)).
			\]
			\end{lemma}
			\begin{proof}
				Recall that the duplication matrix $D_L$ maps the half-vectorization of a
				symmetric matrix to its full vectorization, i.e.,
				\[
					\vect(A)=D_L\vech(A),\qquad A\in\mathbb S^L.
				\]
				Each column of $D_L$ corresponds to one upper-triangular coordinate. If the
				coordinate is diagonal, say $(i,i)$, then the corresponding column has a single
				nonzero entry equal to $1$. If the coordinate is off-diagonal, say $(i,j)$ with
				$i<j$, then the corresponding column has two nonzero entries, one at the
				$(i,j)$ position and one at the $(j,i)$ position. Hence the columns of $D_L$
				are mutually orthogonal, and their squared Euclidean norms are either $1$ for
				diagonal coordinates or $2$ for off-diagonal coordinates. Therefore
				\[
					D_L^\top D_L
				\]
				is diagonal with diagonal entries equal to either $1$ or $2$. It follows that
				\[
					\norm{D_L}^2
					=
					\lambda_{\max}(D_L^\top D_L)
					=
					2,
				\]
				and hence $\norm{D_L}=\sqrt2$. Since the operator norm is invariant under
				transpose, $\norm{D_L^\top}=\norm{D_L}=\sqrt2$.

				Next, for any $B\in\R^{L\times L}$, the vector
				$D_L^\top\vect(B)$ collects the diagonal entries of $B$ and, for each
				off-diagonal pair $(i,j)$ with $i<j$, sums the two symmetric entries
				$B_{ij}$ and $B_{ji}$. Concretely, its $(i,i)$ coordinate is $B_{ii}$,
				and its $(i,j)$ coordinate for $i<j$ is $B_{ij}+B_{ji}$. These quantities
				depend only on the symmetric part of $B$. Indeed, replacing $B$ by
				$(B+B^\top)/2$ gives diagonal coordinate
				\[
					\left(\frac{B+B^\top}{2}\right)_{ii}=B_{ii}
				\]
				and off-diagonal coordinate
				\[
					\left(\frac{B+B^\top}{2}\right)_{ij}
					+
					\left(\frac{B+B^\top}{2}\right)_{ji}
					=
					\frac{B_{ij}+B_{ji}}{2}
					+
					\frac{B_{ji}+B_{ij}}{2}
					=
					B_{ij}+B_{ji}.
				\]
				Thus we obtain
				\[
					D_L^\top\vect(B)
					=
					D_L^\top\vect\!\left(\frac{B+B^\top}{2}\right).
				\]

				Finally, if $B(x,x')^\top=B(x',x)$, then
				\[
					\frac{B(x,x')+B(x,x')^\top}{2}
					=
					\frac{B(x,x')+B(x',x)}{2}
					=
					\frac{B(x',x)+B(x',x)^\top}{2}.
				\]
				Therefore the symmetric parts of $B(x,x')$ and $B(x',x)$ coincide, which gives
				\[
					D_L^\top\vect(B(x,x'))
					=
					D_L^\top\vect(B(x',x)).
				\]
				This proves the lemma.
				\end{proof}

\end{appendix}

\bibliographystyle{plainnat}
\bibliography{ref}

\end{document}